\pdfoutput=1
\documentclass[letterpaper]{article} % DO NOT CHANGE THIS
\usepackage[preprint]{aaai2027}  % DO NOT CHANGE THIS
\copyrighttext{Accepted to AAAI 2027.}
\usepackage[hyphens]{url}  % DO NOT CHANGE THIS
\usepackage{graphicx} % DO NOT CHANGE THIS
\usepackage{natbib}  % DO NOT CHANGE THIS AND DO NOT ADD ANY OPTIONS TO IT
\usepackage{caption} % DO NOT CHANGE THIS AND DO NOT ADD ANY OPTIONS TO IT
\usepackage{amsmath}
\usepackage{amssymb}
\usepackage{tabularx, makecell}
\usepackage{mathtools}
\usepackage{amsthm}
\newtheorem{proposition}{Proposition}[section]

\newtheorem{corollary}{Corollary}[section]
\usepackage{algorithm}
\usepackage{algorithmic}
\usepackage{multirow}
\usepackage{subcaption}
\usepackage{enumitem}
\usepackage{booktabs}
\usepackage{colortbl}
\usepackage{diagbox}
\usepackage{pifont}
\usepackage{rotating}
\usepackage{cancel}

\title{Spectral Test-Time Adaptation for Multivariate Time Series Forecasting}
\author{
    Boshi Gao\textsuperscript{\rm 1},
    Yianan Li\textsuperscript{\rm 1},
    Yian Zha\textsuperscript{\rm 1},
    Chenyu Jiang\textsuperscript{\rm 2,\rm 3},\\
    Chunyu Wei\textsuperscript{\rm 1}\corresponding,
    Xin Wang\textsuperscript{\rm 1,\rm 4},
    Yueguo Chen\textsuperscript{\rm 1}
}
\affiliations{
    \textsuperscript{\rm 1}School of Information, Renmin University of China, Beijing, China\\
    \textsuperscript{\rm 2}Fudan University, Shanghai, China\\
    \textsuperscript{\rm 3}Zhongguancun Academy, Beijing, China\\
    \textsuperscript{\rm 4}Alibaba Group\\
    \{gaoboshi26, lyaa1234, zhayian, weichunyu, wangxin668, chenyueguo\}@ruc.edu.cn,\\
    26113070045@m.fudan.edu.cn
}

\begin{document}

\maketitle

\begin{abstract}
Deep learning for time series forecasting (TSF) often suffers from performance degradation due to non-stationary distribution shifts. Existing Test-Time Adaptation (TTA) methods, typically limited to local time-domain affine transformations, face two fundamental challenges: (1) \textit{Spectral Entanglement}, where structural shifts in trend and seasonality are intertwined with noise in the time domain, hindering effective calibration; and (2) \textit{Spatial Maladaptation}, where channel-independent strategies overlook dynamic correlations among multivariate series. To address these limitations, we propose \textbf{FreTA} (\textbf{Fre}quency-domain \textbf{T}est-Time \textbf{A}dapter), a novel parameter-efficient framework that adapts to distribution shifts via global spectral shaping. FreTA utilizes a Legendre Trend Adapter and a Spectrum Shaper to separately model low-order structural corrections and frequency-specific patterns. Furthermore, it incorporates a low-rank Spectral Cross-Variate Mixer to capture inter-channel dependencies while maintaining minimal overhead. Operating as a plug-and-play module, FreTA adapts frozen pre-trained models with negligible computational cost. Extensive experiments across 144 configurations show that FreTA reduces MSE by 9.70\% on average over frozen backbones and consistently outperforms existing TSF-TTA baselines.
\end{abstract}

\begin{links}
    \link{Code}{https://github.com/boshigao/FreTA}
\end{links}

\section{Introduction}
\label{sec:introduction}
Deep neural networks have achieved state-of-the-art performance in time series forecasting (TSF) across diverse applications~\cite{lai2018, Informer, Autoformer, NBeats, PatchTST}, including weather prediction~\cite{Pangu-weather}, traffic flow analysis~\cite{yin2021}, and energy demand estimation~\cite{aslam2021survey}. However, real-world non-stationarity remains a fundamental challenge. Evolving distributions driven by seasonal regime changes, market dynamics, or sensor drift violate the independent and identically distributed (i.i.d.) assumption underlying supervised learning~\cite{TS-OOD} and progressively degrade forecasting accuracy during deployment~\cite{CICD, RevIN, NonstationaryTransformers, Dish-ts}.

\begin{figure}[t]
    \centering
    \begin{subfigure}[b]{0.9\columnwidth}
        \centering
        \includegraphics[width=\linewidth]{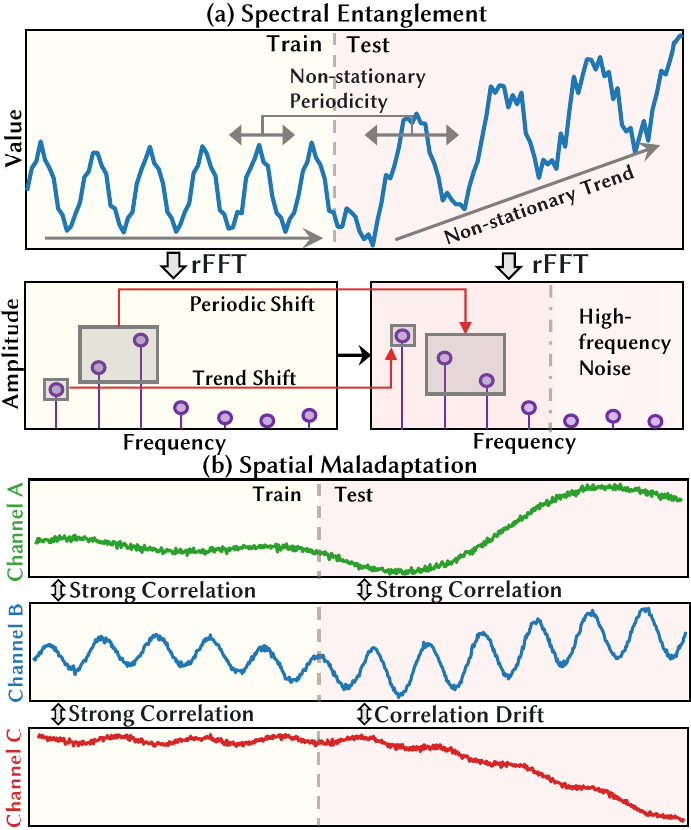}
    \end{subfigure}
    \caption{Non-stationary distribution shifts. (a) Spectral Entanglement: frequency decomposition separates trend, periodicity, and noise. (b) Spatial Maladaptation: inter-channel correlations shift from training to testing.}
    \label{Integration}
    \vspace{-1em}
\end{figure}

Test-Time Adaptation (TTA) has emerged as a promising paradigm to address distribution shift without access to labeled target data. While TTA has matured considerably in computer vision~\cite{Tent, TTT}, its application to time series forecasting remains nascent~\cite{TAFAS, PETSA, COSA}. TSF-TTA operates under a distinctive \textit{delayed feedback} protocol: ground truth values become available after a temporal lag, enabling online parameter updates before forecasting subsequent windows. Existing approaches~\cite{TAFAS, PETSA, COSA} embrace this paradigm by introducing lightweight auxiliary modules that perform affine transformations or residual corrections directly in the time domain.

However, \textit{time-domain adaptation remains fundamentally limited} for structural non-stationarity, with two critical shortcomings (Figure~\ref{Integration}):

\textbf{(1) Spectral Entanglement.} Distribution shifts in time series frequently manifest as changes in global periodic patterns or frequency-specific energy redistribution, rather than mere amplitude offsets or additive noise~\cite{koopa, Fedformer, FITS}. In the time domain, trend, seasonality, and noise are inherently intertwined, making it difficult to isolate and correct specific structural components. Time-domain adapters, constrained by their local receptive field, cannot distinguish genuine structural shifts from high-frequency noise, leading to either underfitting of complex distributional changes or overfitting to transient fluctuations.

\textbf{(2) Spatial Maladaptation.} In multivariate time series, cross-variable dependencies are non-stationary: correlations that held during training may weaken, strengthen, or even reverse under distribution shift~\cite{ChannelStrategy, CICD}. Pre-trained models often capture spurious co-occurrences rather than robust causal relationships~\cite{CAIFormer, FOIL}. Yet existing TSF-TTA methods predominantly adopt channel-independent strategies, forfeiting the opportunity to leverage complementary information across variables and rendering adaptation fragile when underlying multivariate structure evolves.

These observations motivate a fundamental shift in perspective, \textit{from local time-domain corrections to global spectral shaping.} The frequency domain provides a unified lens to address both challenges simultaneously. Through spectral transformation, the entangled temporal signal is decomposed into orthogonal frequency components, where global periodic patterns become localized to specific frequency bins, enabling precise, targeted correction of structural shifts. Concurrently, the frequency domain offers a compact representation where cross-variable interactions can be modeled efficiently: since each frequency bin encapsulates global temporal information, inter-channel mixing in this space captures long-range multivariate dependencies with minimal parameters.

Building on this insight, we propose \textbf{Fre}quency-domain \textbf{T}est-time \textbf{A}dapter (\textbf{FreTA}), a plug-and-play adaptation framework centered on the spectral domain. To mitigate spectral entanglement, we introduce a \textit{Legendre Trend Adapter} that leverages orthogonal polynomial bases to model low-order structural corrections before spectral transformation, reducing the burden on subsequent frequency-domain adaptation. To mitigate spatial maladaptation, we design a \textit{Spectral Cross-Variate Mixer} that captures dynamic inter-channel correlations through complex-valued low-rank interactions, enabling the model to exploit complementary information across variables while maintaining extreme parameter efficiency. Structurally, FreTA applies dual adaptations at both the input and output of a frozen backbone, ensuring seamless compatibility with diverse pre-trained architectures without costly retraining.

Our main contributions are threefold:

\noindent (1) We propose \textbf{FreTA}, the first cross-variate frequency-domain TTA framework for TSF, jointly addressing spectral entanglement and spatial maladaptation.

\noindent (2) We introduce a \textbf{Legendre Trend Adapter} for low-order structural correction and a \textbf{Spectral Cross-Variate Mixer} for parameter-efficient modeling of inter-channel dependencies.

\noindent (3) Extensive experiments across 144 settings demonstrate that FreTA achieves state-of-the-art performance, reducing MSE by \textbf{9.70\%} on average over frozen backbones, while remaining lightweight across diverse pre-trained architectures.

\section{Related Work}
\label{sec:related_work}

\textbf{Non-stationarity in Time Series Forecasting.} 
Methods for non-stationary TSF include stationary normalization and learning-based adaptation. RevIN~\cite{RevIN} and Non-stationary Transformers~\cite{NonstationaryTransformers} use instance normalization or learned de-stationarization without
online parameter updates, limiting adaptation to unseen structural
shifts; domain adaptation~\cite{AdaRNN} and online learning~\cite{FSNet} capture dynamic drift but often require source data or substantial computation. These shortcomings necessitate the development of Test-Time Adaptation (TTA), a paradigm that adapts pre-trained models to shifting distributions by updating lightweight parameters during inference while keeping the backbone frozen.

\textbf{Test-Time Adaptation for Time Series Forecasting. } Originating in computer vision~\cite{Tent,TTT}, TTA has recently been extended to time series forecasting (TSF-TTA) under delayed feedback. TAFAS~\cite{TAFAS} uses gated calibration with Periodicity-Aware Adaptation Scheduling; PETSA~\cite{PETSA} improves efficiency through low-rank adapters. COSA~\cite{COSA} further simplifies adaptation with a context-aware output-space residual adapter. Concurrent approaches explore label-free latent-dynamics adaptation with AdaNODEs~\cite{AdaNODEs} and manifold-based propagation of revealed-prefix errors with STEPS~\cite{STEPS}. In the frequency domain, FAC~\cite{FAC} parameterizes prediction corrections via element-wise complex affine masks. However, FAC adopts a channel-independent design without explicit trend decoupling, leaving it unable to address spectral leakage from non-stationary trends or evolving cross-variate dependencies. FreTA goes beyond channel-independent spectral filtering by introducing trend-aware calibration via orthogonal polynomial bases and low-rank cross-variate spectral mixing around a frozen forecaster.

\textbf{Frequency-domain Modeling in Time Series.}
Frequency-domain analysis offers a distinct perspective for time series modeling. Leveraging its inherent global receptive field and sparsity, frequency-domain transformation effectively captures long-range dependencies and prominent periodic patterns. FITS~\cite{FITS} proposes an ultra-lightweight approach via frequency interpolation in the complex frequency domain. FiLM~\cite{FiLM} and Koopa~\cite{koopa} utilize spectral decomposition to address non-stationary dynamics in long-term forecasting.

To our knowledge, FreTA is the first work to introduce cross-variate spectral shaping into the TTA paradigm, combining orthogonal trend decoupling with low-rank spectral mixing to unlock the frequency domain's full capacity for structural calibration of complex non-stationary patterns.

\section{Problem Formulation and TTA Protocol}
\label{sec:problem}

\textbf{Problem Formulation.} We consider multivariate time series forecasting under distribution shift. Let $f_{\theta}: \mathbb{R}^{L \times C} \rightarrow \mathbb{R}^{H \times C}$ denote a pre-trained backbone with frozen parameters $\theta$, where $L$ is the look-back window length, $H$ is the forecast horizon, and $C$ is the number of variates. At each time step $t$, the model receives historical observations $\mathbf{X}_t \in \mathbb{R}^{L \times C}$ and produces predictions $\hat{\mathbf{Y}}_t \in \mathbb{R}^{H \times C}$. The backbone is trained offline on source dataset $\mathcal{D}_{\text{train}}$ drawn from distribution $P_{\text{train}}$.

During deployment, the model encounters a stream of test instances $\mathcal{S}_{\text{test}} = \{(\mathbf{X}_t, \mathbf{Y}_t)\}_{t=1}^{N}$. The core challenge arises from distribution shift: the test distribution $P_t(\mathbf{X}, \mathbf{Y})$ evolves over time and diverges from the source, i.e., $P_t \neq P_{\text{train}}$. In TTA, the backbone parameters $\theta$ remain frozen to preserve pre-trained capabilities and reduce computational overhead, while lightweight adapter modules are updated online to compensate for distributional discrepancies.

\textbf{TTA Protocol with Delayed Feedback.} To ensure realistic, leakage-free evaluation, we strictly adhere to the \textit{delayed feedback} protocol established by recent TSF-TTA studies~\cite{TAFAS, PETSA}. Unlike standard domain adaptation where labels may be instantly available, forecasting ground truth is revealed sequentially with inherent latency. With stride-one rolling windows, PAAS groups every $p+1$ consecutive windows
for adaptation, where $p$ is also the observed-prefix length of the first
window. Each round proceeds in two stages:

\textit{Stage I: Inference.} The model receives input $\mathbf{X}_t$ and generates forecast $\hat{\mathbf{Y}}_t$ using current adapter state $\phi_t$:
\begin{equation}
\hat{\mathbf{Y}}_t = \mathcal{A}_{\text{out}}\left(f_{\theta}\left(\mathcal{A}_{\text{in}}(\mathbf{X}_t; \phi_{\text{in},t})\right); \phi_{\text{out},t}\right),
\label{eq:inference}
\end{equation}
where $\mathcal{A}_{\text{in}}$ and $\mathcal{A}_{\text{out}}$ denote learnable input and output adapters.

\textit{Stage II: Observation and Update.} Under delayed feedback, the full ground truth $\mathbf{Y}_t$ is not immediately accessible. After a delay, only the initial $p$ time steps ($1 \leq p \leq H$) become observable. We denote this partially observed ground truth as $\mathbf{Y}_t^{\text{obs}} = \mathbf{Y}_t[1:p] \in \mathbb{R}^{p \times C}$, with $\hat{\mathbf{Y}}_t^{\text{obs}} = \hat{\mathbf{Y}}_t[1:p]$ being the corresponding prediction. The adaptation loss is computed exclusively on realized steps:
\begin{equation}
\phi_{t+1} \leftarrow \text{Optimizer}\left(\phi_t, \nabla_{\phi} \mathcal{L}_{\text{adapt}}(\hat{\mathbf{Y}}_t^{\text{obs}}, \mathbf{Y}_t^{\text{obs}})\right).
\label{eq:update}
\end{equation}
Following TAFAS~\cite{TAFAS}, after the prefix update on the first window's $p$ realized steps within each PAAS batch of $p+1$ windows, only the unrealized future steps in that batch are re-evaluated while already-issued prefixes remain fixed.

The complete online procedure and PAAS scheduling details are provided in Appendices A.1 and A.5.

\textbf{Notation.} Bold uppercase and lowercase letters denote matrices and vectors, respectively, and plain lowercase letters denote scalars. $\mathcal{F}$ and $\mathcal{F}^{-1}$ are the DFT and inverse DFT; tildes denote complex quantities, with $\Re(\cdot)$ and $\Im(\cdot)$ their real and imaginary parts.

\section{Methodology}
\label{sec:methodology}

\begin{figure*}[htbp]
    \centering
    \includegraphics[width=0.95\textwidth]{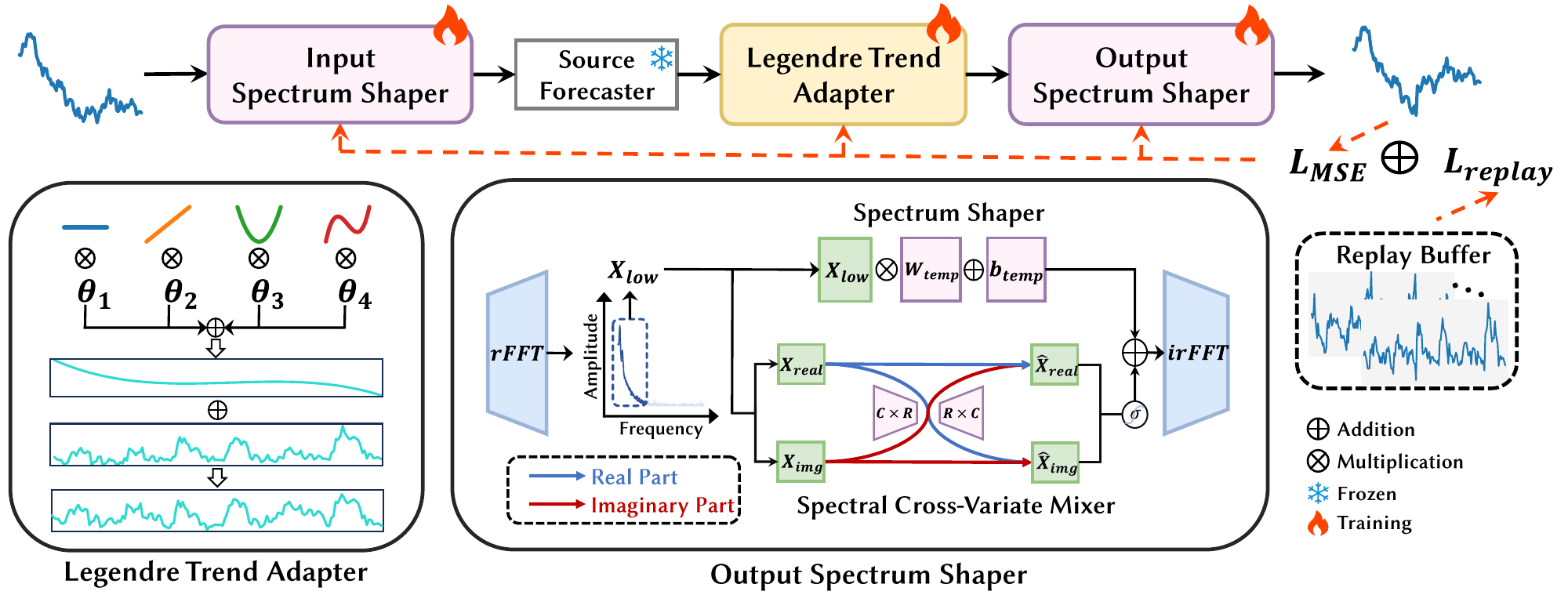} 
    \caption{Overall architecture of FreTA. Designed as a plug-and-play framework, it wraps a frozen pre-trained backbone with lightweight adapters: (1) an Input Spectrum Shaper for input alignment, (2) a Legendre Trend Adapter to explicitly decouple non-stationary trends, and (3) an Output Spectrum Shaper equipped with a Spectral Cross-Variate Mixer to recalibrate periodic patterns and inter-channel dependencies.}
    \label{fig:framework}
    \vspace{-1em}
\end{figure*}

As shown in Figure~\ref{fig:framework}, FreTA is a plug-and-play framework that wraps a frozen backbone to hierarchically correct distribution shifts, comprising the \textbf{Input Spectrum Shaper} ($\mathcal{A}_{\text{in}}$) and the \textbf{Output Structure Adapter} ($\mathcal{A}_{\text{out}}$).

\textbf{Input Spectrum Shaper ($\mathcal{A}_{\text{in}}$).} The input look-back window $\mathbf{X}_t$ often carries covariate shifts that mislead the frozen backbone. $\mathcal{A}_{\text{in}}$ operates as a channel-independent spectral filter, leveraging the frequency domain for representations inherently more robust to local noise and capable of capturing global periodicity shifts. Its role is to align the spectral energy distribution of input series with the source domain manifold through frequency-wise recalibration.

\textbf{Output Structure Adapter ($\mathcal{A}_{\text{out}}$).} The intermediate prediction $\tilde{\mathbf{Y}}_t = f_{\theta}(\mathcal{A}_{\text{in}}(\mathbf{X}_t))$ may still exhibit structural misalignment and spatial dependency shifts. $\mathcal{A}_{\text{out}}$ executes two-stage refinement: first, the \textit{Legendre Trend Adapter} ($\mathcal{A}_{\text{trend}}$) decouples and adjusts non-stationary trends using an orthogonal polynomial basis expansion, mitigating spectral leakage; second, the \textit{Output Spectrum Shaper} ($\mathcal{S}_{\text{out}}$) refines residual periodic components, incorporating a Spectral Cross-Variate Mixer to recalibrate spatial dependencies through online-updated low-rank spectral mixing. The Output Spectrum Shaper further applies a fixed horizon-aware gain to its selected low-frequency coefficients before reconstruction.

The complete forward pass is:
{\small
\begin{equation}
\displaystyle
\tilde{\mathbf{Y}}_t = f_{\theta}\Big(\mathcal{A}_{\text{in}}(\mathbf{X}_t)\Big), \quad
\hat{\mathbf{Y}}_t =
\underbrace{
\mathcal{S}_{\text{out}}
\Big(
\mathcal{A}_{\text{trend}}(\tilde{\mathbf{Y}}_t);
L,H
\Big)
}_{\mathcal{A}_{\text{out}}}.
\label{eq:forward}
\end{equation}}

\subsection{Legendre Trend Adapter}

Non-stationary shifts often manifest as changes in level,
slope, and curvature. When a finite forecast window is
transformed by the DFT, it is implicitly treated as one
period of a periodic signal. A trend-induced wrap-around mismatch therefore spreads structural energy
across frequency bins, entangling trend correction with
periodic calibration.

\begin{proposition}[Spectral Envelope Decay]
\label{prop:spectral_decay}
Let {\small $f:[0,1]\rightarrow\mathbb{R}$} be absolutely
continuous, with Fourier coefficients
{\small
\[
\widehat f_k
=
\int_0^1 f(s)e^{-i2\pi ks}\,ds,
\qquad k\neq 0.
\]
}
Let {\small $\Delta_0(f)=f(1)-f(0)$}. If
{\small $\Delta_0(f)\neq 0$}, then
{\small
\[
\widehat f_k
=
-\frac{\Delta_0(f)}{i2\pi k}
+o(|k|^{-1}),
\]
}
and thus
{\small $|\widehat f_k|=\Theta(|k|^{-1})$}. If
{\small $\Delta_0(f)=0$}, {\small $f'$} is absolutely
continuous, and {\small $f''\in L^1([0,1])$}, then
{\small
\[
|\widehat f_k|
\leq
\frac{|f'(1)-f'(0)|+\|f''\|_1}
     {(2\pi |k|)^2}
=
O(|k|^{-2}).
\]
}
\end{proposition}
The proof, Fourier tail-energy bound, and finite-window counterpart are provided in Appendix C.1.
Proposition~\ref{prop:spectral_decay} identifies endpoint mismatch as the leading
source of the slowly decaying spectral tail. Modeling low-order structural corrections before spectral shaping can reduce the influence of this dominant leakage term on subsequent frequency-wise adaptation.

We implement this correction using the Legendre polynomials
{\small $\{P_m(x)\}_{m=0}^{K-1}$}, which form an orthogonal
basis on {\small $[-1,1]$}:
{\small
\begin{equation}
\int_{-1}^{1}P_m(x)P_n(x)\,dx
=
\frac{2}{2n+1}\delta_{mn}.
\end{equation}
}
Their low-order modes provide a compact parameterization of
level, slope, and curvature. In particular, with
{\small $K=3$}, the constant, linear, and quadratic
components respectively calibrate the global level,
endpoint-value mismatch, and endpoint-slope mismatch.

For an intermediate prediction
{\small
$\widetilde{\mathbf{Y}}_t\in\mathbb{R}^{H\times C}$},
we construct
{\small $\mathbf{B}\in\mathbb{R}^{H\times K}$} as
\begin{equation}
\resizebox{0.9\columnwidth}{!}{$
B_{\tau,m}
=
P_m\left(
\frac{2(\tau-1)}{H-1}-1
\right),
\quad
\tau=1,\ldots,H,\quad
m=0,\ldots,K-1.$}
\end{equation}
With learnable coefficients
{\small
$\boldsymbol{\Theta}\in\mathbb{R}^{K\times C}$}
initialized to zero, the trend-adapted prediction is
{\small
\begin{equation}
\mathbf{Y}_{\mathrm{trend}}
=
\mathcal{A}_{\mathrm{trend}}
\left(\widetilde{\mathbf{Y}}_t\right)
=
\widetilde{\mathbf{Y}}_t
+
\mathbf{B}\boldsymbol{\Theta}.
\end{equation}
}
The LTA therefore provides an explicit polynomial subspace for low-order structural corrections before spectral refinement, separating their parameterization from frequency-wise calibration with only $KC$ trainable parameters.

\subsection{Spectrum Shaper}
\label{subsec:spectrum_shaper}

With non-stationary trends addressed, the signal predominantly contains periodic patterns suitable for frequency-domain analysis. The Spectrum Shaper transforms this signal into the spectral domain and applies learnable recalibration.

For signal $\mathbf{Z} \in \mathbb{R}^{T \times C}$ (where $T = L$ for input, $T = H$ for output), we apply the DFT independently per variate:
{\small
\begin{equation}
\tilde{\mathbf{z}}_c = \mathcal{F}(\mathbf{z}_c) \in \mathbb{C}^{F},
\label{eq:dft}
\end{equation}}
where $F = \lfloor T/2 \rfloor + 1$ is the number of non-redundant frequency bins.

To prevent overfitting to high-frequency noise in online settings, we introduce \textbf{Low-Frequency Selective Adaptation}. We designate cutoff frequency $F_{\mathrm{cut}} \leq F$ and limit
learnable operations to the low-frequency band, reducing parameters and leveraging the inductive bias that distribution shifts are predominantly low-frequency phenomena~\cite{muller2020low,yu2025learning}. Appendix C.2 characterizes the approximation error induced by restricting adaptation to a fixed low-frequency support.

We employ residual learning with learnable complex weights $\mathbf{w}_c \in \mathbb{C}^{F_{\text{cut}}}$ and biases $\mathbf{b}_c \in \mathbb{C}^{F_{\text{cut}}}$:
{\small
\begin{equation}
\Delta\tilde{\mathbf{z}}_{f,c} = 
\begin{cases} 
\mathbf{w}_{f,c} \cdot \tilde{\mathbf{z}}_{f,c} + \mathbf{b}_{f,c} & \text{if } 0 \le f < F_{\text{cut}} \\
0 & \text{if } f \ge F_{\text{cut}}
\end{cases}.
\label{eq:freq_correction}
\end{equation}}

\paragraph{Horizon-Scaled Shrinkage.}

Low-frequency components affect many forecast steps coherently, so even a small spectral miscalibration can induce a persistent bias over the output window. This risk becomes more pronounced in test-time adaptation when an \(H\)-step forecast is inferred from an \(L\)-step context and updated using only delayed partial observations. We therefore apply a conservative horizon-aware attenuation to the selected low-frequency coefficients.

Under the unnormalized DFT, the raw spectral power of a
fixed-amplitude, bin-aligned component scales quadratically with
sequence length. This motivates
\(
d_H=2\log(H/L)
\)
as a dimensionless descriptor of the forecast-to-context length
ratio. We choose the bounded schedule
\begin{equation}
g_H
=
\exp\left[
-\rho\tanh\left(
2\log\frac{H}{L}
\right)
\right],
\label{eq:hss_gain}
\end{equation}
where \(\rho\geq0\) controls the maximum attenuation.
It satisfies \(g_H=1\) at \(H=L\), decreases monotonically for
\(H\geq L\), and is bounded by
\(e^{-\rho}\leq g_H\leq1\).
Around \(H=L\),
\(g_H\approx(L/H)^{2\rho}\), whereas it approaches
\(e^{-\rho}\) for large horizon ratios. Appendix C.3 details these properties and
provides a conditional risk characterization.

Let $\mathbf{Z}_{\mathrm{pre}}$ denote the pre-HSS output obtained
after combining the channel-wise and cross-variate corrections
described below, and let
$\widetilde{\mathbf{Z}}_{\mathrm{cal}}
=\mathcal{F}(\mathbf{Z}_{\mathrm{pre}})$
denote its spectrum. Let
$\mathbf{M}\in\{0,1\}^{F\times1}$ select the adapted low-frequency bins.
HSS produces
{\small
\begin{equation}
\widetilde{\mathbf{Z}}_{\mathrm{HSS}}
=
\left[
(1-\mathbf{M})+g_H\mathbf{M}
\right]
\odot
\widetilde{\mathbf{Z}}_{\mathrm{cal}}.
\label{eq:hss}
\end{equation}}
It is shared across the selected
frequencies and variates and introduces no trainable parameters.

\subsection{Spectral Cross-Variate Mixer}
\label{subsec:mixer}

While the Spectrum Shaper addresses frequency-wise recalibration independently per variate, multivariate forecasting requires capturing evolving inter-channel dependencies. The \textbf{Spectral Cross-Variate Mixer} (SCVM) models cross-variable spectral corrections through parameter-efficient complex-valued interactions.

The key insight is that the frequency domain provides an ideal space for cross-variate mixing: each frequency bin encapsulates global temporal information, so interactions at individual bins implicitly capture long-range dependencies without quadratic time-domain attention complexity.

Given truncated spectrum $\tilde{\mathbf{Z}}^{\text{low}}$, a naive full mixing matrix $\mathbf{W}_f \in \mathbb{C}^{C \times C}$ per frequency yields $O(FC^2)$ parameters---prohibitive for online adaptation. We adopt low-rank factorization shared across frequencies, scaled by an online-updated learnable scalar $g \in \mathbb{R}$:
{\small
\begin{equation}
\Delta\tilde{\mathbf{Z}}^{\text{mix}} = \sigma(g)\,\tilde{\mathbf{Z}}^{\text{low}}\!\left(\mathbf{U}^{(\Re)}\mathbf{V}^{(\Re)} + j\mathbf{U}^{(\Im)}\mathbf{V}^{(\Im)}\right),
\label{eq:lowrank_mix}
\end{equation}}
where $\sigma(\cdot)$ is sigmoid, $\mathbf{U}^{(\Re)},\mathbf{U}^{(\Im)} \in \mathbb{R}^{C \times R}$, and $\mathbf{V}^{(\Re)},\mathbf{V}^{(\Im)} \in \mathbb{R}^{R \times C}$ (giving $4RC$ real parameters and complex rank at most $\min(C,2R)$). The scalar $g$ controls the global strength of the cross-variate correction.

Complex-valued weights preserve spectral structure: magnitude encodes periodic component strength while phase determines temporal alignment. Complex weights $\tilde{\mathbf{W}} = \mathbf{W}^{(\Re)} + j\mathbf{W}^{(\Im)}$ enable coherent manipulation of both aspects.

The channel-wise and cross-variate corrections are first combined
and reconstructed residually:
{\small
\begin{equation}
z_{\mathrm{pre},c}
=
z_c
+
\mathcal{F}^{-1}
\left(
\Delta\widetilde{z}_c
+
\left[
\operatorname{Pad}
\left(
\Delta\widetilde{\mathbf{Z}}_{\mathrm{mix}}
\right)
\right]_c
\right),
\label{eq:reconstruction}
\end{equation}}
where $\operatorname{Pad}(\cdot)$ zero-pads the cross-variate
correction outside the selected frequency band. HSS is subsequently
applied to
$\widetilde{\mathbf{Z}}_{\mathrm{cal}}
=\mathcal{F}(\mathbf{Z}_{\mathrm{pre}})$
through Eq.~\eqref{eq:hss}, and the final output is reconstructed as
{\small
\begin{equation}
z'_c
=
\mathcal{F}^{-1}
\left(
[\widetilde{\mathbf{Z}}_{\mathrm{HSS}}]_c
\right).
\end{equation}}

\paragraph{Parameter Efficiency.}
A key advantage of FreTA is its parameter efficiency and
scalability with respect to the input dimensions. We set
$R=\min(C,R_{\max})$, where $R_{\max}$ is a fixed rank
budget. When $R<C$, the
SCVM uses the factorized form ($4R_{\max}C$ real parameters, reducing
parameter count whenever $C>2R_{\max}$); otherwise ($C\leq R_{\max}$),
it uses a full complex $C\times C$ matrix with
$2C^2\leq 2R_{\max}C$ parameters. Therefore, under fixed cutoff
frequencies $F_{\mathrm{in}}$ and $F_{\mathrm{out}}$,
polynomial basis size $K$, and rank budget $R_{\max}$, the
total number of trainable parameters is uniformly bounded by
{\small
\begin{equation}
\label{eq:efficiency}
N_{\phi}
\leq
4F_{\mathrm{in}}C
+
KC
+
4F_{\mathrm{out}}C
+
4R_{\max}C
+
1
=
O(C).
\end{equation}
}
Thus, FreTA admits a uniform $O(C)$ trainable-parameter
bound that is independent of the look-back length $L$ and
forecast horizon $H$. For standard configurations, FreTA
introduces approximately 1K trainable parameters on the six main benchmarks, enabling
rapid online adaptation while reducing the risk of
overfitting to transient non-stationary noise.

\subsection{Online Adaptation Objective}
\label{subsec:training}

FreTA performs online adaptation under delayed feedback. At each time step $t$, upon receiving $\mathbf{Y}_t^{\text{obs}}$, we update adapter parameters $\phi = \{\mathbf{w}_{\text{in}}, \mathbf{b}_{\text{in}}, \mathbf{w}_{\text{out}}, \mathbf{b}_{\text{out}}, \mathbf{\Theta}, \mathbf{U}^{(\Re)}, \mathbf{V}^{(\Re)}, \mathbf{U}^{(\Im)}, \mathbf{V}^{(\Im)}, g\}$ using MSE on observable portions:
{\small
\begin{equation}
\mathcal{L}_{\text{curr}} = \frac{1}{pC} \sum_{h=1}^{p} \sum_{c=1}^{C} \left(\hat{Y}_{h,c} - Y_{h,c}\right)^2,
\label{eq:mse}
\end{equation}}
where $p$ denotes the number of observed time steps under delayed feedback. 

Continuous adaptation to a non-stationary stream carries the risk of catastrophic forgetting, where the model overfits to the current distribution and loses the ability to handle recurring patterns. To mitigate this, we employ an Experience Replay mechanism. We maintain a limited-capacity buffer $\mathcal{B}$ that stores fully observed historical PAAS batches. Besides the prefix-supervised current update, once a previous PAAS batch becomes fully observable, FreTA performs a delayed full-window update on that batch and stores it in $\mathcal{B}$ for future replay. At each adaptation step, we randomly sample a past batch $(\mathbf{X}_{\text{rep}}, \mathbf{Y}_{\text{rep}})$ from $\mathcal{B}$ and compute a consistency loss.
The complete training objective is a weighted sum of the current and replay losses:
{\small
\begin{equation}
\mathcal{L} = \mathcal{L}_{\text{curr}} + \lambda \mathcal{L}_{\text{MSE}}(\hat{\mathbf{Y}}_{\text{rep}}, \mathbf{Y}_{\text{rep}}),
\label{eq:total_loss}
\end{equation}}
where $\hat{\mathbf{Y}}_{\text{rep}}$ is the model prediction on the replay batch, and $\lambda$ is a balancing coefficient. This dual objective ensures the model adapts rapidly to new trends while retaining knowledge of historical dynamics.

\begin{table*}[!t]
\centering
\caption{Main comparison of MSE across datasets, backbones, and forecast horizons. \textbf{Bold} indicates the best performance. \underline{Underline} indicates the second-best result. \colorbox{blue!8}{Blue shading} highlights FreTA results. Lower is better.}
\vspace{-1em}
\label{tab:main_results}
\renewcommand{\arraystretch}{0.82}
\setlength{\aboverulesep}{0.2ex}
\setlength{\belowrulesep}{0.2ex}
\setlength{\tabcolsep}{3.2pt}
\scriptsize
\resizebox{\textwidth}{!}{%
\begin{tabular}{@{}cc|cccc|cccc|cccc|cccc|cccc|cccc@{}}
\toprule
& & \multicolumn{4}{c|}{\textbf{ETTh1}} & \multicolumn{4}{c|}{\textbf{ETTh2}} & \multicolumn{4}{c|}{\textbf{ETTm1}} & \multicolumn{4}{c|}{\textbf{ETTm2}} & \multicolumn{4}{c|}{\textbf{Exchange}} & \multicolumn{4}{c}{\textbf{Weather}} \\
\cmidrule(lr){3-6} \cmidrule(lr){7-10} \cmidrule(lr){11-14} \cmidrule(lr){15-18} \cmidrule(lr){19-22} \cmidrule(l){23-26}
\multicolumn{2}{c|}{Horizon $H$} & 96 & 192 & 336 & 720 & 96 & 192 & 336 & 720 & 96 & 192 & 336 & 720 & 96 & 192 & 336 & 720 & 96 & 192 & 336 & 720 & 96 & 192 & 336 & 720 \\
\midrule
\multicolumn{26}{c}{\cellcolor{gray!12}\textit{Transformer-based Backbones}} \\
\midrule
\multirow{4}{*}{\rotatebox[origin=c]{90}{\scriptsize\textbf{iTrans.}}}
        & Baseline & .449 & .510 & .564 & .703 & \underline{.257} & .306 & .349 & .417 & .380 & .439 & .508 & .615 & .169 & .228 & .267 & .337 & .087 & .181 & .346 & .852 & .173 & .222 & .281 & .355 \\
        & TAFAS & .435 & .503 & \underline{.562} & .663 & \textbf{.254} & .297 & \underline{.330} & \underline{.392} & \underline{.364} & .416 & \underline{.476} & \underline{.557} & .168 & .225 & .263 & .320 & \textbf{.085} & \textbf{.174} & \underline{.314} & \underline{.809} & \underline{.166} & \underline{.210} & \underline{.261} & \underline{.339} \\
        & PETSA & \textbf{.432} & \underline{.501} & \underline{.562} & \underline{.660} & \textbf{.254} & \underline{.295} & \underline{.330} & .394 & \underline{.364} & \underline{.415} & \underline{.476} & \underline{.557} & \underline{.167} & \underline{.223} & \underline{.257} & \underline{.319} & \underline{.086} & \underline{.178} & .327 & .819 & .167 & .213 & .265 & .348 \\
        & \cellcolor{blue!8}FreTA & \cellcolor{blue!8}\underline{.433} & \cellcolor{blue!8}\textbf{.494} & \cellcolor{blue!8}\textbf{.542} & \cellcolor{blue!8}\textbf{.631} & \cellcolor{blue!8}\textbf{.254} & \cellcolor{blue!8}\textbf{.280} & \cellcolor{blue!8}\textbf{.295} & \cellcolor{blue!8}\textbf{.342} & \cellcolor{blue!8}\textbf{.330} & \cellcolor{blue!8}\textbf{.389} & \cellcolor{blue!8}\textbf{.451} & \cellcolor{blue!8}\textbf{.525} & \cellcolor{blue!8}\textbf{.165} & \cellcolor{blue!8}\textbf{.205} & \cellcolor{blue!8}\textbf{.249} & \cellcolor{blue!8}\textbf{.301} & \cellcolor{blue!8}.087 & \cellcolor{blue!8}\textbf{.174} & \cellcolor{blue!8}\textbf{.283} & \cellcolor{blue!8}\textbf{.578} & \cellcolor{blue!8}\textbf{.163} & \cellcolor{blue!8}\textbf{.206} & \cellcolor{blue!8}\textbf{.257} & \cellcolor{blue!8}\textbf{.321} \\
\cmidrule(l){2-26}
\multirow{4}{*}{\rotatebox[origin=c]{90}{\scriptsize\textbf{PatchTST}}}
        & Baseline & .433 & .491 & .555 & .706 & \underline{.236} & .286 & .317 & .433 & .403 & .451 & .504 & .558 & .160 & .207 & \underline{.248} & .333 & .086 & .188 & .338 & \underline{.875} & .173 & .220 & .276 & .355 \\
        & TAFAS & \underline{.427} & \underline{.484} & \underline{.553} & \underline{.698} & \textbf{.235} & \underline{.285} & \underline{.315} & \underline{.402} & \underline{.394} & \underline{.439} & \underline{.498} & \underline{.547} & \underline{.159} & \underline{.206} & .249 & \underline{.330} & \underline{.085} & \underline{.183} & \underline{.325} & \underline{.875} & \underline{.171} & \underline{.215} & \underline{.272} & \underline{.342} \\
        & PETSA & .428 & \underline{.484} & .555 & .703 & \textbf{.235} & \underline{.285} & .317 & .410 & .398 & .443 & .502 & .553 & \underline{.159} & \underline{.206} & .249 & .332 & \underline{.085} & .186 & .328 & \underline{.875} & .172 & .218 & .275 & .345 \\
        & \cellcolor{blue!8}FreTA & \cellcolor{blue!8}\textbf{.426} & \cellcolor{blue!8}\textbf{.474} & \cellcolor{blue!8}\textbf{.530} & \cellcolor{blue!8}\textbf{.623} & \cellcolor{blue!8}\textbf{.235} & \cellcolor{blue!8}\textbf{.264} & \cellcolor{blue!8}\textbf{.284} & \cellcolor{blue!8}\textbf{.325} & \cellcolor{blue!8}\textbf{.340} & \cellcolor{blue!8}\textbf{.402} & \cellcolor{blue!8}\textbf{.455} & \cellcolor{blue!8}\textbf{.511} & \cellcolor{blue!8}\textbf{.156} & \cellcolor{blue!8}\textbf{.192} & \cellcolor{blue!8}\textbf{.240} & \cellcolor{blue!8}\textbf{.295} & \cellcolor{blue!8}\textbf{.084} & \cellcolor{blue!8}\textbf{.167} & \cellcolor{blue!8}\textbf{.272} & \cellcolor{blue!8}\textbf{.592} & \cellcolor{blue!8}\textbf{.163} & \cellcolor{blue!8}\textbf{.203} & \cellcolor{blue!8}\textbf{.252} & \cellcolor{blue!8}\textbf{.320} \\
\midrule
\multicolumn{26}{c}{\cellcolor{gray!12}\textit{Linear-based Backbones}} \\
\midrule
\multirow{4}{*}{\rotatebox[origin=c]{90}{\scriptsize\textbf{DLinear}}}
        & Baseline & .470 & .521 & .566 & .712 & .232 & .286 & .325 & .409 & .372 & .444 & .518 & .593 & .160 & .193 & .232 & .306 & .091 & .183 & .328 & .887 & .195 & .242 & .292 & .364 \\
        & TAFAS & .462 & \underline{.512} & \underline{.560} & .682 & \textbf{.230} & \underline{.284} & .319 & .387 & \underline{.350} & \underline{.417} & \underline{.480} & \underline{.548} & \underline{.158} & \underline{.191} & \underline{.229} & .297 & \underline{.089} & .176 & .294 & \underline{.876} & \underline{.180} & \underline{.224} & \underline{.271} & \underline{.350} \\
        & PETSA & \underline{.459} & \underline{.512} & .562 & \underline{.674} & \underline{.231} & .288 & \underline{.318} & \underline{.385} & .352 & .418 & \underline{.480} & .553 & \underline{.158} & \underline{.191} & \underline{.229} & \underline{.296} & \textbf{.088} & \underline{.173} & \underline{.292} & .878 & .182 & .225 & .274 & \underline{.350} \\
        & \cellcolor{blue!8}FreTA & \cellcolor{blue!8}\textbf{.454} & \cellcolor{blue!8}\textbf{.501} & \cellcolor{blue!8}\textbf{.543} & \cellcolor{blue!8}\textbf{.646} & \cellcolor{blue!8}\textbf{.230} & \cellcolor{blue!8}\textbf{.272} & \cellcolor{blue!8}\textbf{.292} & \cellcolor{blue!8}\textbf{.333} & \cellcolor{blue!8}\textbf{.342} & \cellcolor{blue!8}\textbf{.405} & \cellcolor{blue!8}\textbf{.466} & \cellcolor{blue!8}\textbf{.530} & \cellcolor{blue!8}\textbf{.155} & \cellcolor{blue!8}\textbf{.187} & \cellcolor{blue!8}\textbf{.226} & \cellcolor{blue!8}\textbf{.285} & \cellcolor{blue!8}.090 & \cellcolor{blue!8}\textbf{.169} & \cellcolor{blue!8}\textbf{.268} & \cellcolor{blue!8}\textbf{.600} & \cellcolor{blue!8}\textbf{.172} & \cellcolor{blue!8}\textbf{.217} & \cellcolor{blue!8}\textbf{.263} & \cellcolor{blue!8}\textbf{.323} \\
\cmidrule(l){2-26}
\multirow{4}{*}{\rotatebox[origin=c]{90}{\scriptsize\textbf{OLS}}}
        & Baseline & .451 & .505 & .551 & .700 & .231 & .284 & .326 & .416 & .371 & .443 & .518 & .593 & .160 & .194 & .233 & .307 & \underline{.081} & .173 & .323 & .836 & .196 & .241 & .292 & .364 \\
        & TAFAS & .444 & \underline{.503} & \underline{.549} & .676 & \textbf{.228} & \underline{.282} & \underline{.325} & .391 & \underline{.354} & \underline{.419} & \underline{.482} & \underline{.548} & \underline{.159} & \underline{.192} & \underline{.230} & \underline{.298} & \underline{.081} & \underline{.169} & .301 & \underline{.810} & .185 & \underline{.224} & \underline{.275} & \underline{.357} \\
        & PETSA & \underline{.443} & .504 & .551 & \underline{.673} & \underline{.229} & \underline{.282} & \underline{.325} & \underline{.388} & .357 & .423 & .486 & .552 & \underline{.159} & \underline{.192} & \underline{.230} & \underline{.298} & \underline{.081} & .170 & \underline{.288} & .813 & \underline{.181} & .227 & .277 & .363 \\
        & \cellcolor{blue!8}FreTA & \cellcolor{blue!8}\textbf{.437} & \cellcolor{blue!8}\textbf{.483} & \cellcolor{blue!8}\textbf{.528} & \cellcolor{blue!8}\textbf{.635} & \cellcolor{blue!8}\textbf{.228} & \cellcolor{blue!8}\textbf{.270} & \cellcolor{blue!8}\textbf{.290} & \cellcolor{blue!8}\textbf{.331} & \cellcolor{blue!8}\textbf{.341} & \cellcolor{blue!8}\textbf{.403} & \cellcolor{blue!8}\textbf{.464} & \cellcolor{blue!8}\textbf{.527} & \cellcolor{blue!8}\textbf{.155} & \cellcolor{blue!8}\textbf{.188} & \cellcolor{blue!8}\textbf{.226} & \cellcolor{blue!8}\textbf{.286} & \cellcolor{blue!8}\textbf{.080} & \cellcolor{blue!8}\textbf{.161} & \cellcolor{blue!8}\textbf{.265} & \cellcolor{blue!8}\textbf{.570} & \cellcolor{blue!8}\textbf{.172} & \cellcolor{blue!8}\textbf{.214} & \cellcolor{blue!8}\textbf{.264} & \cellcolor{blue!8}\textbf{.323} \\
\midrule
\multicolumn{26}{c}{\cellcolor{gray!12}\textit{MLP-based Backbones}} \\
\midrule
\multirow{4}{*}{\rotatebox[origin=c]{90}{\scriptsize\textbf{FreTS}}}
        & Baseline & .446 & .502 & .554 & .718 & .239 & .287 & .332 & .412 & .368 & .433 & .501 & .570 & .158 & .192 & .232 & .301 & \underline{.083} & .173 & .324 & .837 & .186 & .231 & .284 & .360 \\
        & TAFAS & \underline{.440} & \underline{.496} & \underline{.553} & .687 & \underline{.237} & \underline{.285} & \underline{.325} & \underline{.392} & \underline{.358} & .421 & .483 & .549 & \underline{.157} & \underline{.191} & \underline{.231} & \underline{.297} & \textbf{.082} & \underline{.171} & \underline{.315} & .829 & \underline{.176} & \underline{.221} & \underline{.268} & \underline{.353} \\
        & PETSA & \textbf{.439} & \underline{.496} & .554 & \underline{.685} & \underline{.237} & \underline{.285} & .326 & .398 & \underline{.358} & \underline{.420} & \underline{.479} & \underline{.548} & \underline{.157} & \underline{.191} & .232 & .299 & \textbf{.082} & .172 & .319 & \underline{.805} & .178 & .223 & .271 & .358 \\
        & \cellcolor{blue!8}FreTA & \cellcolor{blue!8}.442 & \cellcolor{blue!8}\textbf{.486} & \cellcolor{blue!8}\textbf{.534} & \cellcolor{blue!8}\textbf{.656} & \cellcolor{blue!8}\textbf{.235} & \cellcolor{blue!8}\textbf{.270} & \cellcolor{blue!8}\textbf{.289} & \cellcolor{blue!8}\textbf{.323} & \cellcolor{blue!8}\textbf{.339} & \cellcolor{blue!8}\textbf{.404} & \cellcolor{blue!8}\textbf{.465} & \cellcolor{blue!8}\textbf{.525} & \cellcolor{blue!8}\textbf{.154} & \cellcolor{blue!8}\textbf{.186} & \cellcolor{blue!8}\textbf{.222} & \cellcolor{blue!8}\textbf{.276} & \cellcolor{blue!8}\textbf{.082} & \cellcolor{blue!8}\textbf{.162} & \cellcolor{blue!8}\textbf{.266} & \cellcolor{blue!8}\textbf{.568} & \cellcolor{blue!8}\textbf{.169} & \cellcolor{blue!8}\textbf{.209} & \cellcolor{blue!8}\textbf{.259} & \cellcolor{blue!8}\textbf{.325} \\
\cmidrule(l){2-26}
\multirow{4}{*}{\rotatebox[origin=c]{90}{\scriptsize\textbf{MICN}}}
        & Baseline & .520 & .591 & .665 & .904 & .256 & .326 & .359 & .437 & .447 & .487 & .554 & .612 & \underline{.175} & .213 & .252 & .332 & .115 & .216 & .398 & 1.503 & .176 & .224 & .281 & .353 \\
        & TAFAS & .496 & \underline{.569} & \underline{.659} & \underline{.888} & \underline{.252} & \underline{.312} & \underline{.340} & \underline{.432} & \underline{.397} & .458 & .511 & \underline{.600} & \underline{.175} & \underline{.209} & \underline{.245} & .322 & \textbf{.108} & \underline{.202} & .315 & 1.420 & \underline{.175} & \underline{.217} & \underline{.269} & \underline{.347} \\
        & PETSA & \underline{.495} & \underline{.569} & .662 & .896 & \underline{.252} & .314 & .342 & \underline{.432} & .400 & \underline{.457} & \underline{.509} & .605 & .176 & .212 & .249 & \underline{.316} & \textbf{.108} & \underline{.202} & \underline{.308} & \underline{1.390} & .178 & .224 & .281 & .367 \\
        & \cellcolor{blue!8}FreTA & \cellcolor{blue!8}\textbf{.457} & \cellcolor{blue!8}\textbf{.509} & \cellcolor{blue!8}\textbf{.575} & \cellcolor{blue!8}\textbf{.708} & \cellcolor{blue!8}\textbf{.248} & \cellcolor{blue!8}\textbf{.284} & \cellcolor{blue!8}\textbf{.300} & \cellcolor{blue!8}\textbf{.379} & \cellcolor{blue!8}\textbf{.361} & \cellcolor{blue!8}\textbf{.414} & \cellcolor{blue!8}\textbf{.467} & \cellcolor{blue!8}\textbf{.540} & \cellcolor{blue!8}\textbf{.165} & \cellcolor{blue!8}\textbf{.197} & \cellcolor{blue!8}\textbf{.234} & \cellcolor{blue!8}\textbf{.289} & \cellcolor{blue!8}\underline{.110} & \cellcolor{blue!8}\textbf{.188} & \cellcolor{blue!8}\textbf{.303} & \cellcolor{blue!8}\textbf{.926} & \cellcolor{blue!8}\textbf{.166} & \cellcolor{blue!8}\textbf{.209} & \cellcolor{blue!8}\textbf{.264} & \cellcolor{blue!8}\textbf{.326} \\
\midrule
\rowcolor{gray!20}
\multicolumn{2}{c|}{\textbf{FreTA Avg. Improv.}} & \multicolumn{4}{c|}{6.73\% $\uparrow$} & \multicolumn{4}{c|}{10.24\% $\uparrow$} & \multicolumn{4}{c|}{10.96\% $\uparrow$} & \multicolumn{4}{c|}{5.76\% $\uparrow$} & \multicolumn{4}{c|}{15.59\% $\uparrow$} & \multicolumn{4}{c}{8.91\% $\uparrow$} \\
\bottomrule
\end{tabular}%
}
\vspace{-1em}
\end{table*}

\section{Experiments}
\label{sec:experiments}
We evaluate FreTA along four dimensions: \textbf{(RQ1)} adaptation
performance, \textbf{(RQ2)} generalization across backbones,
\textbf{(RQ3)} component contributions, and \textbf{(RQ4)} the
parameter--accuracy trade-off.

\subsection{Experimental Setup}

\textbf{Datasets.} We use ETTh1, ETTh2, ETTm1, ETTm2~\cite{Informer}, Exchange~\cite{lai2018}, and Weather~\cite{Autoformer}, with 6:2:2 train/validation/test splits for ETT and 7:1:2 otherwise.

\textbf{Backbones.} We evaluate iTransformer~\cite{iTransformer} and PatchTST~\cite{PatchTST}; DLinear~\cite{DLinear} and OLS~\cite{OLS}; and FreTS~\cite{FreTS} and MICN~\cite{MICN}, covering Transformer, linear, and MLP architectures.

\textbf{Baselines.} We compare FreTA against: (1) \textit{Baseline}: the frozen pre-trained model without adaptation; (2) \textit{TAFAS}~\cite{TAFAS}: gated calibration with periodicity-aware scheduling; (3) \textit{PETSA}~\cite{PETSA}: low-rank time-domain adapters.

\textbf{Implementation Details.} We fix the lookback window $L=96$ and evaluate across four forecast horizons $H \in \{96, 192, 336, 720\}$. The adaptation step $p$ follows PAAS~\cite{TAFAS}. All experiments are conducted on an NVIDIA A800 GPU. Dataset statistics and complete hyperparameter settings are provided in Appendices A.2--A.3.

%==============================================================================
% MAIN RESULTS ANALYSIS
%==============================================================================

\subsection{Main Results (RQ1 \& RQ2)}
\label{sec:main_res}
Table~\ref{tab:main_results} presents comprehensive comparisons across all experimental configurations. We highlight four key findings that validate our design motivations.

\textbf{State-of-the-Art Performance.} FreTA achieves the best MSE in the majority of benchmarks (139 out of 144 configurations), establishing a new state-of-the-art for TSF-TTA. On average, FreTA reduces MSE by \textbf{9.70\%} compared to the non-adapted baseline, substantially outperforming TAFAS (3.28\%) and PETSA (2.97\%). This margin is particularly significant given that FreTA uses orders of magnitude fewer parameters than competing methods (see Section~\ref{sec:efficiency}). 

\textbf{Resolving Spectral Entanglement via Global Adaptation.} The performance advantage of FreTA \textit{amplifies with forecast horizon}. The average improvement increases from 5.15\% at $H=96$ to 15.80\% at $H=720$. This trend directly validates our motivation: FreTA's frequency-domain operations provide a global view that effectively decouples and corrects long-range periodic distortions.

\textbf{Addressing Spatial Maladaptation via Cross-Variate Mixing.} FreTA demonstrates exceptional efficacy on the Weather dataset (8.91\% average improvement), which contains 21 meteorological indicators with complex interdependencies. This result validates the effectiveness of the Spectral Cross-Variate Mixer in capturing evolving inter-channel correlations. FreTA's spectral mixing enables dynamic recalibration of multivariate structure with minimal parameters.

\textbf{Universal Applicability Across Architectures.} FreTA consistently improves the average MSE of all six backbones across Transformer, Linear, and MLP paradigms, with the largest gain on MICN (12.85\%), supporting broad plug-and-play applicability across architectural families.

\textbf{Additional Comparisons.} Table 1 evaluates each method in its complete form under the same delayed-feedback stream and PAAS schedule. To isolate replay, FreTA$^{\dagger}$ removes all replay-related operations and follows the official TAFAS protocol, yet still outperforms TAFAS and PETSA in 134/144 settings (Appendix B.5). Under a unified protocol, FreTA also outperforms DynaTTA~\cite{ShiftAwareTTA}, COSA, and FAC in 143/144, 138/144, and 134/144 settings, respectively (Appendix B.2).

%==============================================================================
% ABLATION STUDY
%==============================================================================

\subsection{Ablation Study (RQ3)}
\label{sec:ablation}

To quantify the contribution of each component, we conduct systematic ablation experiments on the ETTm1 dataset using DLinear and iTransformer as backbones. Table~\ref{tab:ablation} reports MSE when removing: (1) the Legendre Trend Adapter (LTA), (2) the Spectral Cross-Variate Mixer (SCVM), (3) the Experience Replay mechanism, and (4) the Horizon-Scaled Shrinkage (HSS) in the Spectrum Shaper.

\begin{table}[h]
\centering
\caption{Ablation study on ETTm1 with DLinear and iTransformer;
all components contribute.}
\vspace{-1em}
\label{tab:ablation}
\renewcommand{\arraystretch}{1.05}
\setlength{\tabcolsep}{4pt}
\small
\resizebox{\linewidth}{!}{%
\begin{tabular}{@{}l|cccc|cccc@{}}
\toprule
Method & \multicolumn{4}{c|}{\textbf{DLinear}} & \multicolumn{4}{c}{\textbf{iTransformer}} \\
\midrule
Horizon $H$ & 96 & 192 & 336 & 720 & 96 & 192 & 336 & 720 \\
\midrule
\rowcolor{blue!8}
\textbf{Full (FreTA)} & \textbf{.3416} & \textbf{.4046} & \textbf{.4658} & \textbf{.5303} & \textbf{.3300} & \textbf{.3886} & \textbf{.4511} & \textbf{.5248} \\
w/o LTA & .3438 & .4081 & .4711 & .5345 & .3341 & .3960 & .4617 & .5312 \\
w/o SCVM & .3442 & .4079 & .4700 & .5354 & .3344 & .3916 & .4578 & .5328 \\
w/o Replay & .3433 & .4078 & .4725 & .5381 & .3320 & .3899 & .4540 & .5311 \\
w/o HSS & \textbf{.3416} & .4055 & .4669 & .5337 & \textbf{.3300} & .3904 & .4540 & .5324 \\
\bottomrule
\end{tabular}
}
\end{table}

\textbf{Legendre Trend Adapter.} Removing LTA consistently degrades performance across all examined configurations. For iTransformer, the error increase reaches 2.3\%, showing that explicit trend adaptation helps stabilize the spectral representation before frequency-domain adaptation.

\textbf{Spectral Cross-Variate Mixer.} SCVM is one of the strongest contributors. Its removal causes steady degradation on both backbones, reaching about 1.5\% on iTransformer at long horizons. This supports the role of spectral cross-variate mixing in calibrating inter-channel structure beyond channel-independent adaptation.

\textbf{Experience Replay.} Replay becomes increasingly important as the horizon grows. On DLinear, the degradation increases from 0.5\% at $H=96$ to 1.5\% at $H=720$, indicating that historical samples help maintain stable adaptation under longer-range shifts.

\textbf{Horizon-Scaled Shrinkage.} The internal HSS operation mainly benefits medium and long horizons. Removing HSS degrades all $H \ge 192$ settings and reaches a 1.4\% increase on iTransformer at $H=720$, matching its role as a fixed low-frequency calibration inside the Spectrum Shaper.
%==============================================================================
% SENSITIVITY ANALYSIS
%==============================================================================

\subsection{Sensitivity Analysis}

We study sensitivity to the active low-frequency bins
$F_{\mathrm{cut}}$ and Legendre order $K$.

\begin{figure}[h]
    \centering
    \begin{subfigure}[b]{0.48\columnwidth}
        \centering
        \includegraphics[width=\linewidth]{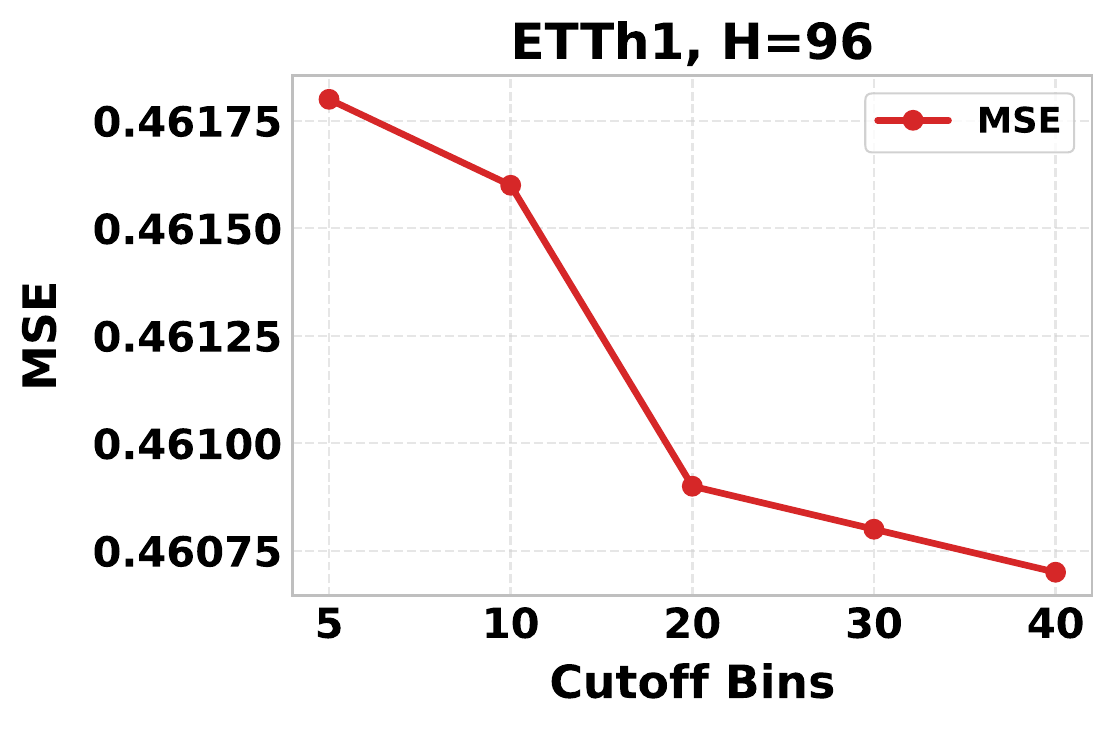}
        \vspace{-1.5em}
        \caption{$H=96$}
    \end{subfigure}
    \hfill
    \begin{subfigure}[b]{0.48\columnwidth}
        \centering
        \includegraphics[width=\linewidth]{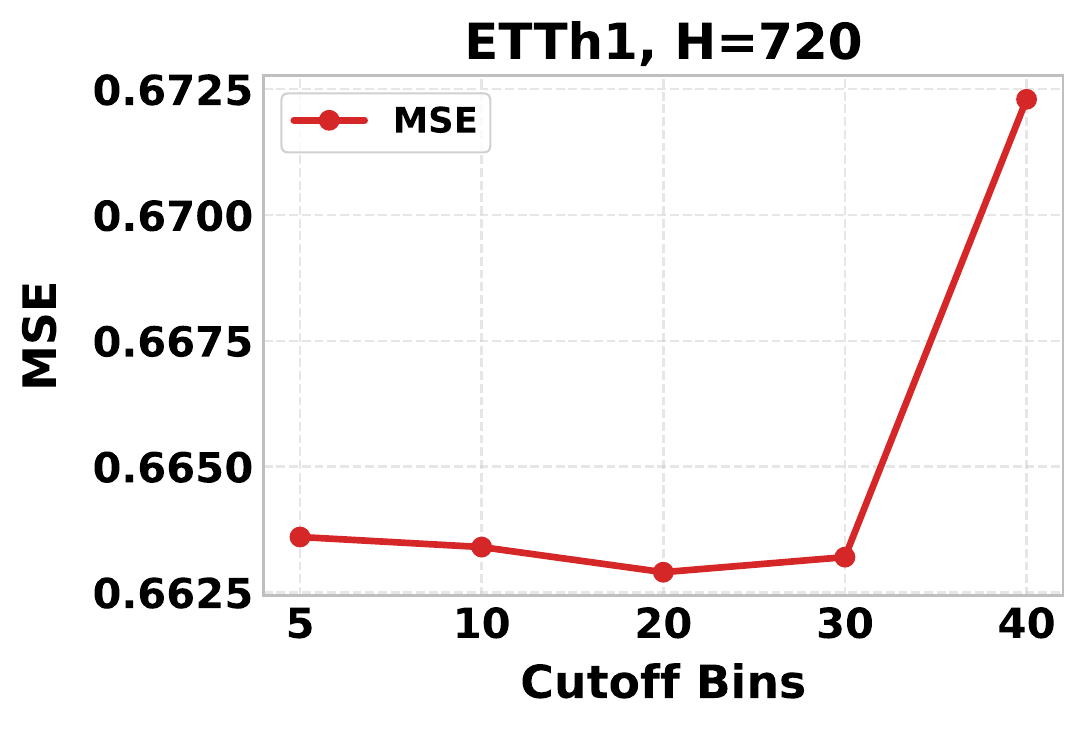}
        \vspace{-1.5em}
        \caption{$H=720$}
    \end{subfigure}
    \vspace{-0.5em}
    \caption{Sensitivity to $F_{\mathrm{cut}}$. Accuracy is stable for small-to-moderate cutoffs, while large spectral support degrades long-horizon forecasting.}
    \label{fig:cutoff_sensitivity}
    \vspace{-0.5em}
\end{figure}

\begin{figure}[h]
    \centering
    \begin{subfigure}[b]{0.48\columnwidth}
        \centering
        \includegraphics[width=\linewidth]{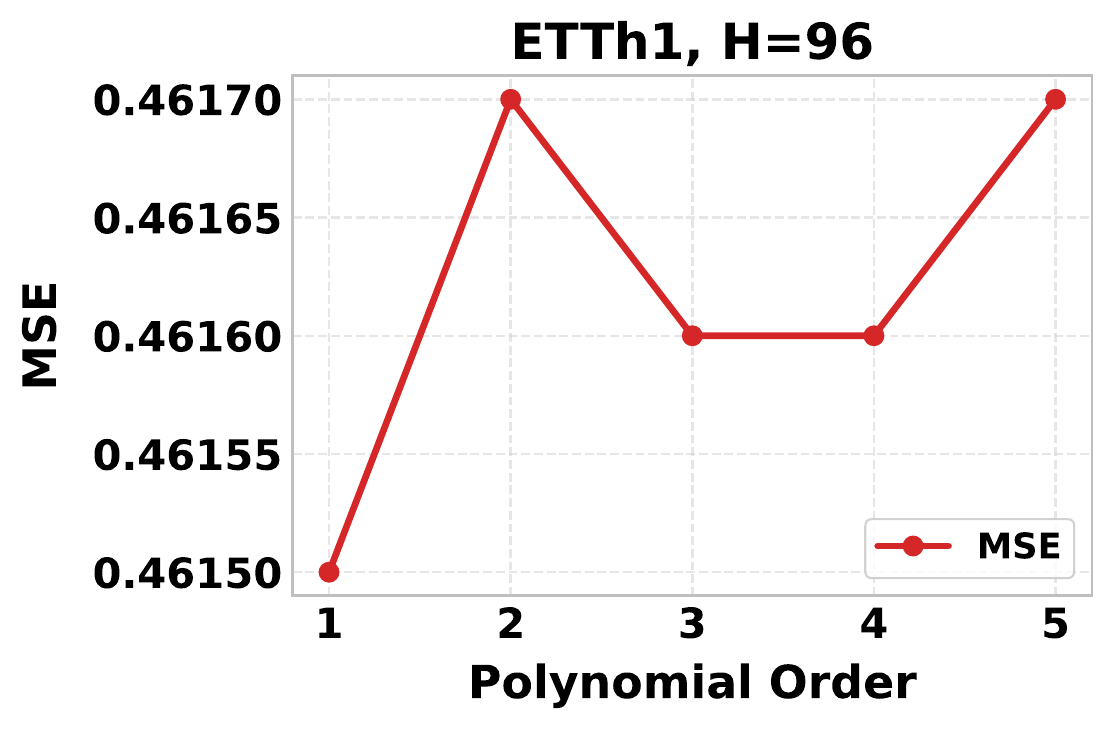}
        \vspace{-1.5em}
        \caption{$H=96$}
    \end{subfigure}
    \hfill
    \begin{subfigure}[b]{0.48\columnwidth}
        \centering
        \includegraphics[width=\linewidth]{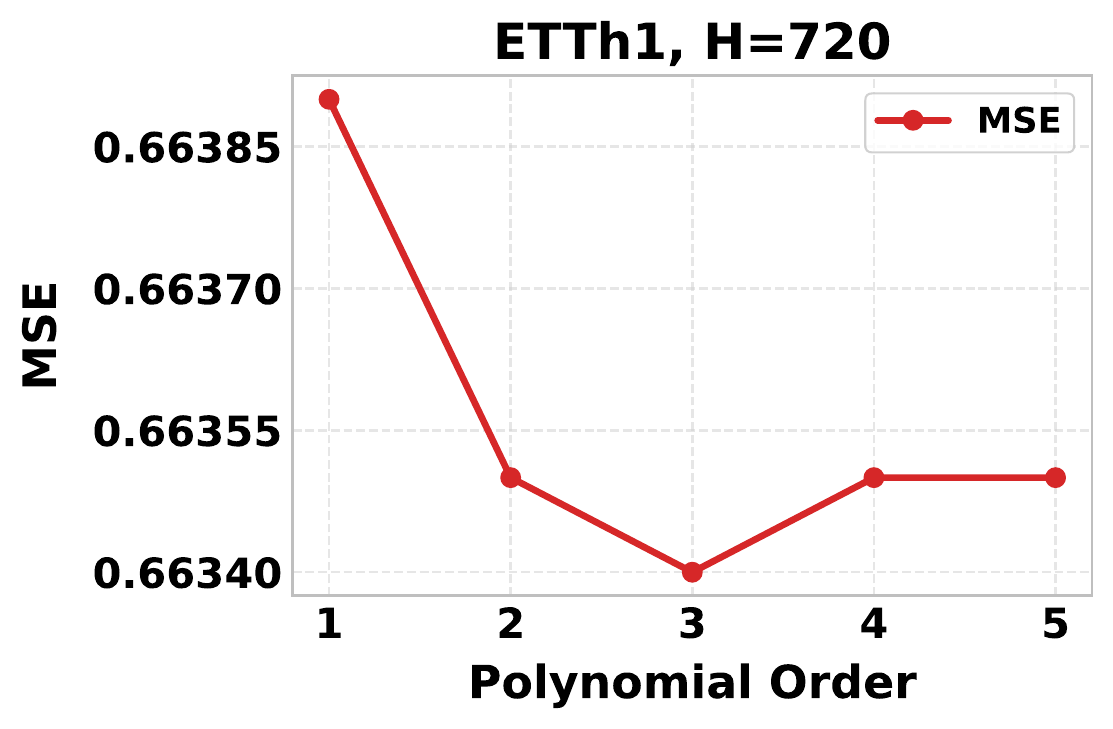}
        \vspace{-1.5em}
        \caption{$H=720$}
    \end{subfigure}
    \vspace{-0.5em}
    \caption{Sensitivity to $K$. $K=1$ suits short horizons, while $K=2$--$4$ performs best at long horizons.}
    \label{fig:polyorder_sensitivity}
    \vspace{-1em}
\end{figure}

\textbf{Number of Active Frequency Bins.}
Figure~\ref{fig:cutoff_sensitivity} shows that performance is stable
over small to moderate fixed cutoffs. At $H=96$, the MSE decreases
slightly as $F_{\mathrm{cut}}$ increases, whereas at $H=720$ it remains
stable for $F_{\mathrm{cut}}\in\{5,10,20,30\}$ but degrades noticeably
at $F_{\mathrm{cut}}=40$. The default $F_{\mathrm{cut}}=10$ therefore
provides a compact and competitive choice across horizons, supporting
the use of a small fixed spectral budget for parameter-efficient
adaptation.

\textbf{Polynomial Order.} Figure~\ref{fig:polyorder_sensitivity} shows horizon-dependent optimal orders. For short horizons ($H=96$), a constant-only correction ($K=1$) suffices, with higher orders introducing slight overfitting. For long horizons ($H=720$), small higher orders ($K=2$--$4$) form the best plateau; we use $K=3$ as a compact default that captures curvature without increasing sensitivity to order selection.

%==============================================================================
% EFFICIENCY ANALYSIS
%==============================================================================

\subsection{Efficiency Analysis (RQ4)}
\label{sec:efficiency}

\begin{figure}[h]
    \centering
    \begin{subfigure}[b]{0.48\columnwidth}
        \centering
        \includegraphics[width=\linewidth]{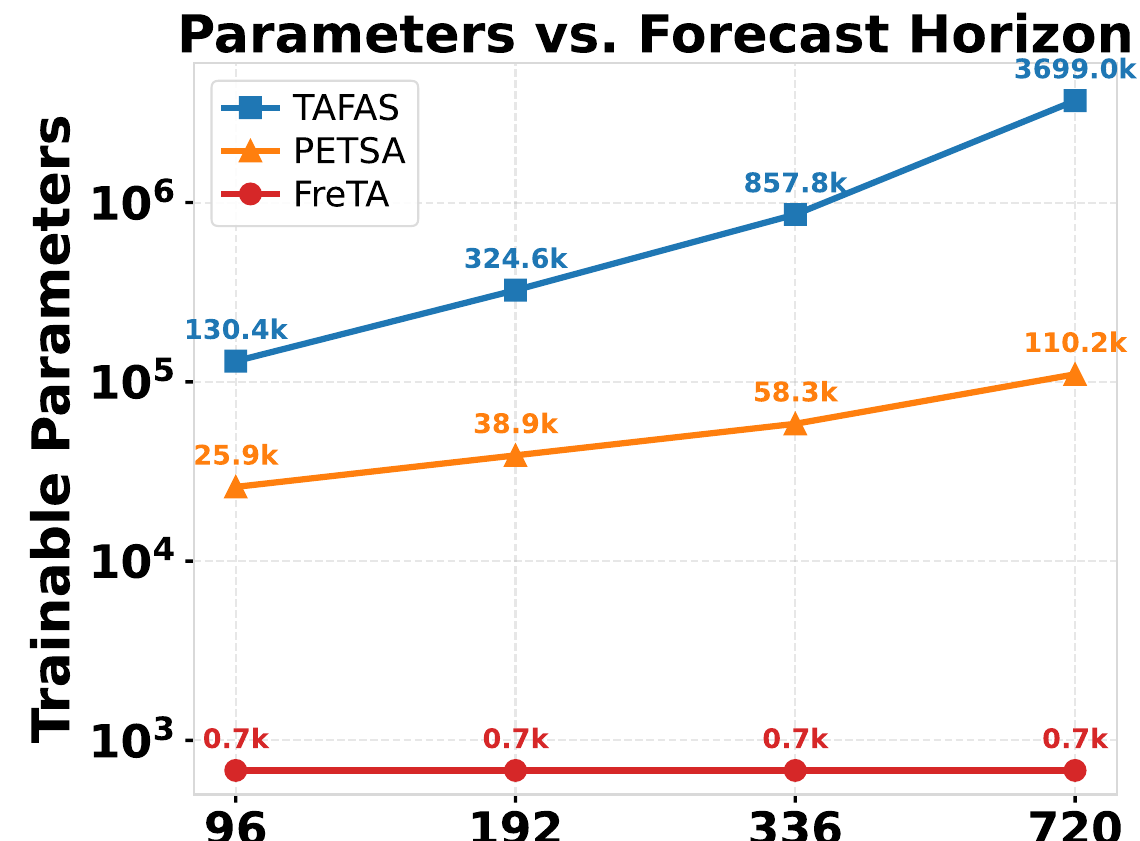}
        \vspace{-1.5em}
        \caption{Parameter scaling}
    \end{subfigure}
    \hfill
    \begin{subfigure}[b]{0.48\columnwidth}
        \centering
        \includegraphics[width=\linewidth]{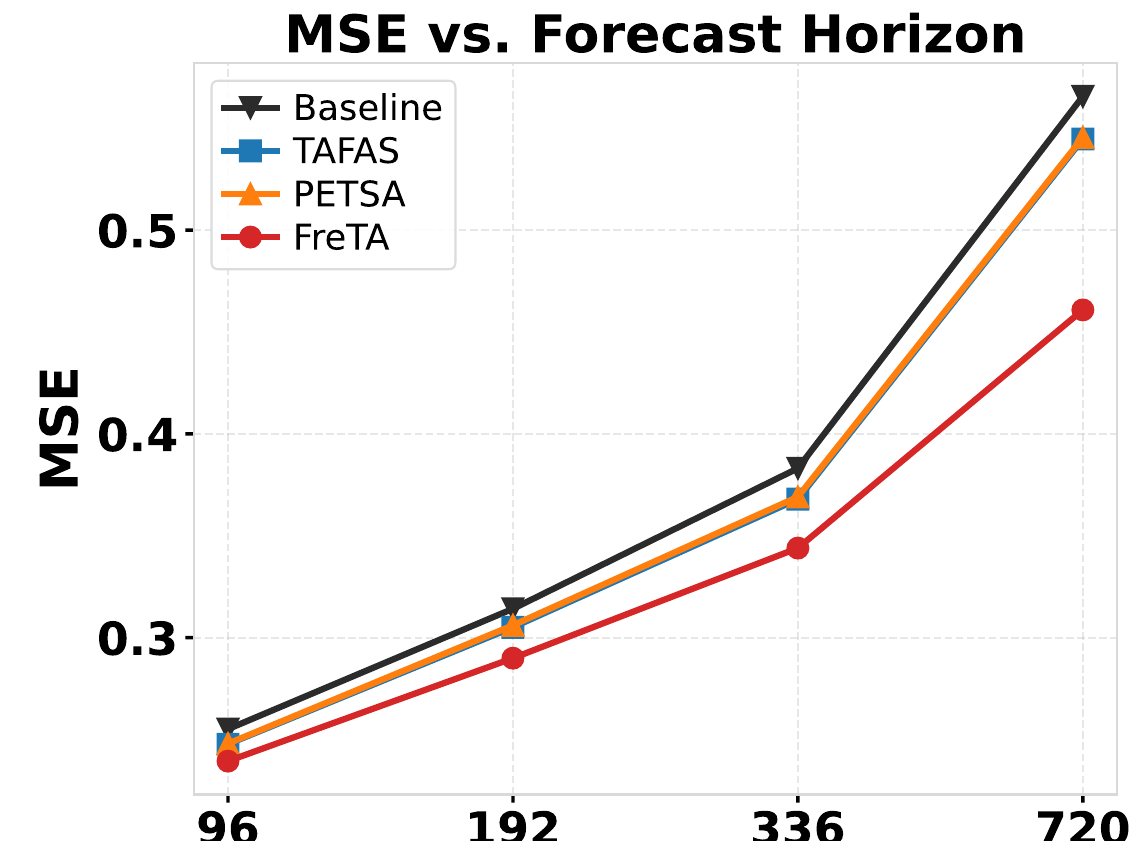}
        \vspace{-1.5em}
        \caption{MSE comparison}
    \end{subfigure}
    \vspace{-0.5em}
    \caption{Left: default-setting parameter scaling on ETTm1 with iTransformer (680 parameters). Right: mean MSE at each forecast horizon over the 36 dataset--backbone combinations in Table~\ref{tab:main_results}.}
    \label{fig:efficiency}
    \vspace{-1em}
\end{figure}

A distinguishing advantage of FreTA is its \textit{extreme parameter efficiency} combined with superior forecasting accuracy. Figure~\ref{fig:efficiency} shows default-setting parameter scaling on ETTm1 with iTransformer (left) and mean MSE at each forecast horizon over the 36 dataset--backbone combinations in Table~\ref{tab:main_results} (right).

\textbf{Constant Parameter Scaling.} While TAFAS and PETSA exhibit parameter growth with forecast horizon (due to time-domain operations that scale with $H$), FreTA maintains a \textit{strictly constant} count of 680 effective trainable parameters under the default setting. This empirically validates our complexity analysis in Eq.~\eqref{eq:efficiency}: FreTA's parameter count is $O(C)$, \textit{completely decoupled} from both lookback length $L$ and horizon $H$. This property makes FreTA exceptionally suitable for long-term forecasting and resource-constrained deployment.

\textbf{Superior Performance with Minimal Overhead.} Crucially, this parameter reduction does not compromise accuracy. At $H=720$, FreTA achieves the lowest mean MSE across the 36 dataset--backbone combinations, while in the default ETTm1/iTransformer setting it uses approximately \textbf{5440$\times$ fewer parameters} than TAFAS and \textbf{162$\times$ fewer} than PETSA. This result suggests that learning compact spectral representations is more effective than fitting high-dimensional time-domain corrections for non-stationary shifts. Runtime, memory overhead, and empirical scaling with the channel dimension are reported in Appendices B.8--B.9.

\section{Conclusions and Limitations}
In this paper, we propose FreTA, a novel frequency-domain test-time adaptation framework designed to tackle non-stationary distribution shifts in time series forecasting. By combining a Legendre Trend Adapter and a Spectral Cross-Variate Mixer, FreTA jointly models low-order structural corrections and cross-variate spectral dependencies during online adaptation. FreTA achieves state-of-the-art accuracy with negligible overhead, serving as a plug-and-play solution for enhancing pre-trained models against non-stationary shifts.

While FreTA demonstrates remarkable performance in time
series forecasting, extending spectral
shaping to anomaly detection and classification under distribution
shift remains future work.

\bibliography{sample-base}

\appendix

\section{More Details of FreTA}
\subsection{Complete Online Adaptation Procedure}
Algorithm~\ref{alg:freta} summarizes the complete online adaptation procedure.

\begin{algorithm}[htbp]
\caption{FreTA under Delayed Feedback}
\label{alg:freta}
\footnotesize
\begin{algorithmic}[1]
\REQUIRE Frozen backbone $f_\theta$, adapter parameters $\phi$,
learning rate $\eta$, replay weight $\lambda$, lengths $L,H$,
and HSS strength $\rho$
\REQUIRE Test stream $\{\mathbf{X}_t\}_{t=1}^{N}$ with delayed targets

\STATE $g_H\leftarrow
\exp\!\left[-\rho\tanh\!\left(2\log\frac{H}{L}\right)\right]$,
$\mathcal{Q}\leftarrow\emptyset$,
$\mathcal{B}\leftarrow\emptyset$

\FOR{each PAAS batch $b$ of $p+1$ consecutive windows $\mathbf{X}_b$}
    \STATE Enqueue $\mathbf{X}_b$ into pending queue $\mathcal{Q}$

    \FORALL{pending PAAS batches $(\mathbf{X}_j,\mathbf{Y}_j)\in\mathcal{Q}$ newly fully observed}
        \STATE Store $(\mathbf{X}_j,\mathbf{Y}_j)$ in replay buffer $\mathcal{B}$ (FIFO); remove from $\mathcal{Q}$
        \STATE $\phi\leftarrow\phi-\eta\nabla_{\phi}
        \mathcal{L}_{\mathrm{MSE}}
        ((\mathbf{X}_j,\mathbf{Y}_j);\phi,g_H)$
    \ENDFOR

    \STATE $\widehat{\mathbf{Y}}_b^{\mathrm{prior}}
    \leftarrow
    \mathrm{FreTA}(\mathbf{X}_b;f_\theta,\phi,g_H)$

    \STATE $\mathcal{L}\leftarrow
    \mathcal{L}_{\mathrm{MSE}}(\widehat{\mathbf{Y}}_b^{\mathrm{prior}}[0,1{:}p],\mathbf{Y}_b[0,1{:}p];\phi,g_H)$
    \IF{$\mathcal{B}\neq\emptyset$}
        \STATE Sample a past PAAS batch $(\mathbf{X}_r,\mathbf{Y}_r)\sim\mathcal{B}$
        \STATE $\mathcal{L}\leftarrow\mathcal{L}
        +\lambda\mathcal{L}_{\mathrm{MSE}}
        ((\mathbf{X}_r,\mathbf{Y}_r);\phi,g_H)$
    \ENDIF
    \STATE $\phi\leftarrow
    \phi-\eta\nabla_{\phi}\mathcal{L}$

    \STATE $\widehat{\mathbf{Y}}_b\leftarrow\mathrm{FreTA}(\mathbf{X}_b;f_\theta,\phi,g_H)$; keep already-issued prefixes fixed ($\widehat{\mathbf{Y}}_b[i,1{:}p{-}i]\leftarrow\widehat{\mathbf{Y}}_b^{\mathrm{prior}}[i,1{:}p{-}i]$ for $p{-}i>0$)
    \STATE Output $\widehat{\mathbf{Y}}_b$
\ENDFOR
\end{algorithmic}
\end{algorithm}
\subsection{Dataset Description}
To evaluate our proposed FreTA, we conduct extensive experiments on seven popular real-world datasets, covering various domains, including energy, economics, and weather:  ETT~\cite{Informer} contains 7 factors of electricity transformers from July 2016 to July 2018. It has four subsets where ETTh1 and ETTh2 are recorded per hour, and ETTm1 and ETTm2 are recorded every 15 minutes. The Exchange dataset~\cite{lai2018} records daily exchange rates of eight different countries ranging from 1990 to 2016. Weather~\cite{Autoformer} contains 21 meteorological indicators, recorded every 10 minutes for the year 2020. Electricity~\cite{lai2018} records the hourly electricity consumption data of 321 clients. We follow the standard protocol~\cite{TAFAS} and split all datasets into training, validation, and test sets in chronological order by the ratio of 6:2:2 for the ETT datasets and 7:1:2 for the other datasets. Table~\ref{tab:datasets_summary} summarizes the details of datasets.
\begin{table}[h]
\centering
\caption{Summary of benchmarks used in our experiments.}
\label{tab:datasets_summary}
\renewcommand{\arraystretch}{1.1}
\setlength{\tabcolsep}{8pt}
\resizebox{\linewidth}{!}{%
\begin{tabular}{@{}lcccc@{}}
\toprule
\textbf{Dataset} & \textbf{Channels} & \textbf{Frequency} & \textbf{Timesteps} & \textbf{Domain} \\
\midrule
ETTh1 & 7 & 1 hour & 17,420 & Energy \\
ETTh2 & 7 & 1 hour & 17,420 & Energy \\
ETTm1 & 7 & 15 mins & 69,680 & Energy \\
ETTm2 & 7 & 15 mins & 69,680 & Energy \\
Exchange & 8 & 1 day & 7,588 & Finance \\
Weather & 21 & 10 mins & 52,696 & Meteorology \\
Electricity & 321 & 1 hour & 26,304 & Energy \\
\bottomrule
\end{tabular}
}
\end{table}

\subsection{Implementation Details}
\label{app:details}
All experiments were conducted using a single NVIDIA A800
GPU (80\,GB) on a Rocky Linux 8.10 server equipped with
Intel Xeon Platinum 8358 CPUs and 468\,GiB RAM.
We used Python 3.10, PyTorch 2.6.0, NumPy 1.26.4,
pandas 1.5.3, and scikit-learn 1.7.2. We selected six representative pre-trained models as frozen backbones: iTransformer, PatchTST, DLinear, OLS, FreTS, and MICN. For all models, the look-back window size $L$ was fixed at 96, and the forecast horizon $H$ was evaluated across $\{96, 192, 336, 720\}$. We utilized the official implementations and ensured that the backbones were not updated during the inference phase. During test-time adaptation, we optimized the adapter parameters using the Adam optimizer. We conducted a comprehensive grid search for key hyperparameters. Specifically, the learning rate $\eta$ was searched within the range $\{10^{-3}, 3\times10^{-3}, 5\times10^{-3}, 7\times10^{-3}, 10^{-2}\}$, the polynomial order $K$ was searched within the range $\{1,3,5\}$, and the cutoff frequency was searched within $\{10,20,30\}$. We set the balancing coefficient of replay loss $\lambda$ to 1, the size of the replay buffer to 50, the HSS strength $\rho$ to 0.20, and the weight decay value to 0. The rank of the Spectral Cross-Variate Mixer, $R$, was set to 16. Table~\ref{tab:hyperparams} details the hyperparameter search space and final configurations. 

\begin{table}[h]
\centering
\caption{Hyperparameter search space and default values.}
\label{tab:hyperparams}
\renewcommand{\arraystretch}{1.3}
\setlength{\tabcolsep}{3pt}
\resizebox{\linewidth}{!}{%
\begin{tabular}{@{}lcc@{}}
\toprule
\textbf{Hyperparameter} & \textbf{Search Space} & \textbf{Default} \\
\midrule
Learning rate $\eta$ & $\{10^{-3}, 3\times10^{-3}, 5\times10^{-3}, 7\times10^{-3}, 10^{-2}\}$ & $10^{-3}$ \\
Polynomial order $K$ & $\{1, 3, 5\}$ & 3 \\
Cutoff frequency $F_{\text{cut}}$ & $\{10, 20, 30\}$ & 10 \\
Replay loss weight $\lambda$ & --- & 1.0 \\
Replay buffer size & --- & 50 \\
Low-rank factor $R$ & --- & $\min(C, 16)$ \\
HSS strength $\rho$ & --- & 0.20 \\
Weight decay & --- & 0 \\
Optimizer & --- & Adam \\
\bottomrule
\end{tabular}
}
\end{table}

\subsection{Evaluation Metrics}
Let $N$ denote the number of forecasting windows, $H$ the
forecast horizon, and $C$ the number of variables. We evaluate
forecasting performance using
\begin{equation}
\mathrm{MSE}
=
\frac{1}{NHC}
\sum_{n=1}^{N}
\sum_{h=1}^{H}
\sum_{c=1}^{C}
(\hat{y}_{n,h,c}-y_{n,h,c})^2,
\end{equation}
and
\begin{equation}
\mathrm{MAE}
=
\frac{1}{NHC}
\sum_{n=1}^{N}
\sum_{h=1}^{H}
\sum_{c=1}^{C}
|\hat{y}_{n,h,c}-y_{n,h,c}|.
\end{equation}
MSE is adopted as the primary metric following standard
time-series forecasting protocols and emphasizes large forecasting
errors. MAE is additionally reported to evaluate whether the
improvements remain consistent under a metric that is less sensitive
to large errors. Lower values indicate better performance.

\subsection{Details of Periodicity-Aware Adaptation Scheduling (PAAS)}
In our test-time adaptation framework, determining the appropriate adaptation frequency is crucial. We adopt the Periodicity-Aware Adaptation Scheduling (PAAS) proposed by TAFAS~\cite{TAFAS}, which dynamically adjusts the batch size of test-time updates based on the intrinsic periodicity of the data.

Let $\mathbf{X}_{t} \in \mathbb{R}^{L \times C}$ denote the look-back window at time step $t$, where $L$ is the look-back window length and $C$ is the number of variables. PAAS determines the adaptive interval $p$ through the following steps:

\begin{itemize}
    \item \textbf{Bias Removal:} To focus purely on periodic fluctuations and avoid the influence of the DC component (zero frequency), the mean of the input window is subtracted:
    \begin{equation}
        \mathbf{X}'_{t} = \mathbf{X}_{t} - \text{mean}(\mathbf{X}_{t}),
    \end{equation}
    where the mean is calculated along the temporal dimension.
    
    \item \textbf{Dominant Frequency Identification:} We apply the Fast Fourier Transform (FFT) to each variable in the centered input $\mathbf{X}'_{t}$ to compute the spectral energy. PAAS first identifies the representative variable $c^*$ that possesses the highest total signal power, and subsequently finds its dominant frequency component $f^*$:
    \begin{align}
        c^* &= \underset{c}{\arg\max} \sum_{f} \left\| \text{FFT}(\mathbf{X}'_{t})_c \right\|^2, \\
        f^* &= \underset{f}{\arg\max} \left\| \text{FFT}(\mathbf{X}'_{t})_{c^*} \right\|^2.
    \end{align}
    
    \item \textbf{Period Calculation:} The adaptation length $p$ is derived from the identified dominant frequency $f^*$:
    \begin{equation}
        p = \left\lfloor \frac{L}{f^*} \right\rfloor.
    \end{equation}
\end{itemize}

Once the period $p$ is determined at time $t$, PAAS groups the next $p+1$ consecutive rolling windows into a batch. The prefix update uses the $p$ observed target steps of the first window in the batch (together with experience replay), while a delayed full-window update uses the entire batch once all targets are revealed. Following each batch, PAAS is re-triggered on the next look-back window to calculate the subsequent adaptation interval.

\section{Further Experiments}
\subsection{Comparison on the Electricity Dataset}
Table~\ref{tab:electricity_res} presents the adaptation performance on the Electricity dataset~\cite{lai2018}, which is characterized by high dimensionality ($C=321$). FreTA achieves superior performance across the majority of settings, particularly on iTransformer and DLinear backbones, which validates the efficacy of our Spectral Cross-Variate Mixer in capturing complex inter-variate dependencies. We observe that existing methods like TAFAS and PETSA suffer from negative adaptation and yield errors higher than the frozen baseline in some cases. In contrast, FreTA successfully reduces the error, demonstrating the effectiveness of our framework.
\begin{table*}[t]
\caption{Comparison results on the Electricity dataset.}
\label{tab:electricity_res}
\resizebox{\textwidth}{!}{%
\begin{tabular}{@{}ccccccccccccc@{}}
\toprule
& \multicolumn{4}{c}{\textbf{iTransformer}} & \multicolumn{4}{c}{\textbf{DLinear}} & \multicolumn{4}{c}{\textbf{FreTS}} \\ \midrule
& Baseline & TAFAS & PETSA & FreTA & Baseline & TAFAS & PETSA & FreTA & Baseline & TAFAS & PETSA & FreTA \\ \midrule
\multicolumn{1}{c|}{96} & 0.1743 & 0.1731 & 0.1724 & \multicolumn{1}{c|}{\textbf{0.1690}} & 0.2237 & 0.2218 & 0.2205 & \multicolumn{1}{c|}{\textbf{0.2095}} & 0.1823 & 0.1795 & 0.1786 & \textbf{0.1765} \\
\multicolumn{1}{c|}{192} & 0.1880 & 0.1866 & 0.1857 & \multicolumn{1}{c|}{\textbf{0.1806}} & 0.2402 & 0.2390 & 0.2367 & \multicolumn{1}{c|}{\textbf{0.2184}} & 0.1878 & 0.1862 & 0.1857 & \textbf{0.1791} \\
\multicolumn{1}{c|}{336} & 0.2064 & 0.2056 & 0.2042 & \multicolumn{1}{c|}{\textbf{0.1984}} & 0.2449 & 0.2439 & 0.2418 & \multicolumn{1}{c|}{\textbf{0.2319}} & 0.2054 & 0.2037 & 0.2034 & \textbf{0.1956} \\
\multicolumn{1}{c|}{720} & 0.2360 & 0.2361 & 0.2363 & \multicolumn{1}{c|}{\textbf{0.2302}} & 0.2854 & 0.2846 & 0.2841 & \multicolumn{1}{c|}{\textbf{0.2708}} & 0.2480 & 0.2463 & 0.2468 & \textbf{0.2373} \\
\midrule
& \multicolumn{4}{c}{\textbf{PatchTST}} & \multicolumn{4}{c}{\textbf{OLS}} & \multicolumn{4}{c}{\textbf{MICN}} \\ \midrule
& Baseline & TAFAS & PETSA & FreTA & Baseline & TAFAS & PETSA & FreTA & Baseline & TAFAS & PETSA & FreTA \\ \midrule
\multicolumn{1}{c|}{96} & 0.1803 & 0.1773 & 0.1785 & \multicolumn{1}{c|}{\textbf{0.1680}} & 0.1975 & 0.1938 & 0.1947 & \multicolumn{1}{c|}{\textbf{0.1892}} & 0.1827 & 0.1752 & 0.1860 & \textbf{0.1508} \\
\multicolumn{1}{c|}{192} & 0.1892 & 0.1859 & 0.1863 & \multicolumn{1}{c|}{\textbf{0.1761}} & 0.1972 & 0.1966 & 0.1979 & \multicolumn{1}{c|}{\textbf{0.1872}} & 0.1928 & 0.1888 & 0.1976 & \textbf{0.1643} \\
\multicolumn{1}{c|}{336} & 0.2049 & 0.2007 & 0.2001 & \multicolumn{1}{c|}{\textbf{0.1923}} & 0.2120 & 0.2134 & 0.2159 & \multicolumn{1}{c|}{\textbf{0.1994}} & 0.1970 & 0.1978 & 0.2036 & \textbf{0.1760} \\
\multicolumn{1}{c|}{720} & 0.2448 & 0.2423 & 0.2407 & \multicolumn{1}{c|}{\textbf{0.2331}} & 0.2539 & 0.2570 & 0.2743 & \multicolumn{1}{c|}{\textbf{0.2412}} & 0.2181 & 0.2219 & 0.2276 & \textbf{0.2014} \\
\bottomrule
\end{tabular}%
}
\end{table*}

\subsection{Comparison with DynaTTA, COSA, and FAC}

We further compare FreTA with DynaTTA~\cite{ShiftAwareTTA}, COSA~\cite{COSA}, and FAC~\cite{FAC}. DynaTTA dynamically adjusts adaptation rates and gates according to estimated distribution shifts, COSA applies a context-aware output-space residual adapter, and FAC performs lightweight frequency-domain affine correction with residual gating. Because different TSF-TTA baselines adopt different online update schedules and label-availability implementations across code releases, we evaluate COSA and FAC under the same FreTA test-time protocol to ensure a controlled architectural comparison. For COSA, we keep its adapter architecture and official hyperparameters unchanged. For FAC, we implement it strictly following the paper and search the learning rate over $\{10^{-3}, 3\times10^{-3}, 5\times10^{-3}, 7\times10^{-3}, 10^{-2}\}$. AdaNODEs~\cite{AdaNODEs} and STEPS~\cite{STEPS} are not included because the former is a label-free, NODE-specific method evaluated on different benchmarks, while the latter requires an offline-trained error-memory decoder and follows a non-gradient prefix-error propagation protocol. Table~\ref{tab:dynatta} shows that FreTA achieves the lowest MSE in 136 out of 144 settings, outperforming DynaTTA in 143 settings, COSA in 138 settings, and FAC in 134 settings.

\begin{table*}[!t]
\centering
\caption{MSE comparison between DynaTTA, COSA, FAC, and FreTA. \textbf{Bold} indicates the best performance. \underline{Underline} indicates the second-best result. \colorbox{blue!8}{Blue shading} highlights FreTA results. Lower is better.}
\vspace{-1em}
\label{tab:dynatta}
\renewcommand{\arraystretch}{1.2}
\setlength{\aboverulesep}{0.2ex}
\setlength{\belowrulesep}{0.2ex}
\setlength{\tabcolsep}{3.2pt}
\footnotesize
\resizebox{\textwidth}{!}{%
\begin{tabular}{@{}cc|cccc|cccc|cccc|cccc|cccc|cccc@{}}
\toprule
& & \multicolumn{4}{c|}{\textbf{ETTh1}} & \multicolumn{4}{c|}{\textbf{ETTh2}} & \multicolumn{4}{c|}{\textbf{ETTm1}} & \multicolumn{4}{c|}{\textbf{ETTm2}} & \multicolumn{4}{c|}{\textbf{Exchange}} & \multicolumn{4}{c}{\textbf{Weather}} \\
\cmidrule(lr){3-6} \cmidrule(lr){7-10} \cmidrule(lr){11-14} \cmidrule(lr){15-18} \cmidrule(lr){19-22} \cmidrule(l){23-26}
\multicolumn{2}{c|}{Horizon $H$} & 96 & 192 & 336 & 720 & 96 & 192 & 336 & 720 & 96 & 192 & 336 & 720 & 96 & 192 & 336 & 720 & 96 & 192 & 336 & 720 & 96 & 192 & 336 & 720 \\
\midrule
\multicolumn{26}{c}{\cellcolor{gray!12}\textit{Transformer-based Backbones}} \\
\midrule
\multirow{4}{*}{\rotatebox[origin=c]{90}{\scriptsize\textbf{iTrans.}}}       & DynaTTA       & .454       & .545       & .579       & .707       & .279       & .353       & .445       & .503       & \underline{.350}       & .517       & .634       & .709       & .188       & .258       & .476       & .766       & .138       & .230       & .458       & \underline{.808}       & .196       & .302       & .447       & .436 \\
       & COSA       & \underline{.433}       & .503       & .567       & \underline{.669}       & \underline{.254}       & \underline{.296}       & .340       & .421       & .361       & .419       & .482       & .566       & .168       & .227       & .267       & .331       & \underline{.087}       & \underline{.179}       & .343       & .852       & .169       & .216       & .270       & .349 \\
       & FAC       & \textbf{.431}       & \underline{.501}       & \underline{.557}       & .676       & \textbf{.253}       & .298       & \underline{.334}       & \underline{.404}       & .356       & \underline{.411}       & \underline{.481}       & \underline{.558}       & \underline{.167}       & \underline{.220}       & \underline{.256}       & \underline{.322}       & \textbf{.086}       & \underline{.179}       & \underline{.342}       & .850       & \underline{.166}       & \underline{.212}       & \underline{.264}       & \underline{.338} \\
       & \cellcolor{blue!8}FreTA       & \cellcolor{blue!8}\underline{.433}       & \cellcolor{blue!8}\textbf{.494}       & \cellcolor{blue!8}\textbf{.542}       & \cellcolor{blue!8}\textbf{.631}       & \cellcolor{blue!8}\underline{.254}       & \cellcolor{blue!8}\textbf{.280}       & \cellcolor{blue!8}\textbf{.295}       & \cellcolor{blue!8}\textbf{.342}       & \cellcolor{blue!8}\textbf{.330}       & \cellcolor{blue!8}\textbf{.389}       & \cellcolor{blue!8}\textbf{.451}       & \cellcolor{blue!8}\textbf{.525}       & \cellcolor{blue!8}\textbf{.165}       & \cellcolor{blue!8}\textbf{.205}       & \cellcolor{blue!8}\textbf{.249}       & \cellcolor{blue!8}\textbf{.301}       & \cellcolor{blue!8}\underline{.087}       & \cellcolor{blue!8}\textbf{.174}       & \cellcolor{blue!8}\textbf{.283}       & \cellcolor{blue!8}\textbf{.578}       & \cellcolor{blue!8}\textbf{.163}       & \cellcolor{blue!8}\textbf{.206}       & \cellcolor{blue!8}\textbf{.257}       & \cellcolor{blue!8}\textbf{.321} \\
\cmidrule(l){2-26}
\multirow{4}{*}{\rotatebox[origin=c]{90}{\scriptsize\textbf{PatchTST}}}       & DynaTTA       & .438       & .489       & .550       & .691       & \underline{.235}       & .284       & \underline{.308}       & .426       & .389       & .463       & .488       & .546       & .159       & .204       & .253       & .339       & .091       & .203       & .502       & \underline{.871}       & .173       & .238       & .269       & .424 \\
       & COSA       & .427       & .484       & .557       & \underline{.688}       & \textbf{.234}       & .280       & .317       & .423       & .381       & .428       & .480       & .545       & .160       & .206       & .248       & .331       & \underline{.085}       & \underline{.186}       & \underline{.336}       & .875       & .170       & .214       & .266       & .349 \\
       & FAC       & \textbf{.425}       & \underline{.481}       & \underline{.546}       & .689       & \textbf{.234}       & \underline{.277}       & .310       & \underline{.406}       & \underline{.359}       & \underline{.421}       & \underline{.478}       & \underline{.542}       & \underline{.158}       & \underline{.198}       & \underline{.247}       & \underline{.320}       & \underline{.085}       & \underline{.186}       & \underline{.336}       & .873       & \underline{.164}       & \underline{.209}       & \underline{.260}       & \underline{.336} \\
       & \cellcolor{blue!8}FreTA       & \cellcolor{blue!8}\underline{.426}       & \cellcolor{blue!8}\textbf{.474}       & \cellcolor{blue!8}\textbf{.530}       & \cellcolor{blue!8}\textbf{.623}       & \cellcolor{blue!8}\underline{.235}       & \cellcolor{blue!8}\textbf{.264}       & \cellcolor{blue!8}\textbf{.284}       & \cellcolor{blue!8}\textbf{.325}       & \cellcolor{blue!8}\textbf{.340}       & \cellcolor{blue!8}\textbf{.402}       & \cellcolor{blue!8}\textbf{.455}       & \cellcolor{blue!8}\textbf{.511}       & \cellcolor{blue!8}\textbf{.156}       & \cellcolor{blue!8}\textbf{.192}       & \cellcolor{blue!8}\textbf{.240}       & \cellcolor{blue!8}\textbf{.295}       & \cellcolor{blue!8}\textbf{.084}       & \cellcolor{blue!8}\textbf{.167}       & \cellcolor{blue!8}\textbf{.272}       & \cellcolor{blue!8}\textbf{.592}       & \cellcolor{blue!8}\textbf{.163}       & \cellcolor{blue!8}\textbf{.203}       & \cellcolor{blue!8}\textbf{.252}       & \cellcolor{blue!8}\textbf{.320} \\
\midrule
\multicolumn{26}{c}{\cellcolor{gray!12}\textit{Linear-based Backbones}} \\
\midrule
\multirow{4}{*}{\rotatebox[origin=c]{90}{\scriptsize\textbf{DLinear}}}       & DynaTTA       & .474       & .537       & .567       & .720       & .235       & .365       & .343       & .445       & .384       & .483       & .582       & .622       & .165       & .198       & .257       & .415       & .122       & .220       & .467       & \underline{.861}       & .237       & .345       & .631       & .478 \\
       & COSA       & .462       & .514       & .566       & \underline{.688}       & .231       & .284       & .327       & .412       & \underline{.348}       & \underline{.417}       & \underline{.483}       & .559       & .160       & .193       & .233       & .305       & \underline{.091}       & .181       & .326       & .887       & .190       & .233       & .279       & .357 \\
       & FAC       & \underline{.459}       & \underline{.510}       & \underline{.556}       & .690       & \textbf{.229}       & \underline{.282}       & \underline{.320}       & \underline{.399}       & .349       & \underline{.417}       & .484       & \underline{.553}       & \underline{.157}       & \underline{.190}       & \underline{.228}       & \underline{.296}       & \textbf{.090}       & \underline{.180}       & \underline{.324}       & .885       & \underline{.173}       & \underline{.220}       & \underline{.267}       & \underline{.339} \\
       & \cellcolor{blue!8}FreTA       & \cellcolor{blue!8}\textbf{.454}       & \cellcolor{blue!8}\textbf{.501}       & \cellcolor{blue!8}\textbf{.543}       & \cellcolor{blue!8}\textbf{.646}       & \cellcolor{blue!8}\underline{.230}       & \cellcolor{blue!8}\textbf{.272}       & \cellcolor{blue!8}\textbf{.292}       & \cellcolor{blue!8}\textbf{.333}       & \cellcolor{blue!8}\textbf{.342}       & \cellcolor{blue!8}\textbf{.405}       & \cellcolor{blue!8}\textbf{.466}       & \cellcolor{blue!8}\textbf{.530}       & \cellcolor{blue!8}\textbf{.155}       & \cellcolor{blue!8}\textbf{.187}       & \cellcolor{blue!8}\textbf{.226}       & \cellcolor{blue!8}\textbf{.285}       & \cellcolor{blue!8}\textbf{.090}       & \cellcolor{blue!8}\textbf{.169}       & \cellcolor{blue!8}\textbf{.268}       & \cellcolor{blue!8}\textbf{.600}       & \cellcolor{blue!8}\textbf{.172}       & \cellcolor{blue!8}\textbf{.217}       & \cellcolor{blue!8}\textbf{.263}       & \cellcolor{blue!8}\textbf{.323} \\
\cmidrule(l){2-26}
\multirow{4}{*}{\rotatebox[origin=c]{90}{\scriptsize\textbf{OLS}}}       & DynaTTA       & .445       & .499       & .547       & .683       & .235       & .287       & .322       & .428       & .362       & .450       & .534       & .620       & .161       & .200       & .258       & .371       & .085       & .177       & .511       & \underline{.796}       & .204       & .302       & .342       & .352 \\
       & COSA       & \underline{.442}       & .497       & .551       & \underline{.675}       & .229       & .282       & .327       & .416       & \underline{.348}       & .417       & .482       & .559       & .160       & .193       & .234       & .306       & \underline{.081}       & \underline{.171}       & .320       & .836       & .190       & .231       & .280       & .357 \\
       & FAC       & \underline{.442}       & \underline{.494}       & \underline{.543}       & .678       & \textbf{.227}       & \underline{.280}       & \underline{.319}       & \underline{.401}       & .350       & \underline{.416}       & \underline{.481}       & \underline{.549}       & \underline{.158}       & \underline{.191}       & \underline{.229}       & \underline{.298}       & \textbf{.080}       & \underline{.171}       & \underline{.319}       & .834       & \underline{.179}       & \underline{.221}       & \underline{.269}       & \underline{.342} \\
       & \cellcolor{blue!8}FreTA       & \cellcolor{blue!8}\textbf{.437}       & \cellcolor{blue!8}\textbf{.483}       & \cellcolor{blue!8}\textbf{.528}       & \cellcolor{blue!8}\textbf{.635}       & \cellcolor{blue!8}\underline{.228}       & \cellcolor{blue!8}\textbf{.270}       & \cellcolor{blue!8}\textbf{.290}       & \cellcolor{blue!8}\textbf{.331}       & \cellcolor{blue!8}\textbf{.341}       & \cellcolor{blue!8}\textbf{.403}       & \cellcolor{blue!8}\textbf{.464}       & \cellcolor{blue!8}\textbf{.527}       & \cellcolor{blue!8}\textbf{.155}       & \cellcolor{blue!8}\textbf{.188}       & \cellcolor{blue!8}\textbf{.226}       & \cellcolor{blue!8}\textbf{.286}       & \cellcolor{blue!8}\textbf{.080}       & \cellcolor{blue!8}\textbf{.161}       & \cellcolor{blue!8}\textbf{.265}       & \cellcolor{blue!8}\textbf{.570}       & \cellcolor{blue!8}\textbf{.172}       & \cellcolor{blue!8}\textbf{.214}       & \cellcolor{blue!8}\textbf{.264}       & \cellcolor{blue!8}\textbf{.323} \\
\midrule
\multicolumn{26}{c}{\cellcolor{gray!12}\textit{MLP-based Backbones}} \\
\midrule
\multirow{4}{*}{\rotatebox[origin=c]{90}{\scriptsize\textbf{FreTS}}}       & DynaTTA       & .453       & .500       & .556       & .714       & .242       & .288       & .336       & .414       & .374       & .491       & .586       & .638       & .160       & .195       & .231       & \underline{.297}       & .086       & .181       & \underline{.317}       & .868       & .185       & .245       & .325       & .353 \\
       & COSA       & \underline{.441}       & .497       & .556       & \underline{.693}       & .237       & \underline{.284}       & .331       & .413       & .359       & \underline{.422}       & \underline{.486}       & .559       & .158       & .193       & .233       & .300       & \textbf{.082}       & \underline{.172}       & .322       & .837       & .181       & .224       & .273       & .354 \\
       & FAC       & \textbf{.438}       & \underline{.493}       & \underline{.548}       & .700       & \underline{.236}       & \underline{.284}       & \underline{.325}       & \underline{.411}       & \underline{.355}       & .423       & .489       & \underline{.554}       & \underline{.156}       & \underline{.191}       & \underline{.230}       & .299       & \underline{.083}       & .173       & .324       & \underline{.836}       & \underline{.170}       & \underline{.214}       & \underline{.265}       & \underline{.341} \\
       & \cellcolor{blue!8}FreTA       & \cellcolor{blue!8}.442       & \cellcolor{blue!8}\textbf{.486}       & \cellcolor{blue!8}\textbf{.534}       & \cellcolor{blue!8}\textbf{.656}       & \cellcolor{blue!8}\textbf{.235}       & \cellcolor{blue!8}\textbf{.270}       & \cellcolor{blue!8}\textbf{.289}       & \cellcolor{blue!8}\textbf{.323}       & \cellcolor{blue!8}\textbf{.339}       & \cellcolor{blue!8}\textbf{.404}       & \cellcolor{blue!8}\textbf{.465}       & \cellcolor{blue!8}\textbf{.525}       & \cellcolor{blue!8}\textbf{.154}       & \cellcolor{blue!8}\textbf{.186}       & \cellcolor{blue!8}\textbf{.222}       & \cellcolor{blue!8}\textbf{.276}       & \cellcolor{blue!8}\textbf{.082}       & \cellcolor{blue!8}\textbf{.162}       & \cellcolor{blue!8}\textbf{.266}       & \cellcolor{blue!8}\textbf{.568}       & \cellcolor{blue!8}\textbf{.169}       & \cellcolor{blue!8}\textbf{.209}       & \cellcolor{blue!8}\textbf{.259}       & \cellcolor{blue!8}\textbf{.325} \\
\cmidrule(l){2-26}
\multirow{4}{*}{\rotatebox[origin=c]{90}{\scriptsize\textbf{MICN}}}       & DynaTTA       & .515       & .569       & .650       & .878       & .266       & .320       & .363       & .474       & .415       & .552       & .621       & .595       & .206       & .231       & .262       & .366       & .118       & .233       & .502       & \underline{1.279}       & .176       & .280       & .367       & .528 \\
       & COSA       & \underline{.487}       & \underline{.550}       & .637       & \underline{.805}       & .253       & .316       & .349       & .448       & .408       & .457       & \underline{.514}       & .587       & .174       & .212       & .250       & .328       & .114       & .214       & .394       & 1.503       & .172       & .218       & .273       & \underline{.350} \\
       & FAC       & .493       & .566       & \underline{.621}       & .843       & \underline{.250}       & \underline{.314}       & \underline{.341}       & \underline{.432}       & \underline{.386}       & \underline{.442}       & \underline{.514}       & \underline{.575}       & \underline{.170}       & \underline{.207}       & \underline{.245}       & \underline{.323}       & \underline{.112}       & \underline{.212}       & \underline{.391}       & 1.500       & \underline{.167}       & \underline{.214}       & \underline{.270}       & \underline{.350} \\
       & \cellcolor{blue!8}FreTA       & \cellcolor{blue!8}\textbf{.457}       & \cellcolor{blue!8}\textbf{.509}       & \cellcolor{blue!8}\textbf{.575}       & \cellcolor{blue!8}\textbf{.708}       & \cellcolor{blue!8}\textbf{.248}       & \cellcolor{blue!8}\textbf{.284}       & \cellcolor{blue!8}\textbf{.300}       & \cellcolor{blue!8}\textbf{.379}       & \cellcolor{blue!8}\textbf{.361}       & \cellcolor{blue!8}\textbf{.414}       & \cellcolor{blue!8}\textbf{.467}       & \cellcolor{blue!8}\textbf{.540}       & \cellcolor{blue!8}\textbf{.165}       & \cellcolor{blue!8}\textbf{.197}       & \cellcolor{blue!8}\textbf{.234}       & \cellcolor{blue!8}\textbf{.289}       & \cellcolor{blue!8}\textbf{.110}       & \cellcolor{blue!8}\textbf{.188}       & \cellcolor{blue!8}\textbf{.303}       & \cellcolor{blue!8}\textbf{.926}       & \cellcolor{blue!8}\textbf{.166}       & \cellcolor{blue!8}\textbf{.209}       & \cellcolor{blue!8}\textbf{.264}       & \cellcolor{blue!8}\textbf{.326} \\
\bottomrule
\end{tabular}%
}
\vspace{-1em}
\end{table*}

\subsection{Compatibility with Stationarization}
\begin{figure}[h]
    \centering
    \includegraphics[width=0.8\linewidth]{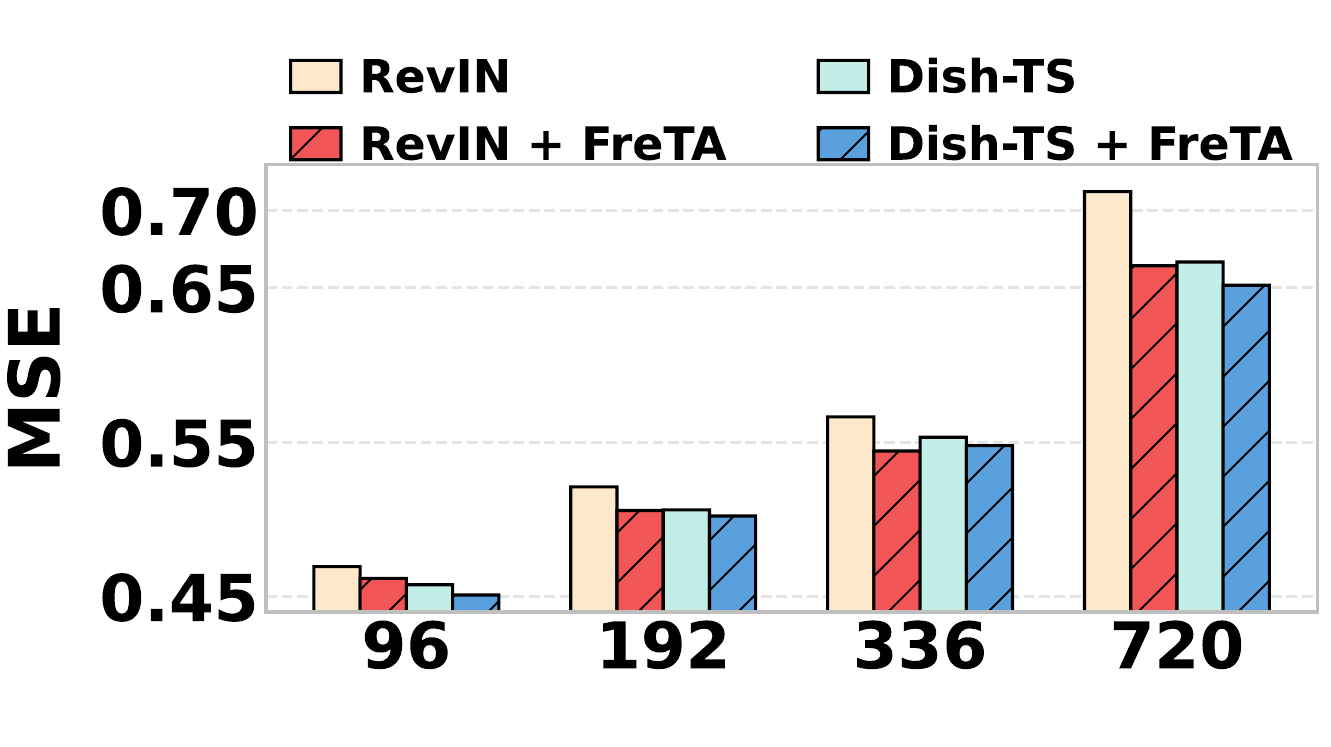}
    \vspace{-0.5em}
    \caption{FreTA achieves additive improvements when integrated with pre-training stationarization techniques (RevIN, Dish-TS), demonstrating complementary rather than competing mechanisms.}
    \label{fig:integration}
\end{figure}

A natural question arises: does FreTA complement or compete with existing stationarization methods applied during pre-training? We investigate this by integrating FreTA with RevIN~\cite{RevIN} and Dish-TS~\cite{Dish-ts} on the ETTh1 dataset using DLinear as the backbone.

Figure~\ref{fig:integration} reveals that FreTA achieves \textit{additive improvements} when combined with these techniques. The combination consistently yields lower MSE than using stationarization methods alone, with particularly pronounced gains at $H=720$. This complementarity stems from a fundamental distinction in scope: static stationarization methods normalize global statistics during training, while FreTA dynamically addresses the \textit{residual} distribution shifts that emerge during deployment. These results position FreTA as an orthogonal enhancement rather than a replacement for existing techniques.

\subsection{Performance with Time-series Foundation Model}

To further evaluate the compatibility of FreTA with time-series foundation
models, we use MOMENT-small as the base forecaster and follow the official
MOMENT forecasting-head protocol~\cite{moment}. Specifically, the pretrained
encoder is frozen, while the forecasting head is trained for one epoch. After
head training, the complete forecasting model is fixed, and FreTA is applied
as a test-time output-space adapter.

As reported in Table~\ref{tab:moment_freta_appendix}, FreTA consistently
improves MOMENT across all 16 dataset--horizon configurations in both MSE and
MAE. Averaged over the 16 configurations, FreTA reduces MSE by
\textbf{3.63\%} and MAE by \textbf{2.88\%}. The improvement is particularly
pronounced on ETTh2, where the MSE reduction increases from 3.29\% at
$H=96$ to 17.02\% at $H=720$. These results demonstrate that the proposed
spectral adaptation remains effective when the backbone is replaced by a
pretrained time-series foundation model.

\begin{table}[t]
\centering
\caption{Performance of FreTA on MOMENT-small. The pretrained
MOMENT encoder is frozen, and its official forecasting head is trained for
one epoch and subsequently fixed. Lower is better.}
\label{tab:moment_freta_appendix}
\resizebox{\columnwidth}{!}{
\begin{tabular}{lccccc}
\toprule
 & $H$ & Original MSE & FreTA & Original MAE & FreTA \\
\midrule
\multirow{4}{*}{\rotatebox{90}{ETTh1}}
 & 96  & 0.437 & \textbf{0.426} & 0.456 & \textbf{0.449} \\
 & 192 & 0.491 & \textbf{0.468} & 0.495 & \textbf{0.480} \\
 & 336 & 0.547 & \textbf{0.533} & 0.533 & \textbf{0.522} \\
 & 720 & 0.680 & \textbf{0.655} & 0.614 & \textbf{0.600} \\
\midrule
\multirow{4}{*}{\rotatebox{90}{ETTh2}}
 & 96  & 0.239 & \textbf{0.231} & 0.336 & \textbf{0.326} \\
 & 192 & 0.302 & \textbf{0.284} & 0.380 & \textbf{0.365} \\
 & 336 & 0.349 & \textbf{0.314} & 0.413 & \textbf{0.388} \\
 & 720 & 0.440 & \textbf{0.365} & 0.467 & \textbf{0.420} \\
\midrule
\multirow{4}{*}{\rotatebox{90}{ETTm1}}
 & 96  & 0.313 & \textbf{0.305} & 0.375 & \textbf{0.368} \\
 & 192 & 0.361 & \textbf{0.354} & 0.406 & \textbf{0.399} \\
 & 336 & 0.406 & \textbf{0.403} & 0.436 & \textbf{0.431} \\
 & 720 & 0.465 & \textbf{0.464} & 0.478 & \textbf{0.477} \\
\midrule
\multirow{4}{*}{\rotatebox{90}{ETTm2}}
 & 96  & 0.148 & \textbf{0.148} & 0.257 & \textbf{0.255} \\
 & 192 & 0.186 & \textbf{0.185} & 0.289 & \textbf{0.283} \\
 & 336 & 0.225 & \textbf{0.225} & 0.319 & \textbf{0.311} \\
 & 720 & 0.283 & \textbf{0.277} & 0.360 & \textbf{0.346} \\
\bottomrule
\end{tabular}
}
\end{table}

\subsection{Protocol-Controlled Fair Comparison}
Although all methods follow delayed feedback and PAAS, our default FreTA
implementation additionally employs historical replay. To exclude the possibility that
the performance gain originates from these protocol-level differences, we
conduct a strictly protocol-controlled comparison. In this experiment,
FreTA$^{\dagger}$ disables replay entirely and adopts the exact prediction
boundary used by the official TAFAS implementation.

As shown in Table~\ref{tab:protocol_fair_summary}, FreTA$^{\dagger}$ achieves
the best or tied-best MSE in 137 out of 144 configurations. Averaged across all configurations, FreTA$^{\dagger}$ obtains
approximately 6.14\% lower MSE than TAFAS and 6.43\% lower
MSE than PETSA. It also reduces MSE relative to the frozen backbone in all
144 configurations, with an average reduction of 9.19\%. This demonstrates that FreTA's improvement primarily arises from its
spectral adaptation architecture.

\begin{table}[t]
\centering
\caption{Protocol-controlled comparison with TAFAS and PETSA.
FreTA$^{\dagger}$ disables replay and adopts the official TAFAS
protocol. ``Reduction'' is the per-configuration
average relative MSE reduction, and W/T/L denotes wins/ties/losses over the
24 configurations of each backbone. Higher reduction is better.}
\label{tab:protocol_fair_summary}
\renewcommand{\arraystretch}{0.95}
\setlength{\tabcolsep}{3.2pt}
\small
\resizebox{\columnwidth}{!}{%
\begin{tabular}{@{}lccccc@{}}
\toprule
\multirow{2}{*}{\textbf{Backbone}}
& \multirow{2}{*}{\begin{tabular}{c}
\textbf{FreTA$^{\dagger}$}\\[-1mm]
\textbf{Avg. MSE}
\end{tabular}}
& \multicolumn{2}{c}{\textbf{vs. TAFAS}}
& \multicolumn{2}{c}{\textbf{vs. PETSA}} \\
\cmidrule(lr){3-4}\cmidrule(l){5-6}
& & \textbf{Reduction} & \textbf{W/T/L}
  & \textbf{Reduction} & \textbf{W/T/L} \\
\midrule
iTransformer & 0.3329 & 5.30\% & 22/1/1 & 5.63\% & 21/1/2 \\
PatchTST     & 0.3275 & 7.70\% & 22/2/0 & 8.25\% & 23/1/0 \\
DLinear      & 0.3339 & 4.56\% & 22/0/2 & 4.56\% & 22/1/1 \\
OLS          & 0.3288 & 5.50\% & 23/0/1 & 5.55\% & 23/1/0 \\
FreTS        & 0.3286 & 5.85\% & 23/0/1 & 6.06\% & 23/0/1 \\
MICN         & 0.3629 & 7.92\% & 22/1/1 & 8.55\% & 22/1/1 \\
\midrule
\textbf{Overall}
& \textbf{0.3358}
& \textbf{6.14\%} & \textbf{134/4/6}
& \textbf{6.43\%} & \textbf{134/5/5} \\
\bottomrule
\end{tabular}%
}
\end{table}

\subsection{Analysis of Input Spectrum Shaper Design}
\label{sec:input_design_analysis}

We conducted a comprehensive analysis to validate the design of the Input Spectrum Shaper ($\mathcal{A}_{\text{in}}$). Specifically, we investigated two critical questions: (1) Is the input adaptation necessary? and (2) Should it model cross-variate dependencies? Table~\ref{tab:input_design_ablation} presents the comparison between the proposed FreTA (``Full''), a variant without the input module (``w/o Input''), and a variant with an added Spectral Cross-Variate Mixer at the input (``w/ In-SCVM'').

\textbf{Necessity of Input Adaptation.} Comparing ``Full'' with ``w/o Input'', we observe that $\mathcal{A}_{\text{in}}$ plays a vital role in enhancing performance for short-to-medium forecast horizons. For instance, on the Weather dataset ($H=96$), removing the input shaper increases the MSE from 0.1720 to 0.1882. Although the performance gain narrows or slightly reverses at very long horizons ($H=720$), retaining the Input Shaper ensures more robust predictions across the majority of settings by restricting input adaptation to low-frequency components and avoiding overfitting to high-frequency noise.

\textbf{Channel Independence vs. Mixing.} Regarding the structure, introducing SCVM at the input (``w/ In-SCVM'') degrades performance in seven of eight settings compared to the channel-independent ``Full'' model. This is particularly evident on the Weather dataset, where the MSE at $H=720$ rises to 0.3300. We attribute this to the sensitivity of the frozen backbone, which expects input features to maintain their original multivariate structure. Aggressive cross-variate mixing at the input stage likely distorts the feature space and introduces spurious correlations before the backbone processes the data. 

Therefore, our asymmetric design---preserving channel independence at the input while calibrating correlations at the output---proves to be the optimal strategy for adapting frozen backbones.

\begin{table}[h]
\centering
\caption{Ablation study on the design of the Input Spectrum Shaper using DLinear. We compare the full FreTA model against removing the input adapter (w/o Input) and adding cross-variate mixing to it (w/ In-SCVM). \textbf{Bold} indicates the best performance.}
\label{tab:input_design_ablation}
\renewcommand{\arraystretch}{1.1}
\setlength{\tabcolsep}{3pt}
\resizebox{\columnwidth}{!}{%
\begin{tabular}{@{}ccccccc@{}}
\toprule
 & \multicolumn{3}{c}{ETTh1} & \multicolumn{3}{c}{Weather} \\
\cmidrule(lr){2-4}\cmidrule(lr){5-7}
$H$ & Full & w/o Input & w/ In-SCVM & Full & w/o Input & w/ In-SCVM \\ \midrule
$96$ & \textbf{0.4538} & 0.4554 & 0.4544 & \textbf{0.1720} & 0.1882 & 0.1737 \\
$192$ & \textbf{0.5009} & 0.5041 & 0.5016 & \textbf{0.2169} & 0.2252 & 0.2187 \\
$336$ & 0.5434 & 0.5440 & \textbf{0.5433} & \textbf{0.2630} & 0.2685 & 0.2653 \\
$720$ & 0.6455 & \textbf{0.6391} & 0.6482 & \textbf{0.3229} & 0.3271 & 0.3300 \\
\bottomrule
\end{tabular}%
}
\end{table}

\subsection{Analysis of HSS Design}
We examine both the shrinkage schedule and its target under identical
experimental settings:
(a) \textbf{HSS-full} applies the horizon-dependent gain to the
complete low-frequency prediction;
(b) \textbf{HSS-only} applies HSS
directly to the frozen backbone prediction without any learned adapters
or online parameter updates;
(c) \textbf{No shrinkage} disables shrinkage while retaining all other
adaptation components;
(d) \textbf{Constant-full} applies the fixed gain $\exp(-\rho)$ to the
complete low-frequency prediction;
(e) \textbf{Constant-res.} applies the fixed gain only to the
low-frequency residual learned by the output Spectrum Shaper; and
(f) \textbf{HSS-res.} applies the horizon-dependent gain only to this
residual.

Table~\ref{tab:hss_design} shows that the shrinkage target is the key
design choice. HSS-full reduces the average MSE from 0.3666 to 0.3408
 relative to no shrinkage, with the improvement
increasing from 2.31\% at $H=192$ to 13.74\% at $H=720$. In contrast,
both residual-only variants perform slightly worse than no shrinkage,
indicating that HSS should shape the complete low-frequency prediction
rather than only the learned residual. HSS-full improves the MSE of HSS-only from 0.3653 to 0.3408, showing that the learned adaptation components provide complementary benefits beyond the fixed calibration.

Constant-full is competitive at long horizons because the
horizon-dependent gain approaches $\exp(-\rho)$ as $H/L$ increases.
However, it unnecessarily shrinks the prediction when $H=L$, increasing
the MSE from 0.2433 to 0.2461 at $H=96$. HSS preserves the identity
response at $H=L$ and achieves the best overall performance without
additional learnable parameters.

\begin{table}[t]
\centering
\caption{HSS design ablation averaged over three backbones and six
datasets (MSE, lower is better). ``Full'' shrinks the complete
prediction within the selected low-frequency band, whereas ``res.''
shrinks only the learned spectral residual. Bold and underlined
values denote the best and second-best results based on unrounded
MSEs, respectively.}
\label{tab:hss_design}
\renewcommand{\arraystretch}{1.04}
\setlength{\tabcolsep}{3.0pt}
\small
\resizebox{\columnwidth}{!}{%
\begin{tabular}{@{}lccccc@{}}
\toprule
Variant
& $H{=}96$
& $H{=}192$
& $H{=}336$
& $H{=}720$
& Avg. \\
\midrule

\textbf{HSS-full}
& \textbf{0.2433}
& \textbf{0.2944}
& \textbf{0.3488}
& \textbf{0.4767}
& \textbf{0.3408} \\

HSS-only
& 0.2624
& 0.3216
& 0.3720
& 0.5050
& 0.3653 \\

No shrinkage
& \textbf{0.2433}
& 0.3013
& 0.3692
& 0.5526
& 0.3666 \\

Constant-full
& 0.2461
& \underline{0.2949}
& \underline{0.3489}
& \underline{0.4767}
& \underline{0.3416} \\

Constant-res.
& \underline{0.2436}
& 0.3019
& 0.3700
& 0.5545
& 0.3675 \\

HSS-res.
& \textbf{0.2433}
& 0.3018
& 0.3700
& 0.5545
& 0.3674 \\
\bottomrule
\end{tabular}%
}
\end{table}
\subsection{More Computational Efficiency Analysis}
To comprehensively evaluate the deployment feasibility of FreTA, we conducted a detailed efficiency comparison against state-of-the-art TTA methods. All efficiency benchmarks were conducted on the ETTm1 dataset using the iTransformer as the backbone model. We adhered to the default hyperparameter configurations for all methods to ensure a fair comparison.
We report four key efficiency metrics:
\begin{itemize}
    \item \textbf{Trainable Params:} The total number of parameters updated during the test-time adaptation phase.
    \item \textbf{Adaptation Time (ms/batch):} The wall-clock time required to perform one step of gradient descent and parameter update.
    \item \textbf{Inference Time (ms/batch):} The wall-clock time for a pure forward pass to generate predictions.
    \item \textbf{Extra Memory (MB):} The incremental peak GPU memory allocation during the adaptation phase compared to the frozen backbone baseline.
\end{itemize}
The quantitative results across varying forecast horizons are presented in Table~\ref{tab:efficiency_appendix}.

FreTA demonstrates superior parameter scalability. As shown in Table~\ref{tab:efficiency_appendix}, FreTA maintains a strictly constant effective parameter count of 680 across all horizons, whereas TAFAS and PETSA grow with the forecasting horizon. At $H=720$, FreTA uses 680 parameters, compared with 3,699,038 for TAFAS and 110,174 for PETSA, corresponding to about 5440$\times$ and 162$\times$ fewer parameters, respectively. FreTA also keeps the extra adaptation memory low, reaching 67.67 MB at $H=720$, which is lower than TAFAS and PETSA in the long-horizon setting.

Regarding computational speed, FreTA remains close to the fastest method while using far fewer trainable parameters. TAFAS has the lowest adaptation time in this table, while FreTA matches PETSA closely at $H=96$ (16.69 vs. 16.45 ms), is faster than PETSA for $H \ge 192$, and stays within a small millisecond-level gap from TAFAS. This shows that the FFT/iFFT operations do not introduce a prohibitive runtime cost, while the compact spectral parameterization delivers the strongest accuracy-efficiency trade-off.

\begin{table}[t]
\caption{Additional computational overhead comparison.}
\label{tab:efficiency_appendix}
\resizebox{\columnwidth}{!}{%
\begin{tabular}{@{}cccccc@{}}
\toprule
Method & $H$ & Params & Adaptation Time & Inference Time & Extra Mem \\ \midrule
TAFAS  & \multirow{3}{*}{96}      & 130382 & \textbf{13.31} & 5.42 & 62.51 \\
PETSA  &                          & 25934 & 16.45 & \textbf{4.86} & 62.76 \\
FreTA  &                          & \textbf{680} & 16.69 & 5.14 & \textbf{62.43} \\
\midrule
TAFAS  & \multirow{3}{*}{192}     & 324590 & \textbf{13.10} & \textbf{4.90} & \textbf{62.43} \\
PETSA  &                          & 38894 & 18.72 & 5.00 & 63.68 \\
FreTA  &                          & \textbf{680} & 16.80 & 5.38 & \textbf{62.43} \\
\midrule
TAFAS  & \multirow{3}{*}{336}     & 857822 & \textbf{14.00} & 4.91 & \textbf{62.42} \\
PETSA  &                          & 58334 & 17.72 & \textbf{4.81} & 66.24 \\
FreTA  &                          & \textbf{680} & 17.02 & 5.04 & 62.43 \\
\midrule
TAFAS  & \multirow{3}{*}{720}     & 3699038 & \textbf{12.34} & 4.79 & 76.94 \\
PETSA  &                          & 110174 & 18.17 & 5.36 & 104.11 \\
FreTA  &                          & \textbf{680} & 17.51 & \textbf{4.77} & \textbf{67.67} \\
\bottomrule
\end{tabular}%
}
\end{table}

\subsection{Parameter Scaling with Channel Dimension}

To further examine the scalability of different test-time adaptation methods on high-dimensional multivariate time series, we analyze how the number of trainable adapter parameters changes with the channel dimension. We conduct this analysis on the Electricity dataset, whose full setting contains 321 variables. We construct channel subsets with $C \in \{16,32,64,128,321\}$ and compute the trainable parameters of TAFAS, PETSA, and FreTA under the same test-time adaptation protocol and default hyperparameter settings. 

Table~\ref{tab:channel_param_scaling} shows the parameter scaling results under the long-horizon setting $H=720$. TAFAS exhibits the largest parameter growth because its calibration module applies a full temporal transformation whose size scales quadratically with the prediction length and linearly with the number of channels. PETSA substantially reduces this cost through low-rank parameterization, but its parameter count still grows with both the channel dimension and the forecasting horizon. In contrast, FreTA maintains a much smaller parameter footprint by operating only on a compact set of low-frequency components and modeling cross-variate interactions through a low-rank spectral mixer.

At the full Electricity dimensionality ($C=321$), TAFAS requires 169.6M trainable parameters and PETSA requires 4.47M, whereas FreTA uses only 47.2K parameters. This corresponds to approximately $3595\times$ fewer parameters than TAFAS and $95\times$ fewer parameters than PETSA. These results demonstrate that FreTA remains parameter-efficient even in high-dimensional multivariate settings, making it particularly suitable for large-scale forecasting systems with many correlated variables.

\begin{table}[t]
\centering
\caption{Trainable adapter parameters with varying channel dimensions on the Electricity dataset under $H=720$. All methods use their default hyperparameter settings.}
\label{tab:channel_param_scaling}
\scriptsize
\setlength{\tabcolsep}{5pt}
\renewcommand{\arraystretch}{1.08}
\resizebox{\columnwidth}{!}{\begin{tabular}{c|ccc}
\toprule
Channels
& \begin{tabular}{c} TAFAS \\[-1mm] {\scriptsize $O(C(L^2+H^2))$} \end{tabular}
& \begin{tabular}{c} PETSA \\[-1mm] {\scriptsize $O(RC(L+H))$} \end{tabular}
& \begin{tabular}{c} FreTA \\[-1mm] {\scriptsize $O(C(F_{\mathrm{cut}}+R))$} \end{tabular} \\
\midrule
16  & 8454944   & 235040  & 1841  \\
32  & 16909888  & 457024  & 4705  \\
64  & 33819776  & 900992  & 9409  \\
128 & 67639552  & 1788928 & 18817 \\
321 & 169627314 & 4466610 & 47188 \\
\bottomrule
\end{tabular}}
\end{table}

\subsection{More Sensitivity Studies}

We provide a detailed sensitivity analysis to investigate the impact of the low-rank factor $R$ in the Spectral Cross-Variate Mixer, the experience replay weight $\lambda$, and the HSS strength $\rho$. The studies of $R$ and $\lambda$ are conducted on the high-dimensional Electricity dataset ($C=321$), while the study of $\rho$ is conducted on ETTh1.

The rank $R$ controls the complexity of cross-variate interactions. As shown in Figure~\ref{fig:rank}, the optimal rank exhibits a clear dependency on the forecast horizon. For the short horizon, increasing $R$ brings a small but consistent improvement, while also increasing the parameter count. The long horizon exhibits a similar preference for a higher rank, indicating that capturing long-term multivariate dependencies benefits from increased model capacity. Nevertheless, in both cases, the optimal $R$ remains significantly smaller than the channel dimension ($R \ll C$), validating our hypothesis that multivariate correlations can be effectively modeled on a low-dimensional manifold, thereby maintaining parameter efficiency.

The replay weight $\lambda$ balances the trade-off between adapting to new distributions and retaining historical knowledge. Figure~\ref{fig:ReplayWeight} reveals contrasting preferences across horizons: short-term forecasting favors a larger $\lambda$, suggesting that retaining historical patterns is crucial for stability. In contrast, long-term forecasting achieves the lowest error with a relatively small $\lambda$. This indicates that when facing significant long-term distribution shifts, the model prioritizes rapid adaptation over historical consistency. Consequently, $\lambda$ serves as a flexible regularizer that can be tuned to match the non-stationary intensity of the task.

The HSS strength $\rho$ controls the magnitude of the fixed horizon-aware shrinkage applied inside the Spectrum Shaper. As shown in Figure~\ref{fig:rho}, its effect depends on the forecast horizon. At $H=192$, the MSE decreases as $\rho$ increases from $0.05$ to $0.2$. At $H=720$, increasing $\rho$ remains beneficial up to $0.4$, followed by a moderate increase at $\rho=0.8$. These results indicate that longer horizons can benefit from stronger low-frequency shrinkage, whereas excessive shrinkage may suppress useful structural components. We therefore use $\rho=0.2$ as a stable default across forecasting horizons rather than tuning it for each individual setting.

\begin{samepage}
\begin{center}
    \begin{minipage}[b]{0.49\columnwidth}
        \centering
        \includegraphics[width=\columnwidth]{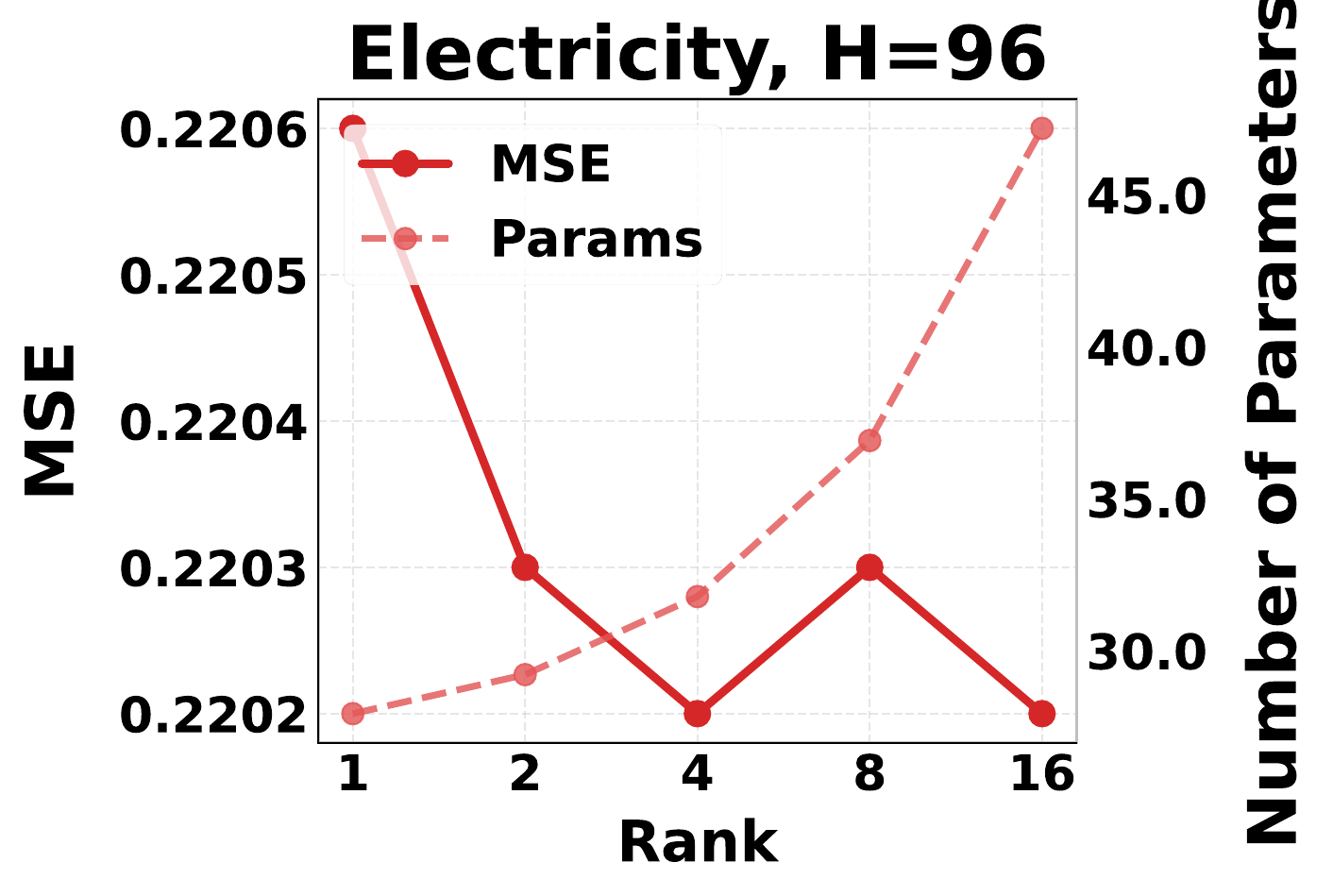}
    \end{minipage} \hfill
    \begin{minipage}[b]{0.49\columnwidth}
        \centering
        \includegraphics[width=\columnwidth]{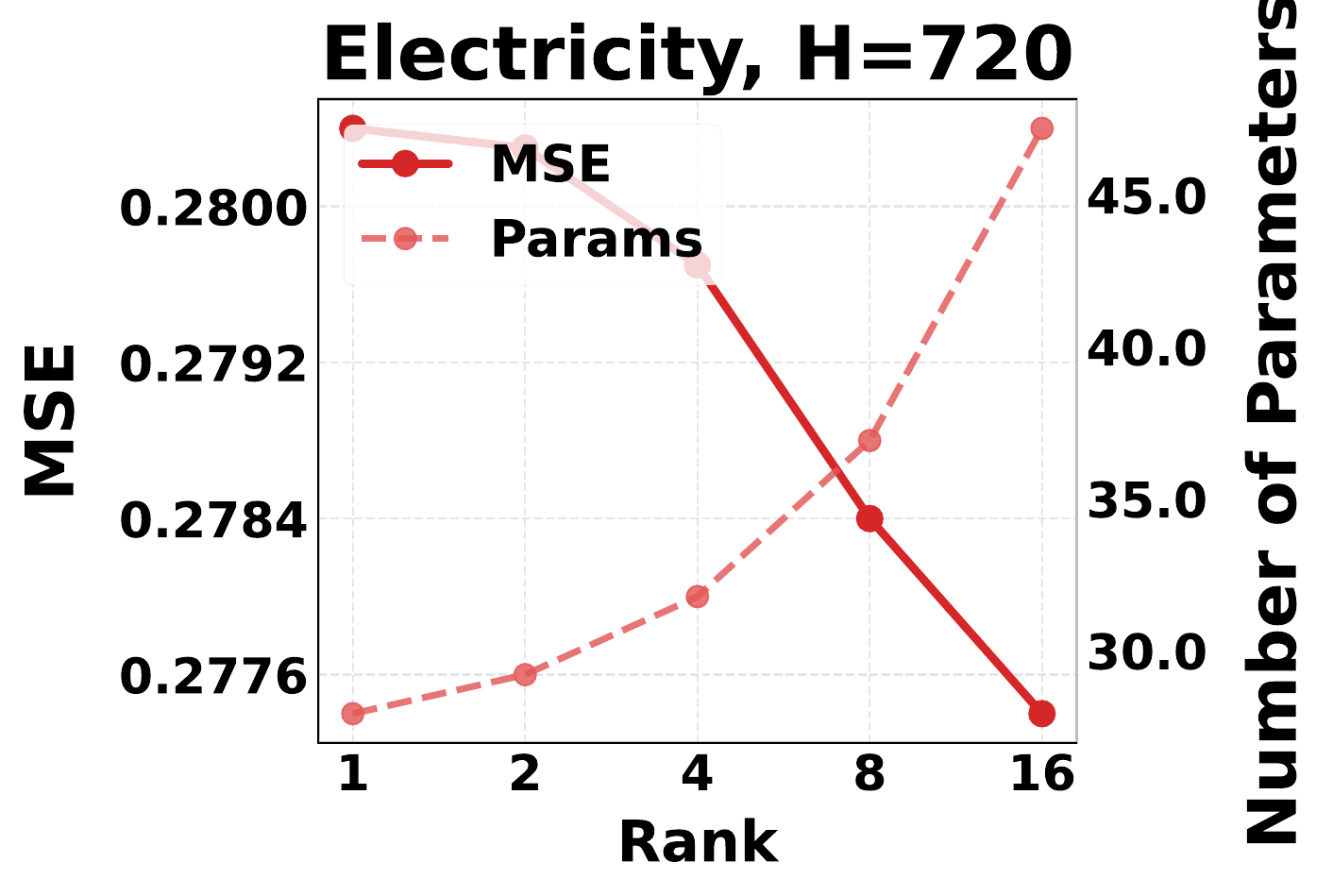}
    \end{minipage}
    \captionof{figure}{Sensitivity analysis of rank.}
    \label{fig:rank}

    \vspace{0.45em}
    \begin{minipage}[b]{0.49\columnwidth}
        \centering
        \includegraphics[width=\columnwidth]{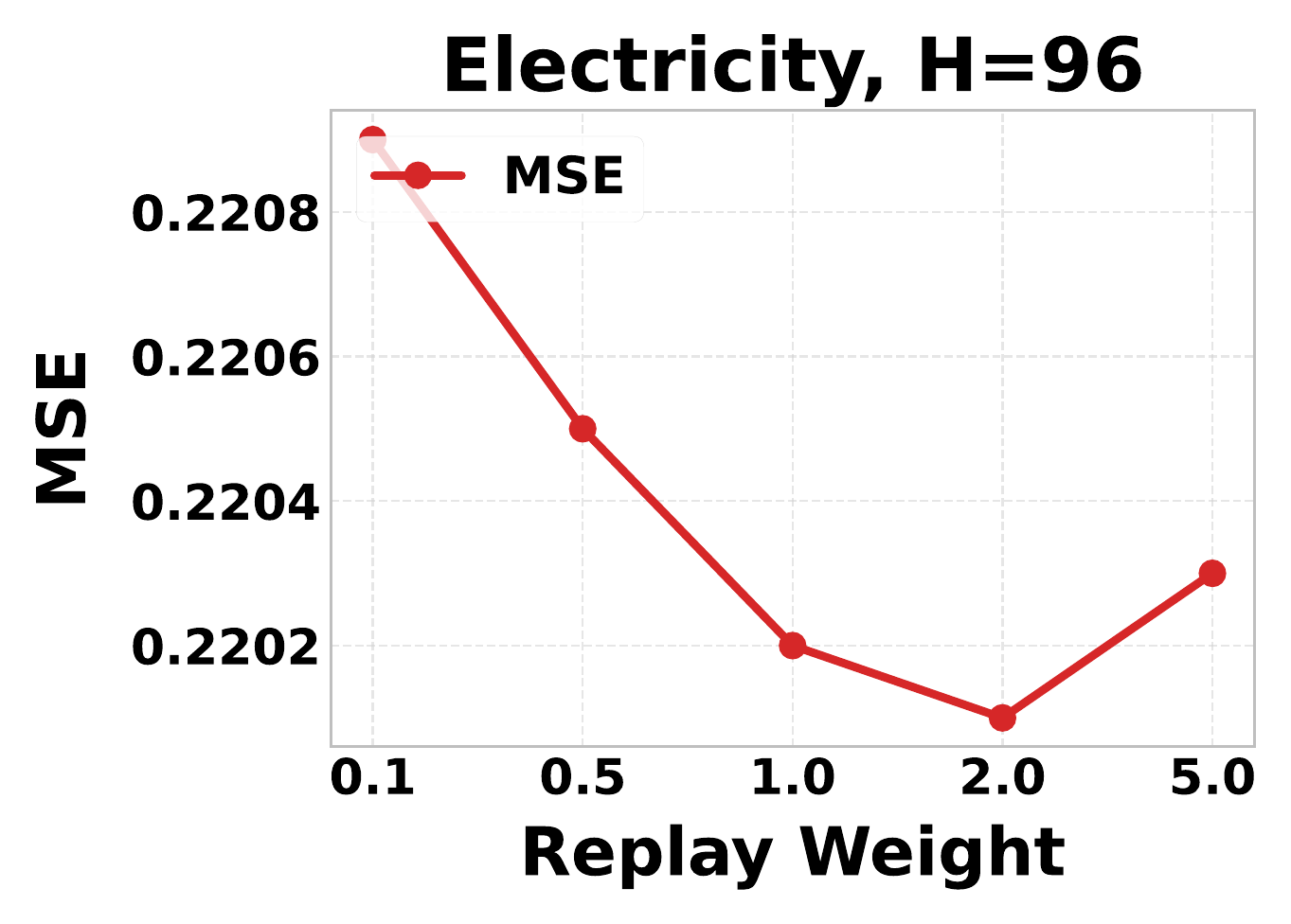}
    \end{minipage} \hfill
    \begin{minipage}[b]{0.49\columnwidth}
        \centering
        \includegraphics[width=\columnwidth]{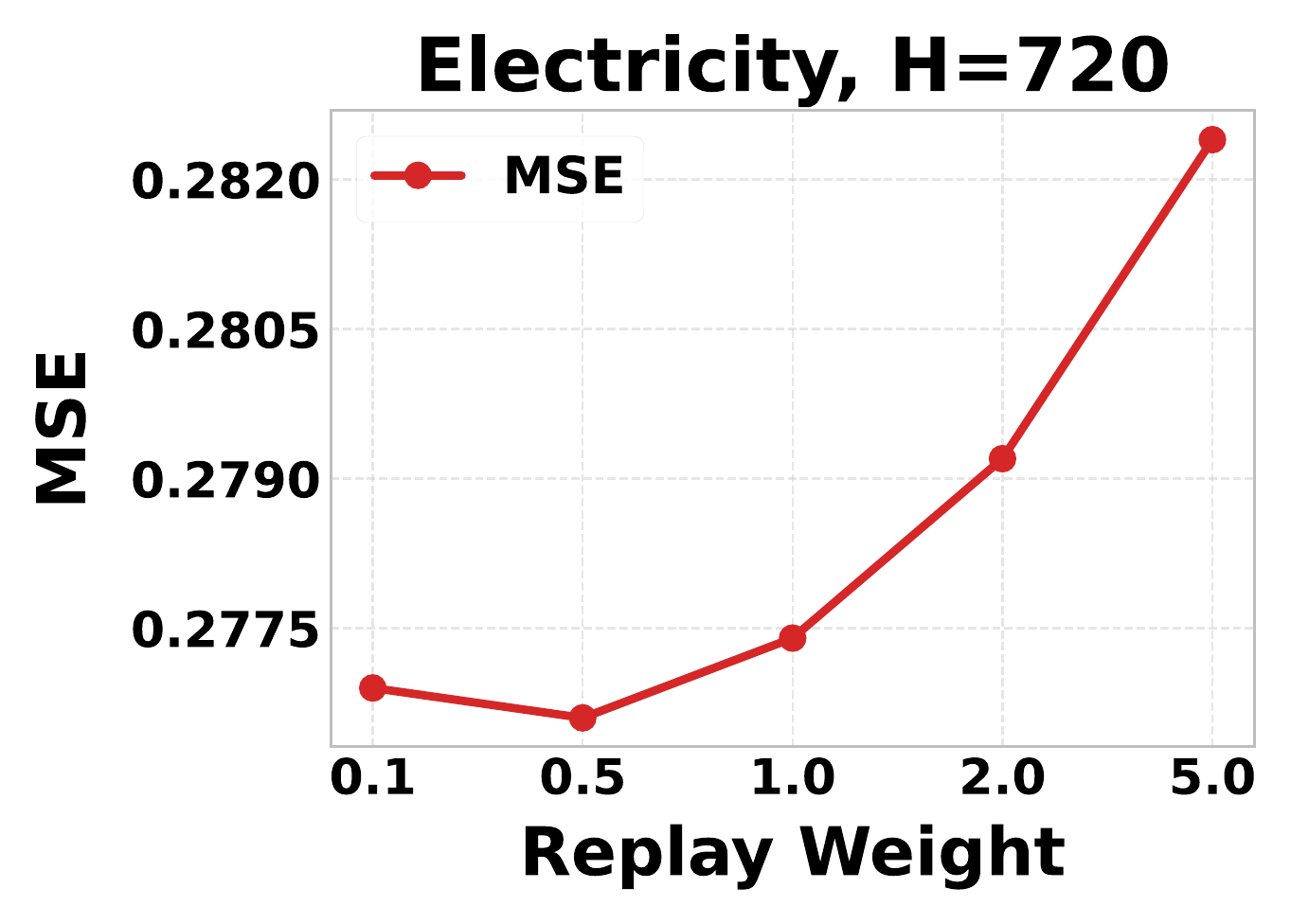}
    \end{minipage}
    \captionof{figure}{Sensitivity analysis of replay weight.}
    \label{fig:ReplayWeight}

    \vspace{0.45em}
    \begin{minipage}[b]{0.49\columnwidth}
        \centering
        \includegraphics[width=\columnwidth]{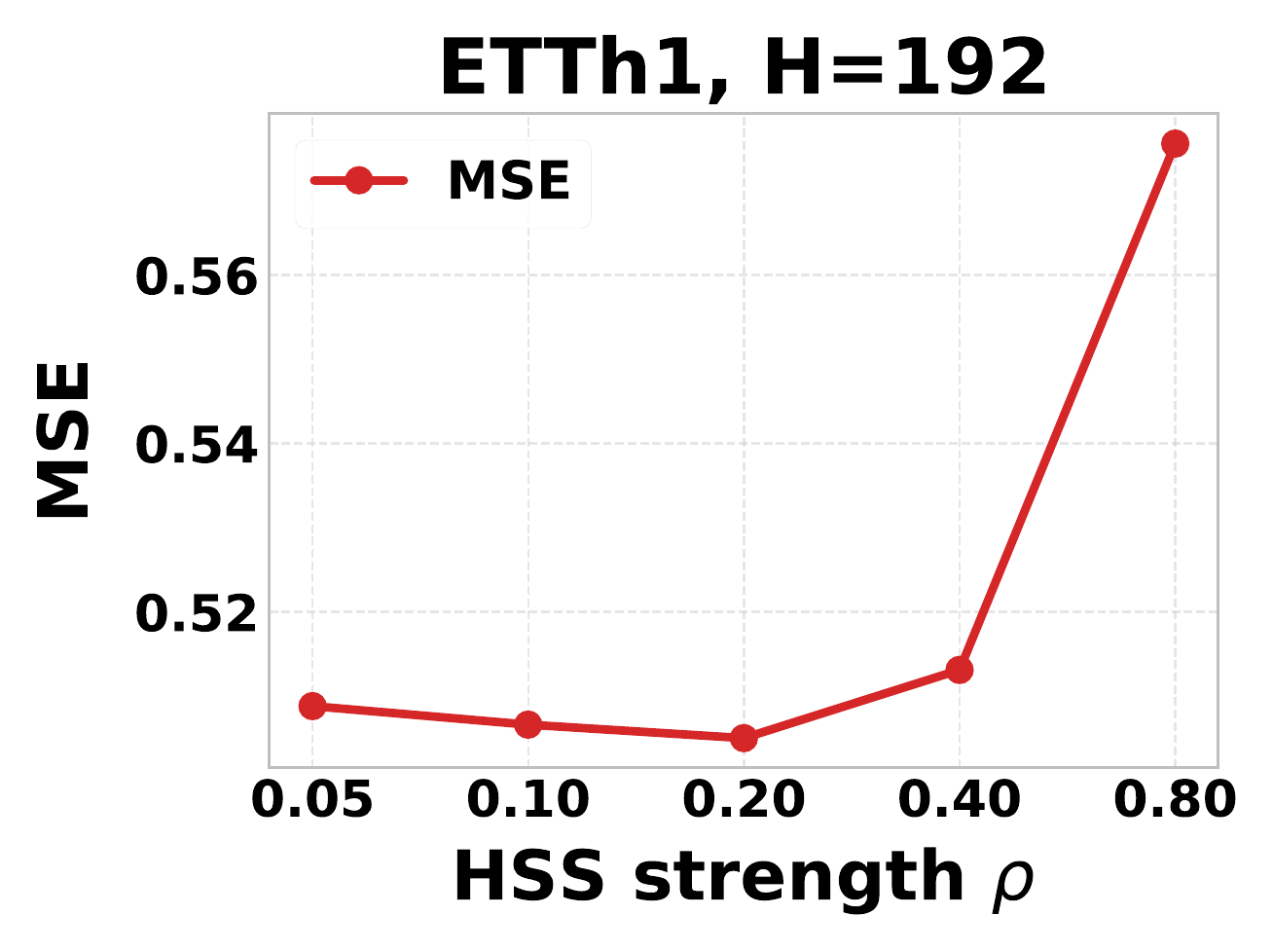}
    \end{minipage} \hfill
    \begin{minipage}[b]{0.49\columnwidth}
        \centering
        \includegraphics[width=\columnwidth]{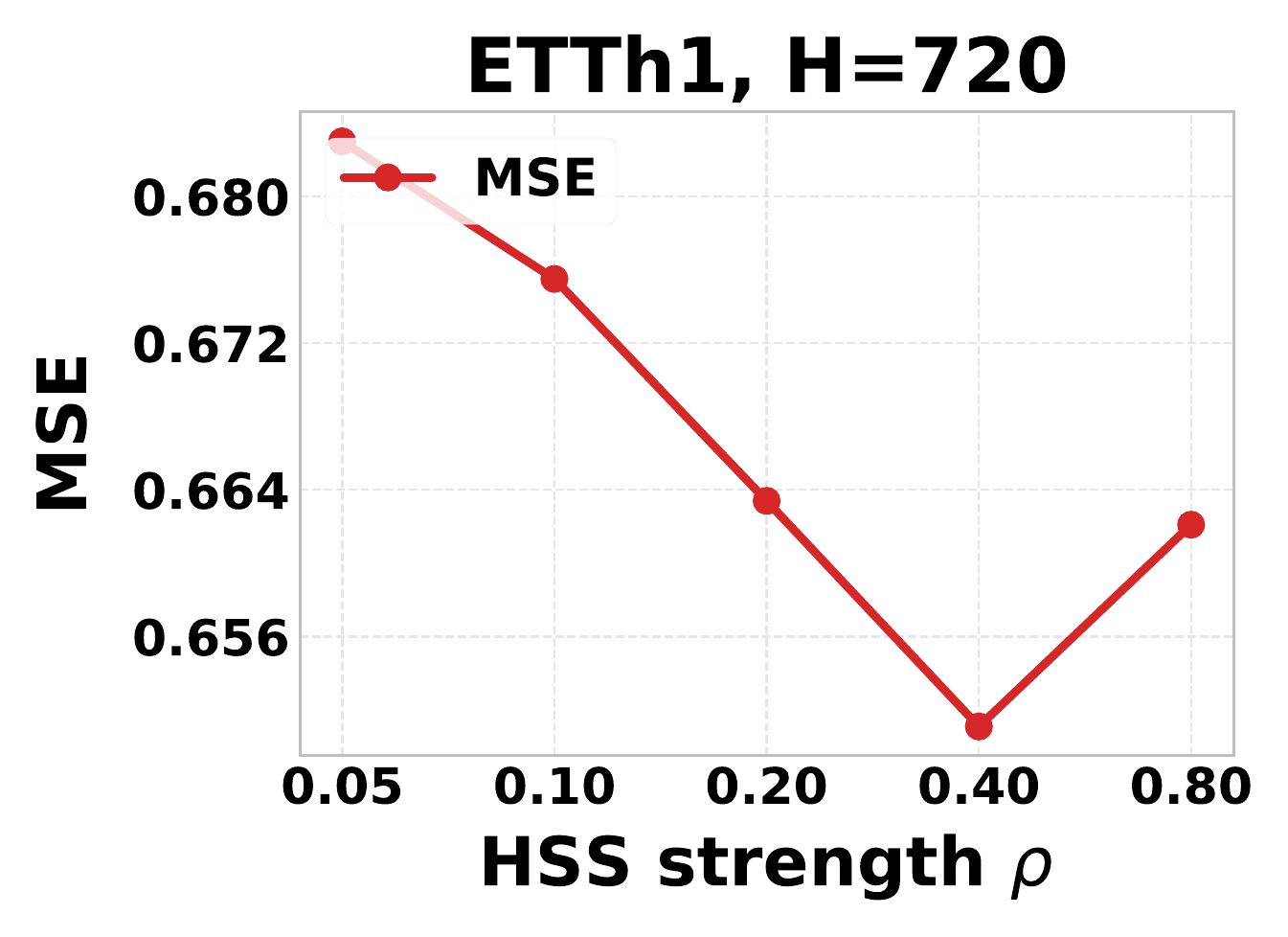}
    \end{minipage}
    \captionof{figure}{Sensitivity analysis of the HSS strength $\rho$.}
    \label{fig:rho}
\end{center}
\end{samepage}

\subsection{Impact of Adaptation Scheduling}

We evaluate the effectiveness of the adaptation scheduling strategy by comparing PAAS against fixed interval strategies in Table~\ref{tab:sensitivity_p}.

It is evident that relying on the full horizon for feedback is suboptimal due to the delay in capturing distribution shifts. Strategies with shorter intervals outperform the delayed update. However, a critical trade-off exists between adaptation timeliness and computational efficiency. While extremely small fixed intervals often yield the lowest MSE by minimizing lag, they necessitate significantly more frequent gradient updates, thereby increasing the total adaptation time and computational burden. In this context, PAAS achieves competitive performance comparable to tuned small intervals without requiring dataset-specific manual searching.
\begin{table}[h]
\caption{Sensitivity analysis of FreTA with respect to the adaptation step size $P$.}
\label{tab:sensitivity_p}
\renewcommand{\arraystretch}{1.18}
\resizebox{\columnwidth}{!}{%
\begin{tabular}{cccccccc}
\toprule
\multicolumn{2}{c}{} & PAAS & $P=8$ & $P=16$ & $P=24$ & $P=48$ & $P=96$ \\ \midrule
\multirow{4}{*}{\rotatebox{90}{ETTh1}} & 96 & \underline{0.4616} & \underline{0.4616} & \textbf{0.4612} & 0.4619 & 0.4641 & 0.4662 \\
 & 192 & 0.5050 & \underline{0.5048} & \textbf{0.5047} & 0.5051 & 0.5087 & 0.5141 \\
 & 336 & \underline{0.5433} & 0.5490 & 0.5451 & \textbf{0.5429} & 0.5439 & 0.5464 \\
 & 720 & 0.6634 & \textbf{0.6571} & \underline{0.6614} & 0.6633 & 0.6677 & 0.6704 \\
\hline
\multirow{4}{*}{\rotatebox{90}{ETTh2}} & 96 & \textbf{0.2309} & 0.2342 & 0.2319 & 0.2315 & 0.2322 & \underline{0.2314} \\
 & 192 & 0.2762 & 0.2768 & \textbf{0.2743} & \underline{0.2744} & 0.2774 & 0.2810 \\
 & 336 & 0.2981 & 0.2995 & \textbf{0.2947} & \underline{0.2953} & 0.2993 & 0.3036 \\
 & 720 & 0.3434 & 0.3423 & \textbf{0.3373} & \underline{0.3377} & 0.3448 & 0.3496 \\
\hline
\multirow{4}{*}{\rotatebox{90}{ETTm1}} & 96 & 0.3536 & \underline{0.3439} & \textbf{0.3436} & 0.3449 & 0.3485 & 0.3534 \\
 & 192 & 0.4238 & \textbf{0.4078} & \underline{0.4087} & 0.4109 & 0.4151 & 0.4232 \\
 & 336 & 0.4897 & \textbf{0.4670} & \underline{0.4701} & 0.4758 & 0.4817 & 0.4898 \\
 & 720 & 0.5550 & \textbf{0.5304} & \underline{0.5345} & 0.5410 & 0.5467 & 0.5550 \\
\hline
\multirow{4}{*}{\rotatebox{90}{ETTm2}} & 96 & 0.1575 & \underline{0.1562} & \textbf{0.1557} & 0.1566 & 0.1569 & 0.1585 \\
 & 192 & 0.1918 & 0.1898 & \textbf{0.1885} & \underline{0.1894} & 0.1898 & 0.1926 \\
 & 336 & 0.2298 & 0.2344 & \underline{0.2280} & \underline{0.2280} & \textbf{0.2274} & 0.2305 \\
 & 720 & 0.2878 & 0.2897 & \textbf{0.2850} & \underline{0.2856} & 0.2871 & 0.2900 \\
\hline
\end{tabular}%
}
\end{table}

\subsection{Time Domain Visualization}

\begin{figure*}[htbp]
    \centering
    \includegraphics[width=0.95 \textwidth]{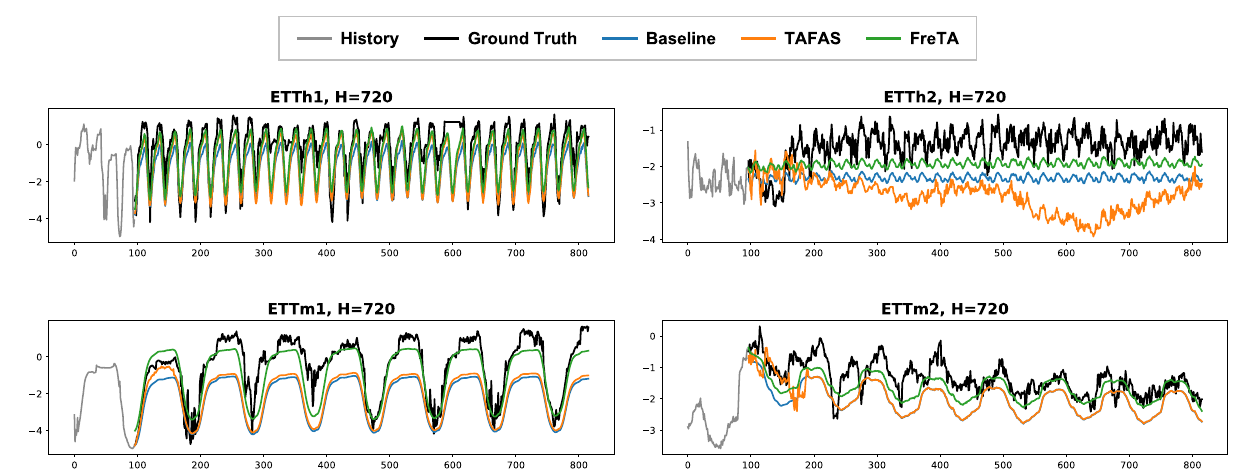} 
    \caption{Qualitative visualization across four datasets.}
    \label{fig:vis}
\end{figure*}

To provide an intuitive understanding of how FreTA handles complex distribution shifts, we visualize the forecasting results across four datasets with a long horizon of $H=720$ in Figure~\ref{fig:vis}.

As observed in the figure, non-stationary shifts in real-world time series manifest primarily as significant changes in global trends and fluctuations in periodic amplitudes. Existing methods, including the frozen Baseline and the time-domain adapter TAFAS, exhibit a tendency towards conservative prediction: they often fail to capture the magnitude of sudden drifts, resulting in significant underestimation of peaks and lagging behind evolving trends. 
In contrast, FreTA demonstrates superior structural alignment with the Ground Truth. FreTA successfully reconstructs both the sharp trend shifts and the high-amplitude periodic patterns. This confirms that our frequency-domain approach effectively resolves the spectral entanglement issue, preventing the model from overfitting to local noise while missing the global structure.

\subsection{Frequency Domain Visualization}
\begin{figure*}[htbp]
    \centering
    \includegraphics[width=0.95 \textwidth]{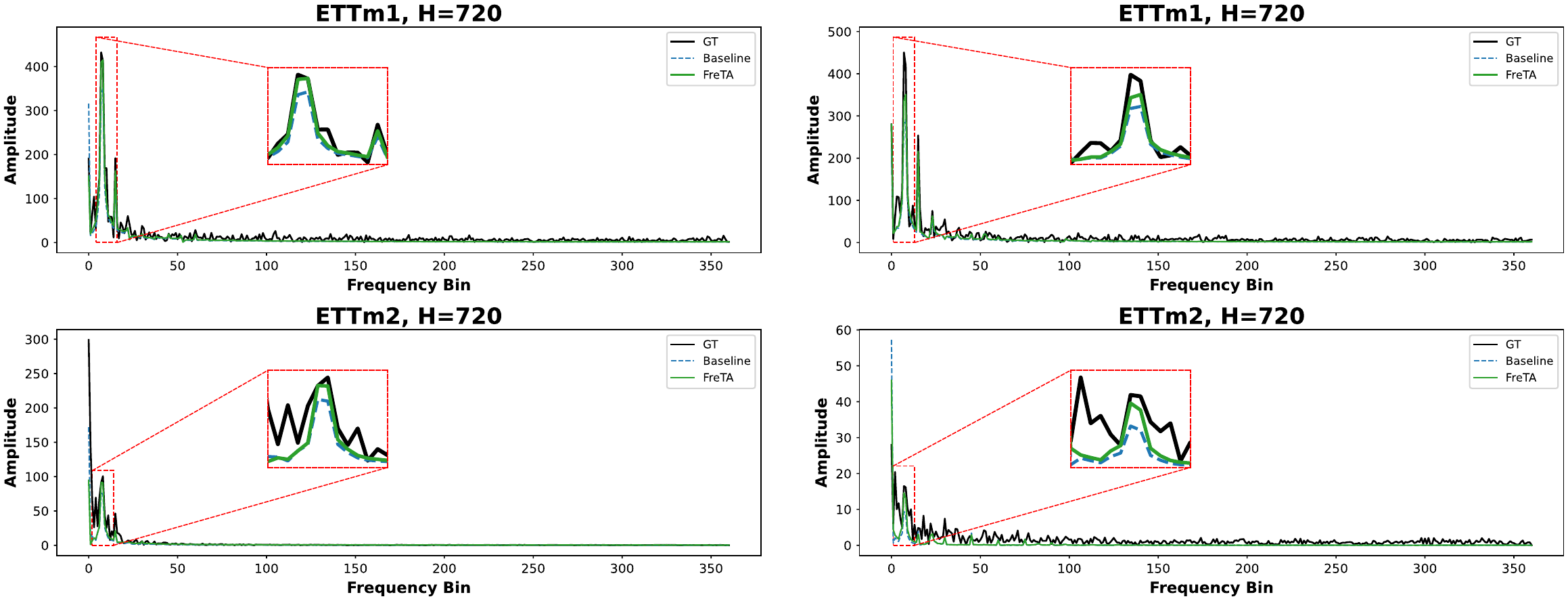} 
    \caption{Visualization of spectral amplitude on ETTm1 and ETTm2 datasets.}
    \label{fig:spectral_vis}
\end{figure*}

To intuitively understand how FreTA calibrates predictions in the frequency domain, we visualize the amplitude spectrum of the forecasted signals against the ground truth on ETTm1 and ETTm2 datasets ($H=720$) in Figure~\ref{fig:spectral_vis}.

As shown in the figure, FreTA exhibits two critical correction capabilities:

\textbf{Low-Frequency Structural Calibration:} The dominant discrepancies between the Baseline and Ground Truth concentrate in the low-frequency region, especially around the main spectral peaks corresponding to long-period temporal structures. FreTA (green line) selectively adjusts these low-frequency components, moving the spectral response closer to the Ground Truth without uniformly amplifying the entire spectrum.

\textbf{Periodic Alignment:} As shown in the figure, the spectral energy of real-world time series is concentrated in specific low-frequency bins (representing dominant periodicities). Under distribution shifts, the frozen Baseline often fails to match the intensity of these components, resulting in significant amplitude underestimation at the peaks. In contrast, FreTA successfully reconstructs the spectral envelope. As highlighted in the zoomed-in regions, FreTA adaptively boosts the amplitude of these dominant harmonics to align closely with the Ground Truth.

Crucially, this adaptation is frequency-selective. While correcting the low-frequency structural deviations, FreTA maintains a low amplitude in the high-frequency band, demonstrating that our framework effectively distinguishes between meaningful structural shifts and random noise. This confirms that FreTA mitigates spectral entanglement by targeting the specific frequency components responsible for the distribution shift.

\subsection{MAE results of FreTA}
To strictly validate the robustness of our method, we provide the Mean Absolute Error (MAE) comparison in Table~\ref{tab:maeRes}. Consistent with the MSE analysis in the main paper, FreTA achieves the best or tied-best MAE in 105 out of 144 configurations and reduces MAE by 3.30\% on average, outperforming TAFAS (1.40\%) and PETSA (1.36\%). The gains become more pronounced at longer horizons, confirming that FreTA effectively reduces forecasting errors without being biased towards a specific evaluation metric.

\subsection{Full Experimental Results with Confidence Intervals}
To strictly validate the robustness of FreTA, we report the 95\% confidence intervals of MSE across all experimental settings in Table~\ref{tab:full_ci_results}. Whereas Table~\ref{tab:main_results} reports single-run results under the default seed, Table~\ref{tab:full_ci_results} reports statistics derived from 5 independent runs with different random seeds. The best results, determined by the lowest mean MSE, are highlighted in bold. As shown, FreTA consistently achieves superior accuracy with stable performance ranges compared to state-of-the-art baselines.
\begin{table*}[t]
\caption{Comparison of MAE across datasets and forecast horizons. The best MAE is marked in \textbf{bold}.}
\label{tab:maeRes}
\renewcommand{\arraystretch}{0.77}
\setlength{\tabcolsep}{7.5pt} 
\small
\resizebox{\textwidth}{!}{%
\begin{tabular}{@{}cccccccccccccc@{}}
\toprule
\multicolumn{2}{c}{\multirow{3}{*}{}} & \multicolumn{4}{c}{\textbf{Transformer-based}} & \multicolumn{4}{c}{\textbf{Linear-based}} & \multicolumn{4}{c}{\textbf{MLP-based}}    \\ 
\cmidrule(lr){3-6} \cmidrule(lr){7-10} \cmidrule(lr){11-14}
\multicolumn{2}{c}{}                  & \multicolumn{4}{c}{\textbf{iTransformer}}      & \multicolumn{4}{c}{\textbf{DLinear}}      & \multicolumn{4}{c}{\textbf{FreTS}}        \\ 
\cmidrule(lr){3-6} \cmidrule(lr){7-10} \cmidrule(lr){11-14}
\multicolumn{2}{c}{}                  & Baseline   & TAFAS  & PETSA  & FreTA  & Baseline & TAFAS & PETSA & FreTA & Baseline & TAFAS & PETSA & FreTA \\ \midrule
\multirow{4}{*}{\rotatebox{90}{ETTh1}} & 96 & 0.4550 & \underline{0.4477} & 0.4478 & \textbf{0.4456} & 0.4662 & 0.4611 & \underline{0.4605} & \textbf{0.4582} & 0.4491 & \textbf{0.4452} & 0.4457 & \underline{0.4453} \\
       & 192 & 0.4985 & 0.4958 & \underline{0.4949} & \textbf{0.4935} & 0.5007 & 0.4958 & \underline{0.4951} & \textbf{0.4919} & 0.4875 & \underline{0.4839} & 0.4842 & \textbf{0.4805} \\
       & 336 & \underline{0.5357} & 0.5382 & 0.5370 & \textbf{0.5283} & 0.5294 & 0.5297 & \underline{0.5287} & \textbf{0.5219} & 0.5222 & \underline{0.5214} & 0.5220 & \textbf{0.5153} \\
       & 720 & 0.6193 & 0.6058 & \underline{0.6028} & \textbf{0.5913} & 0.6160 & 0.6076 & \underline{0.6004} & \textbf{0.5928} & 0.6201 & 0.6114 & \underline{0.6064} & \textbf{0.5972} \\
\midrule
\multirow{4}{*}{\rotatebox{90}{ETTh2}} & 96 & 0.3394 & \underline{0.3377} & \textbf{0.3366} & 0.3379 & 0.3194 & 0.3182 & \underline{0.3180} & \textbf{0.3178} & 0.3264 & 0.3255 & \textbf{0.3248} & \underline{0.3249} \\
       & 192 & 0.3792 & 0.3711 & \underline{0.3692} & \textbf{0.3612} & 0.3548 & \underline{0.3539} & 0.3567 & \textbf{0.3480} & 0.3595 & 0.3580 & \underline{0.3575} & \textbf{0.3500} \\
       & 336 & 0.4105 & 0.3943 & \underline{0.3942} & \textbf{0.3764} & 0.3799 & 0.3753 & \underline{0.3748} & \textbf{0.3630} & 0.3884 & \underline{0.3834} & 0.3837 & \textbf{0.3648} \\
       & 720 & 0.4475 & \underline{0.4290} & 0.4304 & \textbf{0.4034} & 0.4303 & 0.4157 & \underline{0.4137} & \textbf{0.3887} & 0.4380 & \underline{0.4253} & 0.4291 & \textbf{0.3887} \\
\midrule
\multirow{4}{*}{\rotatebox{90}{ETTm1}} & 96 & 0.4074 & \underline{0.3974} & 0.3988 & \textbf{0.3820} & 0.3937 & \underline{0.3788} & 0.3807 & \textbf{0.3784} & 0.3932 & \underline{0.3879} & 0.3886 & \textbf{0.3805} \\
       & 192 & 0.4396 & \underline{0.4295} & 0.4296 & \textbf{0.4140} & 0.4291 & \underline{0.4146} & 0.4149 & \textbf{0.4139} & 0.4276 & \underline{0.4228} & 0.4234 & \textbf{0.4170} \\
       & 336 & 0.4821 & \underline{0.4669} & 0.4676 & \textbf{0.4558} & 0.4682 & \underline{0.4514} & \textbf{0.4513} & 0.4519 & 0.4646 & 0.4589 & \underline{0.4587} & \textbf{0.4555} \\
       & 720 & 0.5410 & \underline{0.5182} & 0.5186 & \textbf{0.5008} & 0.5164 & \underline{0.4975} & 0.4987 & \textbf{0.4926} & 0.5117 & \underline{0.5041} & 0.5047 & \textbf{0.4956} \\
\midrule
\multirow{4}{*}{\rotatebox{90}{ETTm2}} & 96 & 0.2701 & 0.2683 & \underline{0.2675} & \textbf{0.2658} & 0.2636 & \underline{0.2621} & \underline{0.2621} & \textbf{0.2594} & 0.2604 & 0.2598 & \underline{0.2595} & \textbf{0.2570} \\
       & 192 & 0.3194 & 0.3161 & \underline{0.3142} & \textbf{0.3015} & 0.2908 & \underline{0.2891} & \underline{0.2891} & \textbf{0.2871} & 0.2906 & \underline{0.2893} & \textbf{0.2890} & 0.2898 \\
       & 336 & 0.3510 & 0.3480 & \underline{0.3423} & \textbf{0.3375} & 0.3198 & \underline{0.3172} & \underline{0.3172} & \textbf{0.3165} & 0.3203 & \underline{0.3195} & 0.3199 & \textbf{0.3174} \\
       & 720 & 0.3969 & 0.3831 & \underline{0.3826} & \textbf{0.3720} & 0.3652 & \underline{0.3590} & 0.3593 & \textbf{0.3547} & 0.3653 & \underline{0.3625} & 0.3638 & \textbf{0.3536} \\
\midrule
\multirow{4}{*}[1pt]{\rotatebox{90}{Exchange}} & 96 & \underline{0.2088} & \textbf{0.2079} & 0.2090 & 0.2111 & 0.2128 & \textbf{0.2119} & \underline{0.2121} & 0.2174 & 0.1996 & \textbf{0.1984} & \underline{0.1986} & 0.2007 \\
       & 192 & 0.3055 & \textbf{0.3019} & \underline{0.3040} & 0.3213 & 0.3048 & \underline{0.3023} & \textbf{0.3003} & 0.3170 & 0.2948 & \textbf{0.2932} & \underline{0.2937} & 0.3069 \\
       & 336 & 0.4295 & \textbf{0.4124} & 0.4188 & \underline{0.4133} & 0.4142 & \underline{0.3972} & \textbf{0.3930} & 0.3992 & 0.4109 & \underline{0.4060} & 0.4078 & \textbf{0.3958} \\
       & 720 & 0.6972 & \underline{0.6800} & 0.6838 & \textbf{0.5893} & 0.7150 & \underline{0.7108} & \underline{0.7108} & \textbf{0.6025} & 0.6877 & 0.6859 & \underline{0.6739} & \textbf{0.5847} \\
\midrule
\multirow{4}{*}{\rotatebox{90}{Weather}} & 96 & \underline{0.2125} & 0.2132 & \textbf{0.2113} & 0.2242 & 0.2350 & \underline{0.2344} & \textbf{0.2331} & \underline{0.2344} & 0.2247 & \underline{0.2232} & \textbf{0.2213} & 0.2310 \\
       & 192 & 0.2558 & \underline{0.2548} & \textbf{0.2546} & 0.2594 & 0.2746 & \underline{0.2679} & \textbf{0.2660} & 0.2722 & 0.2623 & \textbf{0.2595} & \underline{0.2596} & 0.2635 \\
       & 336 & 0.2989 & \underline{0.2956} & \textbf{0.2950} & 0.2969 & 0.3066 & 0.3032 & \textbf{0.3017} & \underline{0.3025} & 0.3002 & \textbf{0.2948} & \underline{0.2955} & 0.2963 \\
       & 720 & 0.3488 & \underline{0.3479} & 0.3535 & \textbf{0.3446} & 0.3533 & \underline{0.3475} & 0.3527 & \textbf{0.3457} & 0.3488 & \underline{0.3454} & 0.3480 & \textbf{0.3433} \\
\midrule
\multicolumn{2}{c}{\multirow{2}{*}{}} & \multicolumn{4}{c}{\textbf{PatchTST}}          & \multicolumn{4}{c}{\textbf{OLS}}          & \multicolumn{4}{c}{\textbf{MICN}}         \\ 
\cmidrule(lr){3-6} \cmidrule(lr){7-10} \cmidrule(lr){11-14}
\multicolumn{2}{c}{}                  & Baseline   & TAFAS  & PETSA  & FreTA  & Baseline & TAFAS & PETSA & FreTA & Baseline & TAFAS & PETSA & FreTA \\ \midrule
\multirow{4}{*}{\rotatebox{90}{ETTh1}} & 96 & 0.4530 & \underline{0.4480} & 0.4489 & \textbf{0.4463} & 0.4462 & \underline{0.4421} & \textbf{0.4419} & 0.4432 & 0.4914 & \underline{0.4803} & 0.4806 & \textbf{0.4621} \\
       & 192 & 0.4915 & \underline{0.4881} & \underline{0.4881} & \textbf{0.4822} & 0.4829 & \underline{0.4817} & 0.4827 & \textbf{0.4755} & 0.5329 & \underline{0.5216} & 0.5227 & \textbf{0.4980} \\
       & 336 & 0.5286 & \underline{0.5274} & 0.5283 & \textbf{0.5187} & 0.5141 & \underline{0.5128} & 0.5138 & \textbf{0.5072} & 0.5721 & \underline{0.5692} & 0.5706 & \textbf{0.5441} \\
       & 720 & 0.6209 & \underline{0.6181} & 0.6200 & \textbf{0.5874} & 0.6048 & 0.5997 & \underline{0.5981} & \textbf{0.5845} & 0.7095 & \underline{0.7026} & 0.7058 & \textbf{0.6302} \\
\midrule
\multirow{4}{*}{\rotatebox{90}{ETTh2}} & 96 & \underline{0.3203} & \textbf{0.3202} & \textbf{0.3202} & 0.3216 & 0.3167 & 0.3154 & \underline{0.3153} & \textbf{0.3152} & 0.3411 & 0.3363 & \underline{0.3345} & \textbf{0.3321} \\
       & 192 & 0.3617 & \underline{0.3606} & 0.3609 & \textbf{0.3461} & 0.3521 & \underline{0.3503} & 0.3508 & \textbf{0.3454} & 0.3901 & \underline{0.3776} & 0.3784 & \textbf{0.3603} \\
       & 336 & 0.3816 & \underline{0.3797} & 0.3808 & \textbf{0.3608} & 0.3794 & \underline{0.3785} & 0.3789 & \textbf{0.3602} & 0.4148 & \underline{0.3993} & 0.3996 & \textbf{0.3763} \\
       & 720 & 0.4526 & \underline{0.4325} & 0.4364 & \textbf{0.3878} & 0.4339 & 0.4162 & \underline{0.4147} & \textbf{0.3866} & 0.4534 & 0.4484 & \underline{0.4482} & \textbf{0.4234} \\
\midrule
\multirow{4}{*}{\rotatebox{90}{ETTm1}} & 96 & 0.4133 & \underline{0.4071} & 0.4098 & \textbf{0.3839} & 0.3932 & \underline{0.3810} & 0.3832 & \textbf{0.3784} & 0.4470 & \underline{0.4209} & 0.4226 & \textbf{0.4013} \\
       & 192 & 0.4425 & \underline{0.4339} & 0.4368 & \textbf{0.4224} & 0.4284 & \underline{0.4142} & 0.4169 & \textbf{0.4141} & 0.4657 & \underline{0.4513} & 0.4522 & \textbf{0.4317} \\
       & 336 & 0.4752 & \underline{0.4708} & 0.4734 & \textbf{0.4569} & 0.4670 & \textbf{0.4494} & \underline{0.4521} & 0.4529 & 0.5028 & \underline{0.4835} & \underline{0.4835} & \textbf{0.4645} \\
       & 720 & 0.5171 & \underline{0.5106} & 0.5138 & \textbf{0.5014} & 0.5153 & \underline{0.4965} & 0.4979 & \textbf{0.4945} & 0.5399 & \underline{0.5340} & 0.5362 & \textbf{0.5066} \\
\midrule
\multirow{4}{*}{\rotatebox{90}{ETTm2}} & 96 & 0.2599 & \underline{0.2596} & \underline{0.2596} & \textbf{0.2582} & 0.2637 & \underline{0.2627} & \underline{0.2627} & \textbf{0.2594} & 0.2747 & 0.2746 & \underline{0.2741} & \textbf{0.2690} \\
       & 192 & 0.3025 & \underline{0.3018} & \underline{0.3018} & \textbf{0.2929} & 0.2908 & 0.2892 & \underline{0.2891} & \textbf{0.2868} & 0.3048 & \underline{0.3032} & 0.3036 & \textbf{0.2963} \\
       & 336 & \underline{0.3283} & 0.3290 & 0.3292 & \textbf{0.3268} & 0.3198 & \underline{0.3174} & \underline{0.3174} & \textbf{0.3163} & 0.3351 & \underline{0.3296} & 0.3310 & \textbf{0.3260} \\
       & 720 & 0.3825 & \underline{0.3803} & 0.3811 & \textbf{0.3617} & 0.3652 & 0.3595 & \underline{0.3591} & \textbf{0.3549} & 0.3846 & 0.3766 & \underline{0.3733} & \textbf{0.3623} \\
\midrule
\multirow{4}{*}[1pt]{\rotatebox{90}{Exchange}} & 96 & 0.2038 & \textbf{0.2023} & \underline{0.2029} & 0.2072 & 0.1968 & \textbf{0.1960} & \underline{0.1961} & 0.1977 & 0.2417 & \underline{0.2360} & \textbf{0.2357} & 0.2427 \\
       & 192 & 0.3084 & \textbf{0.3036} & \underline{0.3062} & 0.3127 & 0.2930 & \textbf{0.2907} & \underline{0.2918} & 0.3064 & 0.3339 & \textbf{0.3265} & \underline{0.3283} & 0.3357 \\
       & 336 & 0.4233 & 0.4179 & \underline{0.4170} & \textbf{0.4020} & 0.4087 & 0.3981 & \textbf{0.3895} & \underline{0.3956} & 0.4562 & \underline{0.4146} & \textbf{0.4095} & 0.4256 \\
       & 720 & \underline{0.7031} & \underline{0.7031} & 0.7033 & \textbf{0.5955} & 0.6871 & \underline{0.6764} & 0.6769 & \textbf{0.5859} & 0.9165 & 0.8858 & \underline{0.8733} & \textbf{0.7237} \\
\midrule
\multirow{4}{*}{\rotatebox{90}{Weather}} & 96 & \textbf{0.2143} & 0.2152 & \underline{0.2145} & 0.2212 & 0.2344 & \underline{0.2329} & \textbf{0.2283} & 0.2342 & \underline{0.2211} & \textbf{0.2202} & 0.2214 & 0.2280 \\
       & 192 & 0.2569 & 0.2582 & \underline{0.2568} & \textbf{0.2564} & 0.2705 & \underline{0.2680} & \textbf{0.2671} & 0.2685 & 0.2642 & \textbf{0.2606} & 0.2648 & \underline{0.2639} \\
       & 336 & 0.2965 & \underline{0.2949} & 0.2960 & \textbf{0.2929} & 0.3064 & \underline{0.3011} & 0.3013 & \textbf{0.3010} & 0.3024 & \textbf{0.3002} & 0.3044 & \underline{0.3010} \\
       & 720 & \underline{0.3478} & 0.3601 & 0.3539 & \textbf{0.3415} & 0.3528 & \underline{0.3495} & 0.3520 & \textbf{0.3466} & \underline{0.3495} & 0.3560 & 0.3675 & \textbf{0.3430} \\
 \bottomrule
\end{tabular}%
}
\end{table*}

\begin{table*}[t]
    \centering
    \caption{95\% confidence intervals of MSE over five random seeds. Each cell reports the lower and upper endpoints; \textbf{bold} indicates the method with the lowest mean MSE.}
    \label{tab:full_ci_results}

    \setlength{\tabcolsep}{1pt}

    \newcommand{\mycell}[2]{\shortstack{#1 \\[-2pt] #2}}

    \resizebox{\textwidth}{!}{%

        \tiny 
        \renewcommand{\arraystretch}{1.2} 

        \begin{tabular}{@{}cc ccc ccc ccc ccc ccc ccc@{}}
            \toprule
            \multicolumn{2}{c}{} & \multicolumn{6}{c}{\textbf{Transformer-based}} & \multicolumn{6}{c}{\textbf{Linear-based}} & \multicolumn{6}{c}{\textbf{MLP-based}} \\
            \cmidrule(lr){3-8} \cmidrule(lr){9-14} \cmidrule(lr){15-20}
            \multicolumn{2}{c}{} & \multicolumn{3}{c}{iTransformer} & \multicolumn{3}{c}{PatchTST} & \multicolumn{3}{c}{DLinear} & \multicolumn{3}{c}{OLS} & \multicolumn{3}{c}{FreTS} & \multicolumn{3}{c}{MICN} \\
            \cmidrule(lr){3-5} \cmidrule(lr){6-8} \cmidrule(lr){9-11} \cmidrule(lr){12-14} \cmidrule(lr){15-17} \cmidrule(lr){18-20}
            Dataset & H & TAFAS & PETSA & FreTA & TAFAS & PETSA & FreTA & TAFAS & PETSA & FreTA & TAFAS & PETSA & FreTA & TAFAS & PETSA & FreTA & TAFAS & PETSA & FreTA \\
            \midrule
\multirow{4}{*}{\rotatebox[origin=c]{90}{\textbf{ETTh1}}} & 96 & \mycell{.4346}{-.4351} & \mycell{.4313}{-.4332} & \textbf{\mycell{.4315}{-.4330}} & \mycell{.4268}{-.4269} & \mycell{.4274}{-.4277} & \textbf{\mycell{.4254}{-.4261}} & \mycell{.4617}{-.4617} & \mycell{.4593}{-.4601} & \textbf{\mycell{.4535}{-.4543}} & \mycell{.4441}{-.4441} & \mycell{.4432}{-.4444} & \textbf{\mycell{.4371}{-.4381}} & \mycell{.4403}{-.4403} & \textbf{\mycell{.4381}{-.4392}} & \mycell{.4421}{-.4433} & \mycell{.5001}{-.5012} & \mycell{.4944}{-.4951} & \textbf{\mycell{.4564}{-.4597}} \\
 & 192 & \mycell{.5029}{-.5034} & \mycell{.5002}{-.5012} & \textbf{\mycell{.4924}{-.4948}} & \mycell{.4835}{-.4838} & \mycell{.4837}{-.4840} & \textbf{\mycell{.4726}{-.4747}} & \mycell{.5117}{-.5117} & \mycell{.5108}{-.5119} & \textbf{\mycell{.4989}{-.5019}} & \mycell{.5027}{-.5027} & \mycell{.5040}{-.5042} & \textbf{\mycell{.4809}{-.4839}} & \mycell{.4961}{-.4961} & \mycell{.4960}{-.4967} & \textbf{\mycell{.4848}{-.4869}} & \mycell{.5711}{-.5717} & \mycell{.5682}{-.5713} & \textbf{\mycell{.5045}{-.5086}} \\
 & 336 & \mycell{.5613}{-.5619} & \mycell{.5621}{-.5630} & \textbf{\mycell{.5414}{-.5421}} & \mycell{.5530}{-.5530} & \mycell{.5547}{-.5549} & \textbf{\mycell{.5299}{-.5307}} & \mycell{.5604}{-.5604} & \mycell{.5610}{-.5618} & \textbf{\mycell{.5429}{-.5440}} & \mycell{.5486}{-.5486} & \mycell{.5505}{-.5506} & \textbf{\mycell{.5275}{-.5285}} & \mycell{.5528}{-.5528} & \mycell{.5540}{-.5541} & \textbf{\mycell{.5339}{-.5347}} & \mycell{.6591}{-.6592} & \mycell{.6620}{-.6621} & \textbf{\mycell{.5717}{-.5761}} \\
 & 720 & \mycell{.6606}{-.6620} & \mycell{.6599}{-.6630} & \textbf{\mycell{.6268}{-.6310}} & \mycell{.6978}{-.6979} & \mycell{.7030}{-.7038} & \textbf{\mycell{.6198}{-.6259}} & \mycell{.6820}{-.6820} & \mycell{.6732}{-.6746} & \textbf{\mycell{.6420}{-.6461}} & \mycell{.6757}{-.6757} & \mycell{.6725}{-.6736} & \textbf{\mycell{.6312}{-.6348}} & \mycell{.6871}{-.6871} & \mycell{.6823}{-.6858} & \textbf{\mycell{.6520}{-.6566}} & \mycell{.8876}{-.8881} & \mycell{.8950}{-.8960} & \textbf{\mycell{.6979}{-.7076}} \\
\midrule
\multirow{4}{*}{\rotatebox[origin=c]{90}{\textbf{ETTh2}}} & 96 & \mycell{.2537}{-.2548} & \mycell{.2538}{-.2540} & \textbf{\mycell{.2520}{-.2541}} & \mycell{.2354}{-.2354} & \mycell{.2354}{-.2354} & \textbf{\mycell{.2338}{-.2352}} & \textbf{\mycell{.2302}{-.2302}} & \mycell{.2305}{-.2307} & \mycell{.2301}{-.2312} & \textbf{\mycell{.2283}{-.2283}} & \mycell{.2286}{-.2287} & \mycell{.2278}{-.2290} & \mycell{.2367}{-.2367} & \mycell{.2365}{-.2366} & \textbf{\mycell{.2335}{-.2359}} & \mycell{.2523}{-.2525} & \mycell{.2523}{-.2527} & \textbf{\mycell{.2468}{-.2514}} \\
 & 192 & \mycell{.2956}{-.2970} & \mycell{.2948}{-.2951} & \textbf{\mycell{.2804}{-.2818}} & \mycell{.2844}{-.2844} & \mycell{.2848}{-.2848} & \textbf{\mycell{.2639}{-.2661}} & \mycell{.2841}{-.2841} & \mycell{.2855}{-.2881} & \textbf{\mycell{.2723}{-.2737}} & \mycell{.2817}{-.2817} & \mycell{.2822}{-.2824} & \textbf{\mycell{.2695}{-.2718}} & \mycell{.2846}{-.2846} & \mycell{.2845}{-.2846} & \textbf{\mycell{.2691}{-.2720}} & \mycell{.3115}{-.3119} & \mycell{.3143}{-.3148} & \textbf{\mycell{.2839}{-.2866}} \\
 & 336 & \mycell{.3288}{-.3299} & \mycell{.3296}{-.3300} & \textbf{\mycell{.2954}{-.2966}} & \mycell{.3153}{-.3154} & \mycell{.3165}{-.3166} & \textbf{\mycell{.2846}{-.2876}} & \mycell{.3185}{-.3185} & \mycell{.3182}{-.3188} & \textbf{\mycell{.2922}{-.2944}} & \mycell{.3245}{-.3245} & \mycell{.3250}{-.3251} & \textbf{\mycell{.2894}{-.2925}} & \mycell{.3249}{-.3249} & \mycell{.3256}{-.3260} & \textbf{\mycell{.2888}{-.2919}} & \mycell{.3392}{-.3401} & \mycell{.3419}{-.3423} & \textbf{\mycell{.3001}{-.3043}} \\
 & 720 & \mycell{.3916}{-.3927} & \mycell{.3935}{-.3940} & \textbf{\mycell{.3410}{-.3420}} & \mycell{.4017}{-.4021} & \mycell{.4095}{-.4103} & \textbf{\mycell{.3249}{-.3266}} & \mycell{.3873}{-.3873} & \mycell{.3853}{-.3854} & \textbf{\mycell{.3328}{-.3337}} & \mycell{.3905}{-.3905} & \mycell{.3880}{-.3883} & \textbf{\mycell{.3311}{-.3321}} & \mycell{.3922}{-.3922} & \mycell{.3970}{-.3978} & \textbf{\mycell{.3227}{-.3246}} & \mycell{.4319}{-.4327} & \mycell{.4313}{-.4315} & \textbf{\mycell{.3764}{-.3799}} \\
\midrule
\multirow{4}{*}{\rotatebox[origin=c]{90}{\textbf{ETTm1}}} & 96 & \mycell{.3635}{-.3644} & \mycell{.3630}{-.3643} & \textbf{\mycell{.3297}{-.3306}} & \mycell{.3934}{-.3936} & \mycell{.3974}{-.3981} & \textbf{\mycell{.3393}{-.3414}} & \mycell{.3495}{-.3495} & \mycell{.3522}{-.3532} & \textbf{\mycell{.3411}{-.3432}} & \mycell{.3540}{-.3540} & \mycell{.3572}{-.3583} & \textbf{\mycell{.3408}{-.3427}} & \mycell{.3581}{-.3581} & \mycell{.3568}{-.3579} & \textbf{\mycell{.3394}{-.3409}} & \mycell{.3983}{-.3991} & \mycell{.3986}{-.4024} & \textbf{\mycell{.3604}{-.3615}} \\
 & 192 & \mycell{.4159}{-.4168} & \mycell{.4146}{-.4152} & \textbf{\mycell{.3879}{-.3909}} & \mycell{.4381}{-.4383} & \mycell{.4429}{-.4438} & \textbf{\mycell{.4012}{-.4058}} & \mycell{.4165}{-.4165} & \mycell{.4179}{-.4191} & \textbf{\mycell{.4045}{-.4078}} & \mycell{.4189}{-.4189} & \mycell{.4226}{-.4234} & \textbf{\mycell{.4033}{-.4066}} & \mycell{.4212}{-.4212} & \mycell{.4198}{-.4202} & \textbf{\mycell{.4035}{-.4066}} & \mycell{.4571}{-.4581} & \mycell{.4565}{-.4594} & \textbf{\mycell{.4139}{-.4175}} \\
 & 336 & \mycell{.4760}{-.4772} & \mycell{.4745}{-.4765} & \textbf{\mycell{.4509}{-.4541}} & \mycell{.4977}{-.4978} & \mycell{.5013}{-.5017} & \textbf{\mycell{.4544}{-.4591}} & \mycell{.4798}{-.4798} & \mycell{.4795}{-.4807} & \textbf{\mycell{.4660}{-.4699}} & \mycell{.4814}{-.4814} & \mycell{.4847}{-.4856} & \textbf{\mycell{.4639}{-.4679}} & \mycell{.4827}{-.4827} & \mycell{.4788}{-.4791} & \textbf{\mycell{.4652}{-.4706}} & \mycell{.5112}{-.5117} & \mycell{.5086}{-.5097} & \textbf{\mycell{.4662}{-.4692}} \\
 & 720 & \mycell{.5566}{-.5572} & \mycell{.5559}{-.5571} & \textbf{\mycell{.5251}{-.5283}} & \mycell{.5466}{-.5467} & \mycell{.5524}{-.5530} & \textbf{\mycell{.5114}{-.5163}} & \mycell{.5488}{-.5488} & \mycell{.5525}{-.5535} & \textbf{\mycell{.5306}{-.5339}} & \mycell{.5480}{-.5480} & \mycell{.5515}{-.5522} & \textbf{\mycell{.5275}{-.5323}} & \mycell{.5485}{-.5485} & \mycell{.5474}{-.5479} & \textbf{\mycell{.5250}{-.5283}} & \mycell{.5999}{-.6001} & \mycell{.6039}{-.6046} & \textbf{\mycell{.5400}{-.5443}} \\
\midrule
\multirow{4}{*}{\rotatebox[origin=c]{90}{\textbf{ETTm2}}} & 96 & \mycell{.1674}{-.1677} & \mycell{.1670}{-.1671} & \textbf{\mycell{.1629}{-.1678}} & \mycell{.1594}{-.1594} & \mycell{.1594}{-.1594} & \textbf{\mycell{.1558}{-.1572}} & \mycell{.1583}{-.1583} & \mycell{.1584}{-.1586} & \textbf{\mycell{.1540}{-.1557}} & \mycell{.1592}{-.1592} & \mycell{.1592}{-.1593} & \textbf{\mycell{.1541}{-.1558}} & \mycell{.1574}{-.1574} & \mycell{.1573}{-.1574} & \textbf{\mycell{.1531}{-.1543}} & \mycell{.1744}{-.1748} & \mycell{.1756}{-.1760} & \textbf{\mycell{.1642}{-.1670}} \\
 & 192 & \mycell{.2245}{-.2248} & \mycell{.2229}{-.2236} & \textbf{\mycell{.2039}{-.2060}} & \mycell{.2058}{-.2058} & \mycell{.2058}{-.2058} & \textbf{\mycell{.1918}{-.1931}} & \mycell{.1913}{-.1913} & \mycell{.1913}{-.1915} & \textbf{\mycell{.1868}{-.1878}} & \mycell{.1920}{-.1920} & \mycell{.1918}{-.1920} & \textbf{\mycell{.1871}{-.1879}} & \mycell{.1908}{-.1908} & \mycell{.1908}{-.1909} & \textbf{\mycell{.1856}{-.1867}} & \mycell{.2094}{-.2100} & \mycell{.2119}{-.2124} & \textbf{\mycell{.1964}{-.1984}} \\
 & 336 & \mycell{.2603}{-.2675} & \mycell{.2565}{-.2581} & \textbf{\mycell{.2484}{-.2505}} & \mycell{.2486}{-.2486} & \mycell{.2488}{-.2488} & \textbf{\mycell{.2391}{-.2401}} & \mycell{.2289}{-.2289} & \mycell{.2292}{-.2293} & \textbf{\mycell{.2250}{-.2265}} & \mycell{.2299}{-.2299} & \mycell{.2301}{-.2303} & \textbf{\mycell{.2253}{-.2270}} & \mycell{.2310}{-.2310} & \mycell{.2315}{-.2316} & \textbf{\mycell{.2214}{-.2227}} & \mycell{.2452}{-.2457} & \mycell{.2487}{-.2490} & \textbf{\mycell{.2341}{-.2362}} \\
 & 720 & \mycell{.3187}{-.3211} & \mycell{.3189}{-.3194} & \textbf{\mycell{.3008}{-.3025}} & \mycell{.3301}{-.3302} & \mycell{.3314}{-.3318} & \textbf{\mycell{.2944}{-.2986}} & \mycell{.2968}{-.2968} & \mycell{.2962}{-.2965} & \textbf{\mycell{.2852}{-.2870}} & \mycell{.2982}{-.2982} & \mycell{.2976}{-.2978} & \textbf{\mycell{.2861}{-.2872}} & \mycell{.2974}{-.2974} & \mycell{.2993}{-.2994} & \textbf{\mycell{.2759}{-.2795}} & \mycell{.3214}{-.3220} & \mycell{.3160}{-.3163} & \textbf{\mycell{.2886}{-.2937}} \\
\midrule
\multirow{4}{*}{\rotatebox[origin=c]{90}{\shortstack{\textbf{Exchange}}}} & 96 & \textbf{\mycell{.0850}{-.0853}} & \mycell{.0861}{-.0863} & \mycell{.0860}{-.0871} & \mycell{.0839}{-.0839} & \mycell{.0851}{-.0851} & \textbf{\mycell{.0830}{-.0844}} & \mycell{.0881}{-.0881} & \textbf{\mycell{.0877}{-.0880}} & \mycell{.0896}{-.0903} & \mycell{.0807}{-.0807} & \mycell{.0807}{-.0808} & \textbf{\mycell{.0791}{-.0798}} & \mycell{.0817}{-.0817} & \mycell{.0817}{-.0818} & \textbf{\mycell{.0813}{-.0819}} & \mycell{.1076}{-.1085} & \textbf{\mycell{.1078}{-.1080}} & \mycell{.1086}{-.1112} \\
 & 192 & \mycell{.1740}{-.1750} & \mycell{.1774}{-.1775} & \textbf{\mycell{.1718}{-.1747}} & \mycell{.1803}{-.1807} & \mycell{.1856}{-.1859} & \textbf{\mycell{.1651}{-.1677}} & \mycell{.1757}{-.1757} & \mycell{.1728}{-.1737} & \textbf{\mycell{.1685}{-.1693}} & \mycell{.1692}{-.1692} & \mycell{.1702}{-.1705} & \textbf{\mycell{.1595}{-.1609}} & \mycell{.1711}{-.1711} & \mycell{.1716}{-.1717} & \textbf{\mycell{.1606}{-.1619}} & \mycell{.2004}{-.2020} & \mycell{.2015}{-.2020} & \textbf{\mycell{.1868}{-.1891}} \\
 & 336 & \mycell{.3100}{-.3151} & \mycell{.3259}{-.3272} & \textbf{\mycell{.2827}{-.2845}} & \mycell{.3224}{-.3232} & \mycell{.3278}{-.3284} & \textbf{\mycell{.2715}{-.2726}} & \mycell{.2939}{-.2939} & \mycell{.2917}{-.2926} & \textbf{\mycell{.2686}{-.2709}} & \mycell{.3006}{-.3006} & \mycell{.2865}{-.2881} & \textbf{\mycell{.2635}{-.2651}} & \mycell{.3153}{-.3153} & \mycell{.3176}{-.3185} & \textbf{\mycell{.2647}{-.2661}} & \mycell{.3112}{-.3135} & \mycell{.3081}{-.3093} & \textbf{\mycell{.3024}{-.3045}} \\
 & 720 & \mycell{.8055}{-.8229} & \mycell{.8166}{-.8218} & \textbf{\mycell{.5780}{-.5811}} & \mycell{.8738}{-.8738} & \mycell{.8749}{-.8749} & \textbf{\mycell{.5901}{-.5924}} & \mycell{.8757}{-.8757} & \mycell{.8778}{-.8781} & \textbf{\mycell{.5992}{-.6040}} & \mycell{.8101}{-.8101} & \mycell{.8080}{-.8128} & \textbf{\mycell{.5697}{-.5734}} & \mycell{.8288}{-.8288} & \mycell{.8038}{-.8069} & \textbf{\mycell{.5660}{-.5716}} & \mycell{1.4100}{--1.4360} & \mycell{1.3905}{--1.4003} & \textbf{\mycell{.9288}{-.9412}} \\
\midrule
\multirow{4}{*}{\rotatebox[origin=c]{90}{\textbf{Weather}}} & 96 & \mycell{.1657}{-.1661} & \mycell{.1666}{-.1671} & \textbf{\mycell{.1624}{-.1639}} & \mycell{.1706}{-.1707} & \mycell{.1720}{-.1721} & \textbf{\mycell{.1627}{-.1639}} & \mycell{.1792}{-.1792} & \mycell{.1798}{-.1847} & \textbf{\mycell{.1714}{-.1736}} & \mycell{.1852}{-.1852} & \mycell{.1803}{-.1834} & \textbf{\mycell{.1714}{-.1732}} & \mycell{.1763}{-.1763} & \mycell{.1769}{-.1776} & \textbf{\mycell{.1686}{-.1707}} & \mycell{.1747}{-.1750} & \mycell{.1779}{-.1782} & \textbf{\mycell{.1656}{-.1685}} \\
 & 192 & \mycell{.2097}{-.2099} & \mycell{.2128}{-.2135} & \textbf{\mycell{.2052}{-.2079}} & \mycell{.2145}{-.2147} & \mycell{.2175}{-.2176} & \textbf{\mycell{.2020}{-.2042}} & \mycell{.2243}{-.2243} & \mycell{.2246}{-.2261} & \textbf{\mycell{.2157}{-.2189}} & \mycell{.2243}{-.2243} & \mycell{.2259}{-.2278} & \textbf{\mycell{.2130}{-.2165}} & \mycell{.2205}{-.2205} & \mycell{.2231}{-.2235} & \textbf{\mycell{.2079}{-.2112}} & \mycell{.2168}{-.2176} & \mycell{.2239}{-.2245} & \textbf{\mycell{.2077}{-.2132}} \\
 & 336 & \mycell{.2602}{-.2612} & \mycell{.2649}{-.2652} & \textbf{\mycell{.2557}{-.2583}} & \mycell{.2717}{-.2718} & \mycell{.2746}{-.2749} & \textbf{\mycell{.2505}{-.2533}} & \mycell{.2709}{-.2709} & \mycell{.2742}{-.2752} & \textbf{\mycell{.2605}{-.2643}} & \mycell{.2745}{-.2745} & \mycell{.2771}{-.2775} & \textbf{\mycell{.2618}{-.2656}} & \mycell{.2681}{-.2681} & \mycell{.2709}{-.2713} & \textbf{\mycell{.2562}{-.2603}} & \mycell{.2667}{-.2692} & \mycell{.2799}{-.2806} & \textbf{\mycell{.2618}{-.2651}} \\
 & 720 & \mycell{.3386}{-.3390} & \mycell{.3466}{-.3482} & \textbf{\mycell{.3170}{-.3218}} & \mycell{.3417}{-.3422} & \mycell{.3440}{-.3449} & \textbf{\mycell{.3152}{-.3202}} & \mycell{.3499}{-.3499} & \mycell{.3501}{-.3519} & \textbf{\mycell{.3196}{-.3251}} & \mycell{.3568}{-.3568} & \mycell{.3622}{-.3625} & \textbf{\mycell{.3195}{-.3261}} & \mycell{.3525}{-.3525} & \mycell{.3578}{-.3581} & \textbf{\mycell{.3204}{-.3247}} & \mycell{.3467}{-.3481} & \mycell{.3665}{-.3675} & \textbf{\mycell{.3248}{-.3267}} \\
            \bottomrule
        \end{tabular}%
    }
\end{table*}

\FloatBarrier
\section{Theoretical Analysis}
\label{appendix:theory}

We analyze three design choices in the output-side adaptation
of FreTA: applying the Legendre Trend Adapter (LTA) before
spectral shaping, restricting spectral correction to a fixed
low-frequency support, and shrinking the selected output
frequencies according to the forecast horizon. The analysis is
given for one variate and extends channel-wise by summing the
corresponding squared errors. We do not analyze the
cross-variate mixer in this section.

We use the unitary full DFT
$\mathbf U_T\in\mathbb C^{T\times T}$, indexed by
$k,t\in\{0,\ldots,T-1\}$, with
\begin{equation}
(\mathbf U_T)_{k,t}
=
T^{-1/2}
e^{-2\pi\mathrm{i}kt/T}.
\label{eq:unitary_dft}
\end{equation}
It satisfies Parseval's identity
\begin{equation}
\|\mathbf U_T\mathbf z\|_2
=
\|\mathbf z\|_2.
\label{eq:unitary_parseval}
\end{equation}
The one-sided \texttt{rFFT} used in the implementation is
equivalent after the standard conjugate-symmetry weighting.
Since the DFT is unitary, transforming a correction into the
frequency domain does not by itself reduce its approximation
complexity. Restricting adaptation to a low-frequency support
is advantageous when the required correction has limited
energy outside that support. We relate this out-of-band energy
to the boundary terms represented by the LTA.

\subsection{Boundary Leakage and Legendre Residual Correction}
\label{appendix:boundary_lta}

Let $\widetilde u$ denote the prediction entering the output
adapter for one variate, and let $u^\star$ denote its target.
The oracle additive correction before applying the LTA is
\begin{equation}
r_0
=
u^\star-\widetilde u.
\label{eq:oracle_residual_before_lta}
\end{equation}
After adding a low-order polynomial
$q_{\boldsymbol\theta}$ to the prediction, the remaining
oracle correction is
\begin{equation}
r_{\boldsymbol\theta}
=
u^\star-
\left(
\widetilde u+q_{\boldsymbol\theta}
\right)
=
r_0-q_{\boldsymbol\theta}.
\label{eq:oracle_residual_after_lta}
\end{equation}
This oracle residual is used only to analyze approximation
capacity and is not available during inference.

A finite-window residual is implicitly treated as one period
when transformed by the DFT. Endpoint mismatch in its
periodic extension therefore introduces a slowly decaying
spectral component.

\begin{proposition}[Boundary-Induced Fourier Tail]
\label{prop:boundary_tail}
Let $r\in W^{2,1}([0,1])$, and define
\begin{equation}
c_k(r)
=
\int_0^1
r(s)e^{-2\pi\mathrm{i}ks}\,ds,
\qquad
k\neq0.
\label{eq:continuous_fourier_coeff}
\end{equation}
Let
\begin{equation}
J(r)=r(0)-r(1),
\qquad
D(r)=r'(0)-r'(1).
\label{eq:boundary_mismatch_definitions}
\end{equation}
Then
\begin{equation}
\left|
c_k(r)
-
\frac{J(r)}{2\pi\mathrm{i}k}
\right|
\leq
\frac{
|D(r)|+\|r''\|_{L^1}
}{
(2\pi|k|)^2
}.
\label{eq:boundary_fourier_bound}
\end{equation}
Consequently, if $J(r)\neq0$, then
\begin{equation}
c_k(r)
=
\frac{J(r)}{2\pi\mathrm{i}k}
+
O(|k|^{-2}),
\label{eq:nonzero_jump_expansion}
\end{equation}
and hence $|c_k(r)|=\Theta(|k|^{-1})$. If
$J(r)=0$, then
\begin{equation}
|c_k(r)|
=
O(|k|^{-2}).
\label{eq:boundary_matched_decay}
\end{equation}
\end{proposition}

\begin{proof}
Integration by parts gives
\begin{equation}
c_k(r)
=
\frac{r(0)-r(1)}{2\pi\mathrm{i}k}
+
\frac{1}{2\pi\mathrm{i}k}
\int_0^1
r'(s)e^{-2\pi\mathrm{i}ks}\,ds.
\label{eq:first_integration_by_parts}
\end{equation}
Applying integration by parts to the remaining integral yields
\begin{equation}
\begin{aligned}
c_k(r)
={}&
\frac{J(r)}{2\pi\mathrm{i}k}
+
\frac{D(r)}
     {(2\pi\mathrm{i}k)^2}
\\
&+
\frac{1}
     {(2\pi\mathrm{i}k)^2}
\int_0^1
r''(s)e^{-2\pi\mathrm{i}ks}\,ds.
\end{aligned}
\label{eq:second_integration_by_parts}
\end{equation}
Subtracting the leading boundary term and applying the
triangle inequality proves
Eq.~\eqref{eq:boundary_fourier_bound}. The two decay
statements follow directly.
\end{proof}

The coefficient bound also controls the total energy omitted
by a low-frequency representation.

\begin{corollary}[Fourier Tail-Energy Bound]
\label{cor:fourier_tail_energy}
Under the assumptions of
Proposition~\ref{prop:boundary_tail}, suppose
\begin{equation}
|J(r)|\leq\delta,
\qquad
A_r
=
|D(r)|+\|r''\|_{L^1}.
\label{eq:tail_bound_constants}
\end{equation}
For every integer $m\geq1$,
\begin{equation}
\sum_{|k|>m}
|c_k(r)|^2
\leq
\frac{\delta^2}{\pi^2m}
+
\frac{A_r^2}{12\pi^4m^3}.
\label{eq:fourier_tail_energy_bound}
\end{equation}
If $J(r)=0$, the $O(m^{-1})$ term vanishes, and the
remaining upper bound decays as $O(m^{-3})$.
\end{corollary}

\begin{proof}
Proposition~\ref{prop:boundary_tail} gives
\begin{equation}
|c_k(r)|
\leq
\frac{\delta}{2\pi|k|}
+
\frac{A_r}{(2\pi|k|)^2}.
\label{eq:coefficient_sum_bound}
\end{equation}
Using $(a+b)^2\leq2a^2+2b^2$,
\begin{equation}
|c_k(r)|^2
\leq
\frac{\delta^2}{2\pi^2k^2}
+
\frac{A_r^2}{8\pi^4k^4}.
\label{eq:squared_coefficient_bound}
\end{equation}
Summing over positive and negative frequencies and using
\begin{equation}
\sum_{k=m+1}^{\infty}\frac{1}{k^2}
\leq
\frac{1}{m},
\qquad
\sum_{k=m+1}^{\infty}\frac{1}{k^4}
\leq
\frac{1}{3m^3}
\label{eq:p_series_tail_bounds}
\end{equation}
proves Eq.~\eqref{eq:fourier_tail_energy_bound}.
\end{proof}

\paragraph{Legendre control of residual boundary terms.}

For the first $K$ Legendre polynomials, define
\begin{equation}
q_{\boldsymbol\theta}(s)
=
\sum_{j=0}^{K-1}
\theta_jP_j(2s-1).
\label{eq:continuous_legendre_correction}
\end{equation}
Since
\begin{equation}
P_j(1)=1,
\qquad
P_j(-1)=(-1)^j,
\label{eq:legendre_endpoint_values}
\end{equation}
the endpoint jump of the residual after applying the LTA is
\begin{equation}
J(r_{\boldsymbol\theta})
=
J(r_0)
+
2
\sum_{\substack{0\leq j<K\\j\ \mathrm{odd}}}
\theta_j.
\label{eq:lta_residual_jump_control}
\end{equation}
For any fixed residual and $K\geq2$, choosing
\begin{equation}
\theta_1
=
-\frac{J(r_0)}{2}
\label{eq:linear_legendre_jump_cancellation}
\end{equation}
cancels its endpoint-value mismatch.

For the default setting $K=3$, the first three basis
functions are
\begin{equation}
P_0(x)=1,
\qquad
P_1(x)=x,
\qquad
P_2(x)=\frac{1}{2}(3x^2-1).
\label{eq:first_legendre_polynomials}
\end{equation}
Their effects on the continuous residual boundary terms are
\begin{equation}
\begin{aligned}
J(r_{\boldsymbol\theta})
&=
J(r_0)+2\theta_1,
\\
D(r_{\boldsymbol\theta})
&=
D(r_0)+12\theta_2.
\end{aligned}
\label{eq:lta_continuous_boundary_control}
\end{equation}
Thus, the coefficients
\begin{equation}
\theta_1
=
-\frac{J(r_0)}{2},
\qquad
\theta_2
=
-\frac{D(r_0)}{12}
\label{eq:continuous_boundary_cancellation}
\end{equation}
cancel the endpoint-value and endpoint-derivative mismatches,
respectively. The constant coefficient $\theta_0$ changes the
global level without affecting either mismatch.

The sampled basis used in FreTA satisfies an analogous exact
identity. Let
\begin{equation}
\begin{split}
x_t &= \frac{2t}{T-1}-1, \qquad t=0,\ldots,T-1, \\
q_t &= \sum_{j=0}^{2}\theta_j P_j(x_t).
\end{split}
\label{eq:sampled_legendre_basis}
\end{equation}
Define
\begin{equation}
J_T(\mathbf v)
=
v_0-v_{T-1}
\label{eq:discrete_endpoint_jump}
\end{equation}
and the scaled endpoint-slope mismatch
\begin{equation}
D_T(\mathbf v)
=
(T-1)
\left[
(v_1-v_0)
-
(v_{T-1}-v_{T-2})
\right].
\label{eq:discrete_endpoint_slope}
\end{equation}
For
$\mathbf r_{\boldsymbol\theta}
=
\mathbf r_0-\mathbf q_{\boldsymbol\theta}$,
direct evaluation gives
\begin{equation}
\begin{aligned}
J_T(\mathbf r_{\boldsymbol\theta})
&=
J_T(\mathbf r_0)+2\theta_1,
\\
D_T(\mathbf r_{\boldsymbol\theta})
&=
D_T(\mathbf r_0)
+
12
\left(
1-\frac{1}{T-1}
\right)
\theta_2.
\end{aligned}
\label{eq:lta_discrete_boundary_control}
\end{equation}

These identities characterize the correction directions
represented by the LTA. When the learned coefficients reduce
$|J(r_{\boldsymbol\theta})|$,
Corollary~\ref{cor:fourier_tail_energy} gives a smaller
leading term in the upper bound on the residual tail energy.
Reducing $|D(r_{\boldsymbol\theta})|$ decreases the constant
of the remaining $O(m^{-3})$ term, although it does not
further improve the decay order under the present
$W^{2,1}$ assumption.

\paragraph{Finite-window interpretation.}

The same wrap-around term appears in the finite DFT. For
\begin{equation}
\widetilde v_k
=
T^{-1/2}
\sum_{t=0}^{T-1}
v_tz_k^t,
\qquad
z_k=e^{-2\pi\mathrm{i}k/T},
\label{eq:finite_dft_definition}
\end{equation}
discrete summation by parts gives, for every nonzero bin,
\begin{equation}
(1-z_k)\widetilde v_k
=
T^{-1/2}
\left[
v_0-v_{T-1}
+
\sum_{t=1}^{T-1}
(v_t-v_{t-1})z_k^t
\right].
\label{eq:finite_dft_boundary_identity}
\end{equation}
Since
\begin{equation}
|1-z_k|
=
2
\left|
\sin\left(\frac{\pi k}{T}\right)
\right|,
\label{eq:finite_difference_frequency_response}
\end{equation}
the wrap-around difference $v_0-v_{T-1}$ enters the
implemented finite spectrum through the same first-order
mechanism as the continuous boundary term in
Proposition~\ref{prop:boundary_tail}. The continuous
tail-energy bound should be interpreted through a smooth
interpolation of the finite forecast window; the discrete
identity confirms that the corresponding endpoint term is
present in the implemented DFT.

\subsection{Approximation with a Fixed Low-Frequency Support}
\label{appendix:low_frequency_support}

We next isolate the approximation error caused solely by
restricting the Spectrum Shaper to a fixed low-frequency
support.

Let $\mathcal S_F$ be the conjugate-symmetric set of full-DFT
indices corresponding to the first $F$ nonredundant
\texttt{rFFT} bins, and let
$\mathbf P_{\mathcal S_F}$ denote the associated diagonal
spectral projector. Define the real low-frequency subspace
\begin{equation}
\mathcal V_F
=
\left\{
\mathbf v\in\mathbb R^H:
\operatorname{supp}(\mathbf U_H\mathbf v)
\subseteq
\mathcal S_F
\right\}.
\label{eq:low_frequency_subspace}
\end{equation}

For an input--target pair, let
$\mathbf r_{\boldsymbol\theta}^{\star}$ denote the oracle
residual correction remaining after the LTA:
\begin{equation}
\mathbf r_{\boldsymbol\theta}^{\star}
=
\mathbf Y
-
\left(
\widetilde{\mathbf Y}
+
\mathbf B\boldsymbol\theta
\right).
\label{eq:discrete_oracle_residual}
\end{equation}

\begin{proposition}[Low-Frequency Projection Error]
\label{prop:low_frequency_projection}
The orthogonal projection of
$\mathbf r_{\boldsymbol\theta}^{\star}$ onto
$\mathcal V_F$ is
\begin{equation}
\mathbf r_F^{\star}
=
\mathbf U_H^\ast
\mathbf P_{\mathcal S_F}
\mathbf U_H
\mathbf r_{\boldsymbol\theta}^{\star},
\label{eq:optimal_low_frequency_projection}
\end{equation}
and
\begin{equation}
\inf_{\mathbf v\in\mathcal V_F}
\left\|
\mathbf r_{\boldsymbol\theta}^{\star}-\mathbf v
\right\|_2^2
=
\left\|
\mathbf P_{\mathcal S_F^c}
\mathbf U_H
\mathbf r_{\boldsymbol\theta}^{\star}
\right\|_2^2.
\label{eq:exact_low_frequency_error}
\end{equation}
\end{proposition}

\begin{proof}
Under the unitary DFT, $\mathcal V_F$ corresponds to the
coordinate subspace supported on $\mathcal S_F$. Its
orthogonal projection retains the coefficients in
$\mathcal S_F$ and sets the remaining coefficients to zero,
which gives Eq.~\eqref{eq:optimal_low_frequency_projection}.
Parseval's identity then gives
Eq.~\eqref{eq:exact_low_frequency_error}.
\end{proof}

Proposition~\ref{prop:low_frequency_projection} isolates the
minimum approximation error attributable solely to the
support restriction. It assumes an otherwise unrestricted
additive correction within $\mathcal V_F$ and therefore does
not include the additional parameterization error of the
affine Spectrum Shaper.

For a residual $r_{\boldsymbol\theta}$ satisfying the
conditions of
Corollary~\ref{cor:fourier_tail_energy}, define
\begin{equation}
\delta_{\boldsymbol\theta}
=
\left|
J(r_{\boldsymbol\theta})
\right|,
\qquad
A_{\boldsymbol\theta}
=
\left|
D(r_{\boldsymbol\theta})
\right|
+
\left\|
r_{\boldsymbol\theta}''
\right\|_{L^1}.
\label{eq:lta_residual_tail_constants}
\end{equation}
If the retained frequencies correspond to $|k|\leq m$, then
\begin{equation}
\sum_{|k|>m}
\left|
c_k(r_{\boldsymbol\theta})
\right|^2
\leq
\frac{
\delta_{\boldsymbol\theta}^2
}{
\pi^2m
}
+
\frac{
A_{\boldsymbol\theta}^2
}{
12\pi^4m^3
}.
\label{eq:lta_low_frequency_approximation_bound}
\end{equation}
Reducing $\delta_{\boldsymbol\theta}$ therefore decreases the
leading $O(m^{-1})$ term in the upper bound on the
out-of-band energy. If the endpoint-value mismatch is
cancelled, the remaining bound decays as $O(m^{-3})$.
Applying the LTA before the Spectrum Shaper can consequently
reduce the minimum error caused by the fixed low-frequency
support, provided that the learned polynomial correction
reduces the residual boundary mismatch.

\subsection{Conditional Risk Interpretation of
Horizon-Scaled Shrinkage}
\label{appendix:hss}

HSS applies the gain
\begin{equation}
g_H
=
\exp
\left[
-\rho
\tanh
\left(
2\log\frac{H}{L}
\right)
\right],
\qquad
H\geq L,
\label{eq:app_hss_gain}
\end{equation}
to the selected low-frequency output coefficients, where
$\rho\geq0$ controls the maximum attenuation. We parameterize
the gain by the horizon ratio $H/L$ and choose a bounded
monotone mapping satisfying
\begin{equation}
e^{-\rho}
\leq
g_H
\leq
1.
\label{eq:hss_gain_bounds}
\end{equation}
In particular, $g_H=1$ when $H=L$, and $g_H$ is
non-increasing as $H/L$ grows.

Let $\mathbf z^\star$ denote the target coefficients in the
selected frequency band, and let
\begin{equation}
\mathbf z
=
\mathbf z^\star+\boldsymbol\varepsilon
\label{eq:hss_error_model}
\end{equation}
be the corresponding pre-HSS estimate. Assume
\begin{equation}
\mathbb E
\operatorname{Re}
\left\langle
\mathbf z^\star,
\boldsymbol\varepsilon
\right\rangle
=
0,
\label{eq:hss_error_orthogonality}
\end{equation}
which is satisfied, for example, when
$\mathbb E[
\boldsymbol\varepsilon
\mid
\mathbf z^\star
]=\mathbf0$.
Define
\begin{equation}
S
=
\mathbb E
\left\|
\mathbf z^\star
\right\|_2^2,
\qquad
V
=
\mathbb E
\left\|
\boldsymbol\varepsilon
\right\|_2^2.
\label{eq:hss_signal_error_energy}
\end{equation}

\begin{proposition}[Risk Condition for HSS]
\label{prop:hss_risk_condition}
For $S>0$, applying a scalar gain $g_H\in[0,1]$ weakly
decreases the expected selected-band squared error if and only
if
\begin{equation}
\frac{V}{S}
\geq
\frac{1-g_H}{1+g_H}.
\label{eq:hss_general_risk_condition}
\end{equation}
When $S=0$, every $g_H\in[0,1]$ weakly decreases the
expected error.
\end{proposition}

\begin{proof}
Before shrinkage,
\begin{equation}
\mathbb E
\left\|
\mathbf z-\mathbf z^\star
\right\|_2^2
=
V.
\label{eq:hss_risk_before}
\end{equation}
After applying the gain,
\begin{equation}
\begin{aligned}
\mathbb E
\left\|
g_H\mathbf z-\mathbf z^\star
\right\|_2^2
&=
\mathbb E
\left\|
(g_H-1)\mathbf z^\star
+
g_H\boldsymbol\varepsilon
\right\|_2^2
\\
&=
(1-g_H)^2S
+
g_H^2V,
\end{aligned}
\label{eq:hss_risk_after}
\end{equation}
where the cross term vanishes by
Eq.~\eqref{eq:hss_error_orthogonality}.

If $g_H=1$, the risk is unchanged and
Eq.~\eqref{eq:hss_general_risk_condition} holds
automatically. For $0\leq g_H<1$, shrinkage weakly improves
the risk exactly when
\begin{equation}
(1-g_H)^2S
\leq
(1-g_H^2)V.
\label{eq:hss_risk_inequality}
\end{equation}
Dividing by $(1-g_H)(1+g_H)S$ gives
Eq.~\eqref{eq:hss_general_risk_condition}. If $S=0$, the
post-shrinkage risk is $g_H^2V\leq V$.
\end{proof}

Proposition~\ref{prop:hss_risk_condition} provides a
conditional interpretation of HSS. A smaller gain introduces
more bias and is beneficial only when the selected-band
error-to-signal ratio is sufficiently large. Its empirical effect is evaluated through the corresponding no-shrinkage
ablation.

\end{document}